\documentclass[review]{elsarticle}

\journal{Communications in Nonlinear Science and Numerical Simulation}
\usepackage{lineno}
\usepackage{hyperref}
\usepackage{amsmath,amssymb,amsthm}
\usepackage{dsfont}
\usepackage{graphicx}
\usepackage{xcolor}
\usepackage{extarrows}
\usepackage{mathrsfs}
\usepackage{mathabx}
\usepackage{booktabs}
\usepackage{array}
\usepackage{tabularx}
\usepackage{multirow}
\usepackage{makecell}
\usepackage{threeparttable}
\usepackage{setspace}
\usepackage{float}
\usepackage{chngcntr}
\usepackage[misc]{ifsym}
\usepackage[caption=false]{subfig}
\usepackage[justification=raggedright]{caption}
\usepackage[linesnumbered,ruled,vlined]{algorithm2e}
\usepackage{titlesec}
\usepackage{placeins}
\usepackage{longtable}
\usepackage{enumitem}
\usepackage{silence}
\floatstyle{ruled}
\floatstyle{plain}

\modulolinenumbers[5]

\numberwithin{equation}{section}
\counterwithout{figure}{section}

\titleformat{\paragraph}[runin]
{\normalfont\bfseries}
{\theparagraph}
{1em}
{}

\titlespacing*{\paragraph}
{0pt}
{3.25ex plus 1ex minus .2ex}
{1em}

\newcolumntype{Y}{>{\centering\arraybackslash}X}

\begin{document}
	\begin{frontmatter}
		
		\title{\bf\Large Learning State-Dependent Parameter Fields in Chaotic Systems from Sparse Trajectory Observations}
		
		\author[addr1,addr2]{Yuhe Bai}
		
		\author[addr2]{Jiaqi Li}
		
		\author[addr1,addr2]{Xiangjun Wang}
		
		\author[addr1,addr3]{Zhikun Zhang \corref{mycorrespondingauthor}}
		
		\cortext[mycorrespondingauthor]{Corresponding author}
		\ead{zhikunzhang@nwpu.edu.cn}
		
		\address[addr1]{MOE Key Laboratory for Complexity Science in Aerospace,\\ Northwestern Polytechnical University, Xi'an, 710072, China}
		
		\address[addr2]{School of Mathematics and Statistics,\\ Huazhong University of Science and Technology, Wuhan, 430074, China}
		
		\address[addr3]{School of Mathematics and Statistics,\\ Northwestern Polytechnical University, Xi'an, 710072, China}

		\begin{abstract}
			Reconstructing state-dependent parameter fields of a nonlinear
			dynamical system from trajectory data is difficult when the
			trajectories cover the state-space domain sparsely and unevenly.
			Denser sampling in time resolves the motion along those trajectories
			in greater detail, while regions they do not visit remain weakly
			constrained by the data. This work develops a physics-informed
			framework that jointly estimates continuous paths between successive
			observations and shared parameter fields, with a separate neural
			subnetwork for each parameter component. The residual of the governing
			equations along each path links the observed state increment to the
			shared parameter fields, allowing different trajectory segments to
			constrain the same underlying fields. Known parameter values on the
			outer boundary provide complementary constraints. Experiments on the
			van der Pol, Lotka--Volterra, Lorenz, and R\"ossler systems evaluate
			parameter-field reconstruction across the domain. The reconstructed
			parameter fields and the associated vector field remain accurate at
			interior evaluation points away from the sparse trajectory
			observations. In additional Lorenz cases with identical boundary
			parameter values, the reconstructions distinguish localized
			perturbations at different locations, showing how trajectory data
			can help resolve differences in interior parameter structure.
			Long-term dynamical evaluations present that the reconstructed systems preserve
			key dynamical properties, including limit cycles, Poincar\'e sections,
			return maps, and Lyapunov exponents. Ablation studies
			confirm the contributions of reference parameter calibration, the
			dynamical residual, and boundary constraints in framework's setting.
			Comparisons against baseline methods further assess the proposed
			method.
		\end{abstract}
		
		
	\end{frontmatter}
	
	%\newpage
	
	%\tableofcontents
	
	%\newpage
	
	\section{Introduction}
	\label{sec1}
	
	Inferring the underlying mechanisms of a system from observed evolution is a central problem in nonlinear dynamics, arising in atmospheric and oceanic circulation, ecosystems, and many other fields \cite{kochkov2024neural, duan2025causal, duan2026prime}. Governing differential equations link physical and ecological processes, such as transport, feedback, and species interactions, directly to changes in the system state, allowing these mechanisms to be studied quantitatively. When the equation structure is known, the strength of each process is determined by coefficients estimated from data \cite{yang2021inference}. In heterogeneous systems where these strengths vary with the state itself, the coefficients generalize from constants to state-dependent parameter fields \cite{malani2023some}. Reconstructing such fields over a prescribed state-space domain from limited trajectory observations reveals how strongly each process acts across different regions and provides a mechanistic basis for predicting system evolution from unseen initial conditions.
	
	Achieving this domain-wide reconstruction is challenging, however, because trajectory observations constrain a parameter field primarily in the regions of state space visited during the observation window, and trajectories from different initial conditions often remain confined to much the same regions \cite{norton2025learning}. Denser temporal sampling resolves the motion along these paths in greater detail, whereas parameter values in rarely visited regions remain weakly constrained \cite{schtz2026nonparametric,giampiccolo2026novel}. Consequently, two distinct parameter fields that agree along the observed trajectories produce identical sampled observations \cite{schtz2026lower}. While parameter measurements on the outer boundary supply complementary constraints at additional spatial locations, the central problem remains how to combine sparse trajectory observations with boundary data to reconstruct the parameter field throughout the interior.
	
	In chaotic systems, this spatial sparsity is compounded by sensitive dependence on initial states and model dynamics, under which small discrepancies grow rapidly along unstable directions \cite{ginelli2007characterizing}. A candidate parameter field with only a small local vector-field error can therefore yield trajectories that depart substantially from the observations over long time horizons \cite{nicolis2003dynamics}. This error amplification makes long-horizon trajectory matching highly sensitive to small perturbations \cite{baake1992fitting,ribeiro2020smoothness}. Because trajectory discrepancies confound local model error with its propagation along the flow, trajectory fit alone cannot directly measure the accuracy of parameter-field reconstruction \cite{botvinickgreenhouse2023learning}.
	
	Classical parameter estimation methods for differential equations address trajectory matching in distinct ways, yet each faces trade-offs under chaotic error amplification. In output-error least squares, the governing equations are integrated for candidate parameter values, and parameters are estimated by minimizing the squared discrepancy between predicted and observed states \cite{gugushvili2010n,xue2010sieve}, which exposes optimization directly to long-horizon sensitivity. To avoid repeated forward integration, spline-based derivative matching estimates state derivatives from the observations and fits the right-hand side of the governing equations to them, though its accuracy depends on the derivative estimates \cite{varah1982spline,brunel2008parameter}. Generalized profiling mitigates this reliance by penalizing the differential-equation residual of a smooth trajectory representation, allowing the governing equations to guide the trajectory fit directly \cite{ramsay2007parameter}. Nevertheless, these classical formulations primarily target constant or time-varying parameters rather than multiple state-dependent fields over multidimensional domains.

    To represent more general unknown functions, data-driven methods identify governing dynamics directly from trajectory data. Sparse identification of nonlinear dynamics (SINDy) selects a parsimonious set of terms from a candidate library, yet when observations sample the relevant transient dynamics poorly, different candidate terms can take similar values along the sampled trajectories and become difficult to distinguish \cite{brunton2016discovering,zhang2019convergence}. Neural ordinary differential equations (ODEs) instead combine a learnable vector field with numerical integration to fit continuous-time dynamics, with standard formulations learning the net vector field directly \cite{chen2018neural}. Consequently, reconstructing individual coefficients with a mechanistic interpretation requires specifying how those coefficients enter the governing equations \cite{giampiccolo2024robust}, while the resulting estimates remain constrained to the regions of state space visited by the observed trajectories \cite{lu2019nonparametric}.
	
	Incorporating learnable components into known mechanistic models addresses this interpretability limitation. Universal differential equations adopt this hybrid strategy, embedding unknown coefficients within a prescribed equation structure \cite{philipps2025current,schmid2025assessment}. When training relies on trajectory matching, however, the identifiability of a coefficient in a given region depends on how strongly changes in that coefficient affect the observed trajectories \cite{wilson2014trajectory,lu2021learning}. Rather than relying solely on forward trajectory matching, physics-informed neural networks (PINNs) use residuals of the governing equations to constrain state and parameter estimates, as illustrated in the constant-coefficient inverse problems of Raissi et al. \cite{raissi2018physics}. Moving beyond constant coefficients, reconstructing spatially varying coefficient functions further requires observations that capture how those coefficients vary \cite{frishman2020learning}. Group-sparse regression, for example, uses state and derivative information across different times or spatial locations to identify partial differential equations (PDEs) with variable coefficients \cite{rudy2019data}.
	
	Under sparse observations, reconstruction accuracy still degrades substantially even with the governing equation embedded in the learning objective, as shown for spatially varying diffusion coefficients \cite{thakur2024inverse}. To strengthen physics-informed solvers for PDE inverse problems, recent studies have introduced auxiliary neural subnetworks, first for adaptive pointwise loss weighting with constant coefficients \cite{zhang2027dasa}, then for inferring time-varying coefficients and detecting hidden dynamical changes \cite{zhang2025data}, and more recently for reconstructing spatially varying coefficients with jump discontinuities via a more costly two-stage framework \cite{zhang2026inverse}. Despite these advances, existing approaches have not addressed the joint reconstruction of multiple parameter fields depending on the full state vector of a nonlinear dynamical system from limited trajectory observations.
	
	Addressing this gap requires exploiting how discrete trajectory observations constrain the underlying dynamics locally. Between successive observations, the state increment equals the time integral of the vector field, which depends on both the intervening continuous path and the parameter values along it \cite{schaeffer2017sparse}. Because discrete measurements fix only the endpoints of each interval, parameter-field reconstruction is intrinsically coupled with local continuous path estimation. Moreover, each observed increment reflects the combined effects of multiple state-dependent parameters, so observation intervals from different trajectories provide complementary constraints on the same shared parameter fields through local state evolution \cite{lahouel2024learning}. These local constraints are nevertheless distributed unevenly across the state-space domain and can remain insufficient to determine the fields uniquely in sparsely covered regions. Reconstructing multiple state-dependent parameter fields across the full domain therefore requires combining these local trajectory constraints with available boundary data.
	
	To implement this strategy, we develop a physics-informed framework for reconstructing multiple state-dependent parameter fields over a prescribed multidimensional state-space domain from discrete trajectory observations and boundary parameter information. First, cubic interpolating splines fitted to the training trajectories are combined with the known governing equations to calibrate a constant reference scale for each parameter component. Each parameter field is then represented by an independent neural subnetwork anchored to its calibrated reference value, while a shared auxiliary network adds a learned interior correction to the splines so that all reconstructed local paths satisfy the observed endpoint conditions exactly by construction. By minimizing the governing-equation residuals along individual observation intervals together with the boundary parameter loss, the framework jointly updates the local paths and shared parameter subnetworks without relying on long-horizon forward integration during training. We also establish a local response error bound showing how the dynamical residual on each interval controls the discrepancy between the predicted and observed terminal states. Both training and validation-based checkpoint selection rely solely on trajectory and boundary data, without using any interior ground-truth parameter values.

    The remainder of this paper is organized as follows. Section~\ref{sec:problem_formulation} formulates the inverse problem, and Section~\ref{sec:methodology} develops the physics-informed parameter-field reconstruction framework. Section~\ref{sec4} evaluates the framework on four representative nonlinear systems using sparse trajectory observations, showing that it reconstructs the parameter and vector fields and predicts finite-time trajectories accurately from unseen initial conditions. Section~\ref{sec5} further considers Lorenz systems with localized, piecewise, and constant parameter fields. Section~\ref{sec:dynamical_properties} examines whether the reconstructed systems preserve long-term dynamical properties. Section~\ref{sec6} presents the ablation studies, and Section~\ref{sec:comparative_experiments} compares the proposed framework with baseline methods. Finally, Section~\ref{sec7} concludes the paper and discusses directions for future work.

	\section{Problem Statement}
	\label{sec:problem_formulation}
	
	State-dependent parameter fields influence the system evolution through the governing equations, making them inferable from trajectory observations. Combining the known dynamical structure, discrete trajectory observations, and available boundary parameter information, the task can be formulated as reconstructing the parameter field over a specified state domain.
	
	\subsection{Nonlinear Dynamics with State-Dependent Parameter Fields}
	\label{subsec:heterogeneous_system}
	
    Consider an autonomous nonlinear dynamical system,
    \begin{equation}
	   \frac{\mathrm d\mathbf{x}(t)}{\mathrm dt} = \mathbf{F}\!\left(\mathbf{x}(t);\boldsymbol{\theta}\right),
	   \qquad
	   \mathbf{x}(0)=\mathbf{x}_{0},
	   \label{eq:classical_system}
    \end{equation}
    where $\mathbf{x}(t)\in\Omega\subseteq\mathbb{R}^{d}$ is the $d$-dimensional state vector on an open domain $\Omega$, $\mathbf{x}_{0}\in\Omega$ is the initial state, and $t$ is time. The constant vector $\boldsymbol{\theta}\in\mathcal{P}\subseteq\mathbb{R}^{p}$ collects $p$ unknown parameters, while the map $\mathbf{F}:\Omega\times\mathcal{P}\rightarrow\mathbb{R}^{d}$ specifies the known governing structure, including any fixed coefficients.
	
    To describe variation in dynamical parameters across the state domain, we introduce a state-dependent parameter field,
	\begin{equation}
		\boldsymbol{\Theta}:\Omega\rightarrow\mathcal{P}, \qquad
		\boldsymbol{\Theta}(\mathbf{x}) =
		\left[
		\Theta_{1}(\mathbf{x}),\ldots,\Theta_{p}(\mathbf{x})
		\right]^{\mathsf T}.
		\label{eq:parameter_field}
	\end{equation}
	Here, $\Theta_j:\Omega\rightarrow\mathbb{R}$ is the scalar field
	associated with the $j$th parameter, $j=1,\ldots,p$, and we refer
	to this mapping simply as the parameter field.
	The corresponding dynamics are
	\begin{equation}
		\frac{\mathrm d\mathbf{x}(t)}{\mathrm dt} =
		\mathbf{F}\!\left(
		\mathbf{x}(t);
		\boldsymbol{\Theta}(\mathbf{x}(t))
		\right) =:
		\mathbf{G}_{\boldsymbol{\Theta}}(\mathbf{x}(t)),
		\qquad
		\mathbf{x}(0)=\mathbf{x}_{0},
		\label{eq:heterogeneous_system}
	\end{equation}
	where $\mathbf{G}_{\boldsymbol{\Theta}}$ is the vector field induced by
	$\boldsymbol{\Theta}$.
	The system remains autonomous because the parameter field has no explicit
	time dependence.
	A constant field
	$\boldsymbol{\Theta}(\mathbf{x})\equiv\boldsymbol{\theta}_{0}$,
	with $\boldsymbol{\theta}_{0}\in\mathcal{P}$ a constant vector,
	recovers the homogeneous model.
	
	Let $K\subset\Omega$ be a prescribed compact reconstruction region
	with nonempty interior, and denote the unknown true parameter field
	by $\boldsymbol{\Theta}^{*}$.
	We seek to recover $\boldsymbol{\Theta}^{*}$ throughout $K$ from
	a finite collection of observed trajectories with sparse state-space
	coverage, supplemented by available parameter values on the boundary $\partial K$.
	
	For the forward model, we assume that $\mathbf{F}$ is jointly locally Lipschitz in its state and parameter arguments and consider an admissible class
	\begin{equation}
		\mathfrak{T}
		\subseteq
		\left\{
		\boldsymbol{\Theta}:\Omega\rightarrow\mathcal{P}
		\;:\;
		\boldsymbol{\Theta}\text{ is locally Lipschitz}
		\right\}.
		\label{eq:admissible_parameter_fields}
	\end{equation}
	For every $\boldsymbol{\Theta}\in\mathfrak{T}$ and each relevant initial state, we further assume that the solution exists and remains within $\Omega$ over the required time intervals.
	Under these assumptions, each candidate field determines a unique trajectory from a given initial state.
	
	For the locally Lipschitz cases, we assume
	$\boldsymbol{\Theta}^{*}\in\mathfrak{T}$ and reconstruct
	the parameter field within a finite-dimensional neural hypothesis
	class $\mathfrak{T}_{\mathrm{NN}}\subseteq\mathfrak{T}$.
	The discontinuous-field experiment in Section~\ref{sec:piecewise_fields} is treated separately as a numerical extension.
	
	\subsection{Observation Model under Sparse Trajectory Coverage}
	\label{subsec:trajectory_observation}
	
	We consider full-state observations collected at discrete times along
	multiple trajectories starting from different initial states.
	All trajectories evolve under a common state-dependent parameter field,
	which we seek to reconstruct from these data.
	
	Let $\mathbf{x}^{(m)}(t)$ denote the $m$th trajectory under the true
	parameter field $\boldsymbol{\Theta}^{*}$, starting from the known
	initial state $\mathbf{x}_0^{(m)}\in\Omega$,
	$m=1,\ldots,N_{\mathrm{tr}}$.
	Trajectory $m$ is observed over a duration $T_m>0$ and sampled at
	$n_m\geq 2$ known times satisfying $0\leq t_1^{(m)}<\cdots<t_{n_m}^{(m)}\leq T_m$.
	The corresponding state observations
	$\mathbf{y}_i^{(m)}\in\mathbb{R}^{d}$ satisfy
	\begin{equation}
		\mathbf{y}_i^{(m)}
		=
		\mathbf{x}^{(m)}\!\left(t_i^{(m)}\right),
		\qquad
		i=1,\ldots,n_m.
		\label{eq:trajectory_measurement}
	\end{equation}
	We denote the collection of all trajectory observations by
	$\mathcal{D}$.
	
	The state change between successive observations satisfies the
	integral form of the governing equations,
	\begin{equation}
		\mathbf{y}_{i+1}^{(m)}-\mathbf{y}_i^{(m)}
		=
		\int_{t_i^{(m)}}^{t_{i+1}^{(m)}}
		\mathbf{F}\!\left(
		\mathbf{x}^{(m)}(t);
		\boldsymbol{\Theta}^{*}(\mathbf{x}^{(m)}(t))
		\right)\,\mathrm dt,
		\qquad
		i=1,\ldots,n_m-1.
		\label{eq:trajectory_integral}
	\end{equation}
	This relation connects the observed state increments to the continuous
	paths between observations and the parameter field, providing a basis
	for their joint reconstruction.
	
	For a fixed set of trajectories, denser temporal sampling resolves the
	motion along the observed paths in greater detail, while rarely visited
	regions of $K$ remain weakly constrained. In the reconstruction, we
	impose dynamical constraints on individual observation intervals to
	limit error amplification over longer time horizons.

	\subsection{Unified Parameter-Field Reconstruction}
	\label{subsec:inverse_formulation}
	
	Alongside the trajectory observations $\mathcal{D}$, let $\mathcal{B}$
	denote the available parameter observations on $\partial K$.
	We seek to reconstruct the parameter field together with the local
	paths connecting successive observations.
	Let $\Omega_{\mathrm{amb}}$ be an open set such that
	$\Omega\subseteq\Omega_{\mathrm{amb}}\subseteq\mathbb{R}^d$.
	We assume that the governing map $\mathbf{F}$ and the candidate
	parameter fields have specified extensions to $\Omega_{\mathrm{amb}}$,
	for which we retain the same notation.
	Let $\mathcal{X}$ denote a collection of local paths and
	$\mathcal{A}(\mathcal{D})$ an admissible class of such collections.
	Each path takes values in $\Omega_{\mathrm{amb}}$, is continuously
	differentiable within its observation interval, and agrees with the
	observed states at both endpoints.
	
	The joint reconstruction problem is formulated as
	\begin{equation}
		\left(
		\widehat{\boldsymbol{\Theta}},
		\widehat{\mathcal{X}}
		\right)
		\in
		\underset{
			\substack{
				\boldsymbol{\Theta}\in\mathfrak{T}_{\mathrm{NN}}\\
				\mathcal{X}\in\mathcal{A}(\mathcal{D})
			}
		}{\operatorname{arg\,min}}
		\left\{
		\lambda_{\mathrm{dyn}}
		\mathcal{L}_{\mathrm{dyn}}
		(\boldsymbol{\Theta},\mathcal{X};\mathcal{D})
		+
		\lambda_{\partial}
		\mathcal{L}_{\partial}
		(\boldsymbol{\Theta};\mathcal{B})
		\right\}.
		\label{eq:unified_inverse_problem}
	\end{equation}
	Here, $\mathcal{L}_{\mathrm{dyn}}$ penalizes the residual between
	the local paths and the governing equations under the candidate
	parameter field.
	The boundary loss $\mathcal{L}_{\partial}$ measures discrepancies
	between the candidate field and the observed parameter values
	on $\partial K$.
	The weights $\lambda_{\mathrm{dyn}}>0$ and
	$\lambda_{\partial}\geq 0$ balance the two terms, with
	$\lambda_{\partial}=0$ when boundary data are unavailable.
	Training uses no true parameter values from the interior of $K$.
	
	By uniqueness of the forward solution, two admissible fields that
	coincide along the observed trajectories and at the sampled boundary
	points produce identical observations from those initial conditions,
	while differing elsewhere in $K$. Reconstruction in weakly sampled
	regions therefore depends on the chosen field representation as well
	as the available data. In the numerical experiments, we assess
	reconstruction accuracy in these regions using independent evaluation
	points in the interior of $K$.
	
	The local paths serve as auxiliary unknowns, while
	$\widehat{\boldsymbol{\Theta}}$ is the parameter field of interest.
	The next section describes the neural representations of the field
	and local paths, the associated loss terms, and the training procedure.
	
	\section{Physics-Informed Parameter-Field Reconstruction}
	\label{sec:methodology}
	
\begin{figure}[!t]
		\centering
		\includegraphics[width=\linewidth]
		{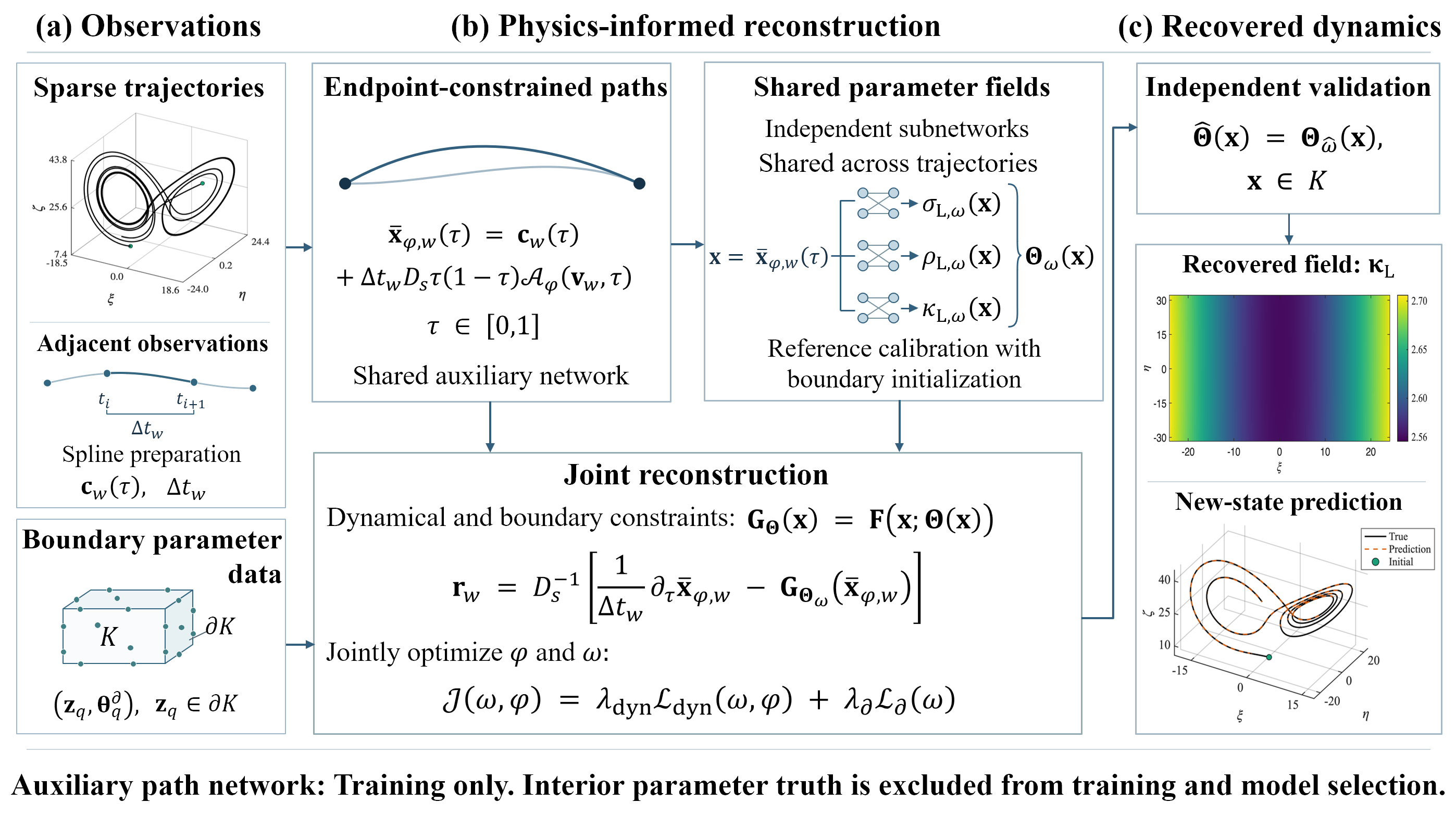}
		\caption{
    Physics-informed parameter-field reconstruction from sparse
	trajectory observations.
	(a) Observations and preprocessing, including trajectory data,
	spline-based path preparation, and reference parameter calibration.
	(b) Joint reconstruction of local paths and parameter fields.
	An auxiliary network constructs paths satisfying the observed
	endpoint conditions, while independent subnetworks represent
	the parameter-field components.
	Training combines dynamical residuals with boundary constraints.
	(c) Reconstructed parameter field and trajectory prediction from an unseen initial state.
		}
		\label{fig:method_framework}
	\end{figure}

	We represent the parameter field and the local paths with neural
	networks. Figure~\ref{fig:method_framework} shows how the dynamical
	residual and boundary constraints combine into the joint training
	objective.
	
	\subsection{Parameter-Field Representation by Subnetworks}
	\label{subsec:method_field_representation}
	
	Each parameter component is represented by an independent subnetwork,
	and all trajectories share the same set of parameter subnetworks.
	To determine a reference scale for the parameter-field representation,
	we first construct a cubic interpolating spline
	$\mathbf{C}^{(m)}(t)$ for each training trajectory, satisfying $\mathbf{C}^{(m)}(t_i^{(m)})=\mathbf{y}_i^{(m)}$.
	Spline derivatives approximate the trajectory derivatives and are
	combined with the known governing equations to calibrate a constant
	reference value for each parameter component.
	
	For the systems considered here, the unknown parameter components
	enter the corresponding equations affinely.
	Let $q_{\ell k}$ denote the coefficient associated with parameter $k$
	at training sample $\ell$, and let $r_{\ell k}$ denote the response
	obtained from the spline derivative after subtracting the known
	dynamical terms.
	We first exclude samples with small $|q_{\ell k}|$ and then screen
	the local ratios $r_{\ell k}/q_{\ell k}$ using empirical quantiles,
	yielding a retained index set $\mathcal{I}_k$.
	Provided that
	$\sum_{\ell\in\mathcal{I}_k}q_{\ell k}^{2}>0$,
	the reference component is obtained by zero-intercept scalar least
	squares
	\begin{equation}
		\widetilde{\theta}_k
		=
		\underset{b\in\mathbb{R}}{\operatorname{arg\,min}}
		\sum_{\ell\in\mathcal{I}_k}
		\left(r_{\ell k}-q_{\ell k}b\right)^2
		= \displaystyle\sum_{\ell\in\mathcal{I}_k}
			q_{\ell k}r_{\ell k}
		\Big / \displaystyle\sum_{\ell\in\mathcal{I}_k}
			q_{\ell k}^{2}, \qquad k=1,\ldots,p.
		\label{eq:reference_calibration}
	\end{equation}
	
	For the positive parameter fields considered here, the representation
	below requires $\widetilde{\theta}_k>0$ for every $k=1,\ldots,p$. The resulting reference vector
	$\widetilde{\boldsymbol{\theta}}
	=(\widetilde{\theta}_1,\ldots,\widetilde{\theta}_p)^{\mathsf T}$
	remains fixed throughout training, serving to initialize the parameter
	field, scale componentwise boundary errors, and define the reference
	model for validation scoring.
	
	To normalize the state coordinates, we fix a reference point
	$\mathbf{x}_c$, coordinate scales $h_k>0$, $k=1,\ldots,d$,
	and a threshold $u_{\max}>0$.
	Define
	\begin{equation}
		u_k(\mathbf{x})
		=
		\min\!\left\{
		u_{\max},
		\max\!\left\{
		-u_{\max},
		\frac{x_k-x_{c,k}}{h_k}
		\right\}
		\right\},
		\qquad k=1,\ldots,d.
		\label{eq:meth_input_coordinates}
	\end{equation}
	The vector
	$\mathbf{u}(\mathbf{x})
	=(u_1(\mathbf{x}),\ldots,u_d(\mathbf{x}))^{\mathsf T}$
	contains the truncated normalized coordinates.
	
	Using these reference values, we parameterize each component as
	\begin{equation}
		\Theta_j(\mathbf{x};\omega)
		=
		\widetilde{\theta}_j
		\exp\!\left\{
		\alpha_j
		+
		\gamma\left[
		\mathcal{N}_j(\mathbf{u}(\mathbf{x});\omega_j)
		-
		\mathcal{N}_j(\mathbf{0};\omega_j)
		\right]
		\right\},
		\qquad j=1,\ldots,p,
		\label{eq:meth_centered_log_field}
	\end{equation}
	where $\mathcal{N}_j$ is a scalar-output multilayer perceptron
	parameterized by $\omega_j$, with $\tanh$ hidden activations
	and a bias-free linear output layer. Here, $\alpha_j$ is a trainable log-level offset and $\gamma>0$ scales the relative logarithmic variation.
	The collection of trainable parameters is
	$\omega=\{(\omega_j,\alpha_j)\}_{j=1}^{p}$,
	and the resulting vector-valued parameter field is denoted by
	$\boldsymbol{\Theta}_{\omega}$.
	
	Since $\mathbf{u}(\mathbf{x}_c)=\mathbf{0}$, the representation gives
	$\Theta_j(\mathbf{x}_c;\omega)
	=\widetilde{\theta}_j e^{\alpha_j}$.
	The offset $\alpha_j$ therefore controls the parameter level at the
	reference point, while the centered network difference describes
	state-dependent variation relative to that point.
	Moreover, $\widetilde{\theta}_j>0$ ensures
	$\Theta_j(\mathbf{x};\omega)>0$ throughout its domain.
	Setting the output-layer weights and offsets $\alpha_j$ to zero
	yields the constant reference field
	$\Theta_j(\mathbf{x};\omega)=\widetilde{\theta}_j$
	for all $j=1,\ldots,p$ before boundary initialization begins.
	
	Sharing $\boldsymbol{\Theta}_{\omega}$ across all trajectories
	ensures that a given state maps to a single parameter vector,
	regardless of trajectory or time.
	
	\subsection{Joint Reconstruction with Hard Endpoint Constraints}
	\label{subsec:method_joint_reconstruction}
	
	Discrete observations provide states at the sampling times but do not
	directly specify the continuous paths or their derivatives between
	successive observations.
	To impose dynamical constraints over these intervals, we treat the
	local paths as auxiliary unknowns and estimate them jointly with
	the parameter field.
	
	Let $\mathcal{W}_{\mathrm{tr}}$ denote the index set of valid
	adjacent observation intervals in the training data.
	For $w=(m,i)\in\mathcal{W}_{\mathrm{tr}}$, write
	$\mathbf{y}_{w,0}=\mathbf{y}_i^{(m)}$ and
	$\mathbf{y}_{w,1}=\mathbf{y}_{i+1}^{(m)}$
	for the initial and terminal observations of the interval, respectively,
	and define
	\begin{equation}
		t_w = t_i^{(m)}, \qquad
		\Delta t_w = t_{i+1}^{(m)}-t_i^{(m)}>0, \qquad
		\tau = \frac{t-t_w}{\Delta t_w},
		\qquad t\in[t_w,t_w+\Delta t_w],
		\label{eq:meth_local_time}
	\end{equation}
	so that $\tau\in[0,1]$. The rescaled training spline on this interval is
	$\mathbf{c}_w(\tau)=\mathbf{C}^{(m)}(t_w+\Delta t_w\tau)$.
	
	Let $s_k>0$ be the standard deviation of state component $k$
	over the training observations, and set
	$D_s=\operatorname{diag}(s_1,\ldots,s_d)$.
	The matrix $D_s$ scales the path correction introduced below,
	and $D_s^{-1}$ standardizes the dynamical residual.
	The auxiliary path network uses the untruncated normalized initial
	state $\mathbf{v}_w=(v_{w,1},\ldots,v_{w,d})^{\mathsf T}$,
	with components $v_{w,k}=(y_{w,0,k}-x_{c,k})/h_k$
	for $k=1,\ldots,d$,
	where $y_{w,0,k}$ is the $k$th component of $\mathbf{y}_{w,0}$
	and $h_k$ is the coordinate scale in Equation~\eqref{eq:meth_input_coordinates}.
	
	We introduce an auxiliary network
	$\mathcal{A}_{\phi}:\mathbb{R}^{d}\times[0,1]\to\mathbb{R}^{d}$
	with trainable parameters $\phi$, shared across observation intervals.
	We assume that $\mathcal{A}_{\phi}$ is continuously differentiable
	with respect to the local time $\tau$.
	For interval $w$, define the reconstructed local path
	$\overline{\mathbf{x}}_{\phi,w}:[0,1]\to\mathbb{R}^{d}$ by
	\begin{equation}
		\overline{\mathbf{x}}_{\phi,w}(\tau)
		:=
		\mathbf{c}_w(\tau)
		+
		\Delta t_w D_s\,\tau(1-\tau)
		\mathcal{A}_{\phi}(\mathbf{v}_w,\tau).
		\label{eq:meth_constrained_path}
	\end{equation}
	The spline $\mathbf{c}_w(\tau)$ interpolates the observed endpoints.
	The learned correction vanishes at both endpoints and lets the
	governing-equation residual adjust the interior path during joint training.
	
	Since the spline interpolates the observed endpoints and
	$\tau(1-\tau)$ vanishes at both ends, we have
	\begin{equation}
		\overline{\mathbf{x}}_{\phi,w}(0)=\mathbf{y}_{w,0},
		\qquad
		\overline{\mathbf{x}}_{\phi,w}(1)=\mathbf{y}_{w,1},
		\label{eq:meth_hard_endpoints}
	\end{equation}
	for every $\phi$.
	The observed endpoint conditions are therefore satisfied by construction,
	removing the need for a separate endpoint-fitting loss.
	Within each trajectory, the reconstructed paths are continuous
	at observation times and continuously differentiable within each interval.
	
	For the benchmark systems, the governing expressions and the
	neural parameter fields are defined on $\mathbb{R}^d$, so we take
	the ambient domain to be $\Omega_{\mathrm{amb}}=\mathbb{R}^d$
	(Section~\ref{subsec:inverse_formulation}).
	
	With $\tau(t)=(t-t_w)/\Delta t_w$, the physical-time derivative is
	\begin{equation}
		\frac{\mathrm d}{\mathrm dt}
		\overline{\mathbf{x}}_{\phi,w}(\tau(t))
		=
		\left.
		\frac{1}{\Delta t_w}
		\frac{\partial
			\overline{\mathbf{x}}_{\phi,w}(\tau)}
		{\partial\tau}
		\right|_{\tau=\tau(t)}.
		\label{eq:meth_path_derivative}
	\end{equation}
	In differentiating Equation~\eqref{eq:meth_constrained_path}, the factor
	$\Delta t_w$ in the path correction cancels the factor $1/\Delta t_w$
	in Equation~\eqref{eq:meth_path_derivative}.
	
	Substituting the candidate parameter field
	$\boldsymbol{\Theta}_{\omega}$ into the induced vector field
	in Equation~\eqref{eq:heterogeneous_system},
	we define the normalized dynamical residual as
	\begin{equation}
		\mathbf{r}_w(\tau;\omega,\phi)
		=
		D_s^{-1}\!\left[
		\frac{1}{\Delta t_w}
		\frac{\partial\overline{\mathbf{x}}_{\phi,w}(\tau)}
		{\partial\tau}
		-
		\mathbf{G}_{\boldsymbol{\Theta}_{\omega}}
		\!\left(\overline{\mathbf{x}}_{\phi,w}(\tau)\right)
		\right].
		\label{eq:meth_strong_residual}
	\end{equation}
	This residual measures the discrepancy between the time derivative
	of the reconstructed path and the vector field induced by
	$\boldsymbol{\Theta}_{\omega}$ at the same state.
    
	The corresponding dynamical loss is
	\begin{equation}
		\mathcal{L}_{\mathrm{dyn}}(\omega,\phi)
		=
		\frac{1}{d|\mathcal{W}_{\mathrm{tr}}|}
		\sum_{w\in\mathcal{W}_{\mathrm{tr}}}
		\int_0^1
		\|\mathbf{r}_w(\tau;\omega,\phi)\|_2^2\,\mathrm d\tau,
		\label{eq:meth_dynamical_loss}
	\end{equation}
	where $|\mathcal{W}_{\mathrm{tr}}|$ is the number of valid
	training intervals. At each update, intervals are sampled uniformly with replacement
	from $\mathcal{W}_{\mathrm{tr}}$, and a local time
	$\tau\sim\mathcal{U}(0,1)$ is drawn independently for each sampled
	interval.
	Averaging the squared residuals over the sampled intervals and
	all state components yields a Monte Carlo estimator of this
	equally weighted interval loss.
	
	The dynamical residual couples the path parameters $\phi$ with
	the field parameters $\omega$.
	Updating $\phi$ adjusts the local paths, their derivatives,
	and the states where the parameter field is evaluated,
	and updating $\omega$ adjusts the parameter values and
	the induced vector field at those states.
	The fixed observation endpoints and the dynamical residuals
	within each interval jointly constrain the local paths and
	the shared parameter field.
	
	Parameter observations on the outer boundary provide additional
	field-value constraints.
	Let
	$\mathcal{B}_{\mathrm{tr}}
	=\{(\mathbf{z}_q,\boldsymbol{\theta}_q^\partial)\}_{q=1}^{N_b}$
	denote the boundary training data, where
	$\mathbf{z}_q\in\partial K$ is a sampling location,
	$\boldsymbol{\theta}_q^\partial\in\mathbb{R}^{p}$
	is the corresponding known parameter vector,
	and $N_b$ is the number of boundary training samples.
	With $D_\theta=\operatorname{diag}(\widetilde{\theta}_1,\ldots,\widetilde{\theta}_p)$ formed from the reference values in Equation~\eqref{eq:reference_calibration}, we scale the componentwise boundary errors and define the boundary loss as
	\begin{equation}
		\mathcal{L}_\partial(\omega)
		=
		\frac{1}{pN_b}
		\sum_{q=1}^{N_b}
		\left\|
		D_\theta^{-1}
		\left[
		\boldsymbol{\Theta}_\omega(\mathbf{z}_q)
		-
		\boldsymbol{\theta}_q^\partial
		\right]
		\right\|_2^2.
		\label{eq:meth_boundary_loss}
	\end{equation}
	During training, this loss is estimated using minibatches of
	boundary samples. Then the joint objective is
	\begin{equation}
		\mathcal{J}(\omega,\phi)
		=
		\lambda_{\mathrm{dyn}}
		\mathcal{L}_{\mathrm{dyn}}(\omega,\phi)
		+
		\lambda_\partial\mathcal{L}_\partial(\omega),
		\qquad
		\lambda_{\mathrm{dyn}}>0,\quad
		\lambda_\partial\geq0.
		\label{eq:meth_joint_objective}
	\end{equation}
	
	When boundary parameter data are available, we first initialize the
	parameter field by minimizing the boundary loss. We then optimize
	the field and local paths jointly by minimizing the combined
	dynamical and boundary losses. In the absence of boundary data,
	we optimize the field and local paths jointly using only the
	dynamical loss.

	We next relate the dynamical residual to the observed state
	increments. For a fixed candidate $(\omega,\phi)$, we omit these
	arguments from the residual notation. For a training interval $w$,
	define the observed increment and interval residual norm by
	\begin{equation}
		\Delta\mathbf{y}_w
		=
		\mathbf{y}_{w,1}-\mathbf{y}_{w,0} \; ,
		\qquad
		\varepsilon_w
		=
		\left(
		\int_0^1
		\|\mathbf{r}_w(\tau)\|_2^2\,\mathrm d\tau
		\right)^{1/2}.
		\label{eq:meth_increment_residual_size}
	\end{equation}
	
	Let $\mathbf{e}_w$ denote the standardized discrepancy between
	the observed increment and the state change obtained by integrating
	the candidate vector field along the auxiliary path.
	Integrating $\mathbf{r}_w(\tau)$ over $\tau\in[0,1]$ and applying
	the endpoint conditions~\eqref{eq:meth_hard_endpoints} yields
	\begin{equation}
		\mathbf{e}_w
		:=
		D_s^{-1}\!\left[
		\Delta\mathbf{y}_w
		-
		\Delta t_w\int_0^1
		\mathbf{G}_{\boldsymbol{\Theta}_\omega}
		\!\left(\overline{\mathbf{x}}_{\phi,w}(\tau)\right)
		\,\mathrm d\tau
		\right]
		=
		\Delta t_w\int_0^1
		\mathbf{r}_w(\tau)\,\mathrm d\tau.
		\label{eq:meth_increment_identity}
	\end{equation}
	The Cauchy--Schwarz inequality yields
	\begin{equation}
		\|\mathbf{e}_w\|_2
		=
		\Delta t_w
		\left\|
		\int_0^1\mathbf{r}_w(\tau)\,\mathrm d\tau
		\right\|_2
		\leq
		\Delta t_w\varepsilon_w.
		\label{eq:meth_increment_bound}
	\end{equation}
	
	Thus, under the exact endpoint conditions, the interval residual
	bounds the standardized increment discrepancy along the auxiliary
	path, directly linking the local dynamical residual to the observed
	state increments.
	
	For a fixed candidate $(\omega,\phi)$ and training interval $w$,
	write
	\begin{equation}
		\mathbf{G}_{\omega}
		:=\mathbf{G}_{\boldsymbol{\Theta}_{\omega}},
		\qquad
		\|\mathbf{v}\|_s
		:=\|D_s^{-1}\mathbf{v}\|_2.
	\end{equation}
	Let $I_w=[t_w,t_w+\Delta t_w]$ and define the auxiliary path
	in physical time by
	\begin{equation}
		\mathbf{q}_w(t)
		:=
		\overline{\mathbf{x}}_{\phi,w}
		\!\left(\frac{t-t_w}{\Delta t_w}\right),
		\qquad t\in I_w.
		\label{eq:meth_physical_path}
	\end{equation}
	Consider the candidate system
	\begin{equation}
		\dot{\mathbf{z}}_w(t)
		=
		\mathbf{G}_{\omega}(\mathbf{z}_w(t)),
		\qquad
		\mathbf{z}_w(t_w)=\mathbf{y}_{w,0}.
		\label{eq:meth_local_free_response}
	\end{equation}
	We compare its terminal state $\mathbf{z}_w(t_w+\Delta t_w)$
	with the observed endpoint $\mathbf{y}_{w,1}$.
	
	Define the physical-time residual
	\begin{equation}
		\boldsymbol{\rho}_w(t)
		:=
		\dot{\mathbf{q}}_w(t)
		-
		\mathbf{G}_{\omega}(\mathbf{q}_w(t)).
		\label{eq:meth_physical_residual}
	\end{equation}
	By~\eqref{eq:meth_strong_residual}, the normalized residual satisfies
	$D_s^{-1}\boldsymbol{\rho}_w(t_w+\Delta t_w\tau)=\mathbf{r}_w(\tau)$
	for $\tau\in[0,1]$.
	
	Suppose that $\mathbf{z}_w$ exists on $I_w$ and that
	$\mathbf{z}_w(I_w)$ and $\mathbf{q}_w(I_w)$ are contained in a region
	$\mathrm{U}_w\subseteq\Omega_{\mathrm{amb}}$. Assume that
	$\mathbf{G}_{\omega}$ is Lipschitz on $\mathrm{U}_w$ in the scaled
	norm $\|\cdot\|_s$, so that for some $L_w\geq 0$,
	\begin{equation}
		\|\mathbf{G}_{\omega}(\mathbf{x})
		-\mathbf{G}_{\omega}(\mathbf{y})\|_s
		\leq
		L_w\|\mathbf{x}-\mathbf{y}\|_s,
		\qquad
		\mathbf{x},\mathbf{y}\in \mathrm{U}_w.
		\label{eq:meth_scaled_lipschitz}
	\end{equation}
	From the definition of the physical-time residual and the common
	initial state $\mathbf{z}_w(t_w)=\mathbf{q}_w(t_w)=\mathbf{y}_{w,0}$,
	we obtain
	\begin{equation}
	\mathbf{z}_w(t)-\mathbf{q}_w(t)
	=
	\int_{t_w}^{t}
	\bigl[
	\mathbf{G}_{\omega}(\mathbf{z}_w(t'))
	-
	\mathbf{G}_{\omega}(\mathbf{q}_w(t'))
	-
	\boldsymbol{\rho}_w(t')
	\bigr]\,\mathrm dt'.
	\end{equation}
	Taking the scaled norm $\|\cdot\|_s$, applying
	\eqref{eq:meth_scaled_lipschitz}, and invoking Gr\"onwall's inequality
	gives, for every $t\in I_w$,
	\begin{equation}
		\|\mathbf{z}_w(t)-\mathbf{q}_w(t)\|_s
		\leq
		\int_{t_w}^{t}
		e^{L_w(t-t')}
		\|\boldsymbol{\rho}_w(t')\|_s\,\mathrm dt'.
		\label{eq:meth_residual_propagation}
	\end{equation}

	At the terminal time $t=t_w+\Delta t_w$, the hard endpoint condition
	gives $\mathbf{q}_w(t_w+\Delta t_w)=\mathbf{y}_{w,1}$. Setting
	$a=L_w\Delta t_w$, substituting $t'=t_w+\Delta t_w\tau$, and applying
	the Cauchy--Schwarz inequality yields
	\begin{equation}
		\begin{aligned}
			&\|\mathbf{z}_w(t_w+\Delta t_w)-\mathbf{y}_{w,1}\|_s
			\leq \Delta t_w\int_0^1 e^{a(1-\tau)} \|\mathbf{r}_w(\tau)\|_2\,\mathrm d\tau \\
			\leq \: & \Delta t_w \left( \int_0^1 e^{2a(1-\tau)}\,\mathrm d\tau \right)^{1/2} \varepsilon_w
			= \Delta t_w C(a)\varepsilon_w,
		\end{aligned}
		\label{eq:meth_endpoint_response_bound}
	\end{equation}
	where $\varepsilon_w$ is defined in
	\eqref{eq:meth_increment_residual_size}, and
	\begin{equation}
		C(a)
		:=
		\begin{cases}
			\displaystyle
			\sqrt{\dfrac{e^{2a}-1}{2a}}, & a>0,\\[6pt]
			1, & a=0.
		\end{cases}
		\label{eq:meth_amplification_factor}
	\end{equation}
	
	The endpoint bound~\eqref{eq:meth_endpoint_response_bound} relates
	the interval residual to the terminal-state discrepancy for a fixed
	candidate field. We assess parameter-field accuracy over $K$
	separately in the numerical experiments.
	
	\subsection{Model Selection and Reconstruction Algorithm}
	\label{subsec:method_model_selection}
	
	Model selection uses a prescribed set $\mathcal{H}$ of prediction
	horizons, where $H\in\mathcal{H}$ denotes the number of consecutive
	observation intervals.
	For each validation window, we integrate the candidate system
	from the initial observed state, evaluate the prediction errors
	at the subsequent $H$ observation times, and standardize each
	component by the training-state scale $s_k$.
	Let $V_H$ denote the resulting root-mean-square error over all
	validation windows, the $H$ future observation times, and all
	state components.
	The boundary validation error is
	$B=(\mathcal{L}_\partial^{\mathrm{val}})^{1/2}$, where
	$\mathcal{L}_\partial^{\mathrm{val}}$
	evaluates~\eqref{eq:meth_boundary_loss} on the independent
	boundary validation set.
	
	When boundary validation data are available, the selection
	score is
	\begin{equation}
		S(\omega)
		=
		\left[
		\frac{1}{2|\mathcal{H}|}
		\sum_{H\in\mathcal{H}}
		\left(\frac{V_H}{V_H^{\mathrm{ref}}}\right)^2
		+
		\frac12
		\left(\frac{B}{B^{\mathrm{ref}}}\right)^2
		\right]^{1/2}.
		\label{eq:meth_validation_score}
	\end{equation}
	To compute $V_H^{\mathrm{ref}}$ and $B^{\mathrm{ref}}$, we
	evaluate the constant calibrated field
	$\boldsymbol{\Theta}_{\mathrm{ref}}(\mathbf{x})
	\equiv\widetilde{\boldsymbol{\theta}}$ on the training
	trajectory windows and training boundary samples, respectively,
	and floor each root-mean-square error at $10^{-12}$.
	These reference scales remain fixed during model selection.
	
	When selection uses trajectory validation alone, we use
	\begin{equation}
		S_{\mathrm{traj}}(\omega)
		=
		\left[
		\frac{1}{|\mathcal{H}|}
		\sum_{H\in\mathcal{H}}
		\left(
		\frac{V_H}{V_H^{\mathrm{ref}}}
		\right)^2
		\right]^{1/2}.
		\label{eq:trajectory_only_selection}
	\end{equation}
	We write $S_{\mathrm{sel}}$ for the score used to select
	checkpoints in a given experiment, either $S$ or $S_{\mathrm{traj}}$.
	
	\begin{algorithm*}[!t]
		\caption{Physics-informed global parameter-field reconstruction}
		\label{alg:global_parameter_field}
		\small
		
		\textbf{Input:}
		Known governing structure $\mathbf F$ and reconstruction domain $K$;
		training and validation trajectories
		$\mathcal D_{\mathrm{tr}},\mathcal D_{\mathrm{val}}$;
		boundary data
		$\mathcal B_{\mathrm{tr}},\mathcal B_{\mathrm{val}}$;
		validation horizons $\mathcal H$;
		weights $\lambda_{\mathrm{dyn}},\lambda_\partial$;
		update budgets $N_\partial,N_{\mathrm{joint}}$;
		validation schedule $\mathcal I_{\mathrm{val}}$.
		\par
		\textbf{Output:}
		Reconstructed parameter field
		$\widehat{\boldsymbol\Theta}:K\to\mathbb R_{>0}^{p}$.
		
		\begin{enumerate}[
			label=\arabic*:,
			leftmargin=1.8em,
			labelsep=0.5em,
			itemsep=0.2ex,
			parsep=0pt,
			topsep=0.8ex
			]
			
			\item Fit training splines $\mathbf C^{(m)}$ and construct
			the index set $\mathcal W_{\mathrm{tr}}$ of valid adjacent
			observation intervals.
			
			\item Calibrate $\widetilde{\boldsymbol\theta}$, set
			the fixed coordinate normalization, and compute the scaling
			matrices $D_s$ and $D_\theta$.
			
			\item Compute the fixed reference errors
			$V_H^{\mathrm{ref}}$, $H\in\mathcal H$, and $B^{\mathrm{ref}}$
			using the constant calibrated field and training data.
			
			\item Initialize the independent parameter subnetworks with
			$\boldsymbol\Theta_\omega\equiv\widetilde{\boldsymbol\theta}$
			and initialize the shared auxiliary network $\mathcal A_\phi$.
			
			\item \textbf{for} $n=1,\ldots,N_\partial$ \textbf{do}
			
			\item \hspace*{1em}
			Sample a boundary minibatch from $\mathcal B_{\mathrm{tr}}$.
			
			\item \hspace*{1em}
			Update $\omega$ using $\nabla_\omega\mathcal L_\partial$,
			keeping $\phi$ fixed.
			
			\item \textbf{end for}
			
			\item Evaluate the boundary-initialized field on the validation data
			and compute $S_0=S(\omega)$ using
			\eqref{eq:meth_validation_score}.
			
			\item Save
			$(\widehat\omega,S_{\mathrm{best}})\gets(\omega,S_0)$.
			
			\item \textbf{for} $n=1,\ldots,N_{\mathrm{joint}}$ \textbf{do}
			
			\item \hspace*{1em}
			Sample intervals uniformly with replacement from
			$\mathcal W_{\mathrm{tr}}$ and draw an independent
			$\tau\sim\mathcal U(0,1)$ for each sampled interval.
			
			\item \hspace*{1em}
			Sample a boundary minibatch from $\mathcal B_{\mathrm{tr}}$.
			
			\item \hspace*{1em}
			Construct
			$\overline{\mathbf x}_{\phi,w}(\tau)
			=\mathbf c_w(\tau)
			+\Delta t_wD_s\,\tau(1-\tau)
			\mathcal A_\phi(\mathbf v_w,\tau)$
			for the sampled intervals and local times.
			
			\item \hspace*{1em}
			Evaluate the physical-time path derivatives and normalized residuals
			using \eqref{eq:meth_path_derivative}
			and~\eqref{eq:meth_strong_residual}.
			
			\item \hspace*{1em}
			Estimate $\mathcal L_{\mathrm{dyn}}$ and
			$\mathcal L_\partial$ on the sampled batches.
			
			\item \hspace*{1em}
			Jointly update $(\omega,\phi)$ using
			$\nabla_{(\omega,\phi)}\mathcal J(\omega,\phi)$.
			
			\item \hspace*{1em}
			\textbf{if} $n\in\mathcal I_{\mathrm{val}}$ \textbf{then}
			
			\item \hspace*{2em}
			Compute the validation errors $V_H$, $H\in\mathcal H$,
			and $B$ on $\mathcal D_{\mathrm{val}}$
			and $\mathcal B_{\mathrm{val}}$, respectively.
			
			\item \hspace*{2em}
			Evaluate $S=S(\omega)$ using
			\eqref{eq:meth_validation_score}.
			
			\item \hspace*{2em}
			\textbf{if} $S<S_{\mathrm{best}}$ \textbf{then}
			
			\item \hspace*{3em}
			Save
			$(\widehat\omega,S_{\mathrm{best}})\gets(\omega,S)$.
			
			\item \hspace*{2em}
			\textbf{end if}
			
			\item \hspace*{1em}
			\textbf{end if}
			
			\item \textbf{end for}
			
			\item \textbf{return}
			$\widehat{\boldsymbol\Theta}(\mathbf x)
			=\boldsymbol\Theta_{\widehat\omega}(\mathbf x)$,
			$\mathbf x\in K$.
			
		\end{enumerate}
	\end{algorithm*}
	
	Let $\mathcal{C}=\{0\}\cup\mathcal{I}_{\mathrm{val}}$
	denote the set of checkpoint evaluation steps, where step $0$
	corresponds to the checkpoint after boundary initialization.
	We retain the checkpoint with the lowest selection score,
	breaking exact ties in favor of the earliest checkpoint:
	\begin{equation}
		n^\star
		=
		\min\operatorname*{arg\,min}_{n\in\mathcal{C}}
		S_{\mathrm{sel}}(\omega_n),
		\qquad
		\widehat{\omega}=\omega_{n^\star}.
		\label{eq:meth_checkpoint_selection}
	\end{equation}
	Training and validation data are separated at the trajectory
	level, with the reference scales computed from training data.
	The selection score relies only on validation trajectories and,
	in \eqref{eq:meth_validation_score}, boundary validation data.
	
	The final parameter-field estimator is
	\begin{equation}
		\widehat{\boldsymbol{\Theta}}(\mathbf{x})
		=
		\boldsymbol{\Theta}_{\widehat{\omega}}(\mathbf{x}),
		\qquad \mathbf{x}\in K.
		\label{eq:meth_final_estimator}
	\end{equation}
	The auxiliary path network is used only during training.
	After model selection, we evaluate parameter-field recovery at
	independent spatial points in $K$. To predict trajectories from
	new initial states excluded from training and validation, we
	integrate the reconstructed system
	\begin{equation}
		\frac{\mathrm d\mathbf{x}(t)}{\mathrm dt}
		=
		\mathbf{F}\bigl(\mathbf{x}(t);
		\boldsymbol{\Theta}_{\widehat{\omega}}(\mathbf{x}(t))\bigr).
	\end{equation}
	The neural parameter field $\boldsymbol{\Theta}_{\widehat{\omega}}$
	is evaluated along the entire predicted trajectory in
	$\Omega_{\mathrm{amb}}$, including any portions outside $K$.
	
	Algorithm~\ref{alg:global_parameter_field} summarizes the procedure
	when both boundary training and validation data are available.
	When using trajectory validation alone, we select checkpoints
	with~\eqref{eq:trajectory_only_selection}.

	\section{Numerical Experiments}
	\label{sec4}
	
	We evaluate parameter-field and vector-field recovery in four
	nonlinear systems using relative $L_2$ errors on fixed spatial
	evaluation sets. For each system, we also assess finite-time
	trajectory prediction from initial conditions excluded from
	training and validation. Within each training run, we standardize
	the prediction error in component $k$ by its training-state
	standard deviation $s_k$. The pooled normalized root-mean-square
	error (nRMSE) is the root mean square of the standardized errors
	over all test initial conditions, output times, and state
	components. The instantaneous nRMSE is computed at a fixed
	output time over the test initial conditions and state components.
	Unless otherwise stated, we report means over five independent
	training runs for the Lorenz system and three for each of the
	other systems, with data splits and evaluation sets held fixed.

	\begin{figure*}[p]
		\centering
		
		\includegraphics[width=0.98\linewidth]
		{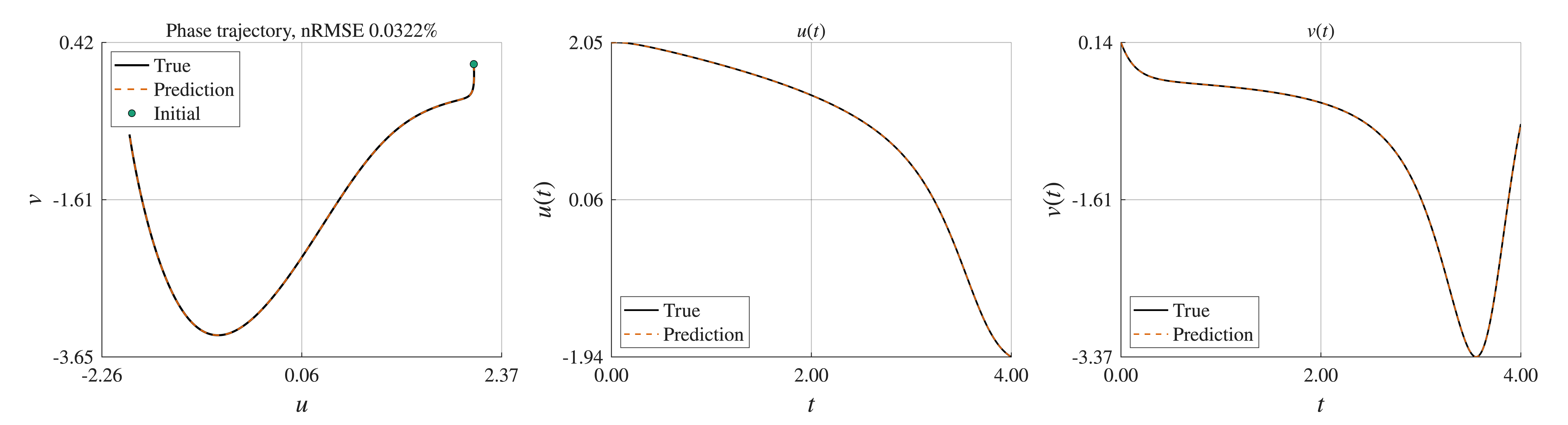}
		
		\includegraphics[width=0.98\linewidth]
		{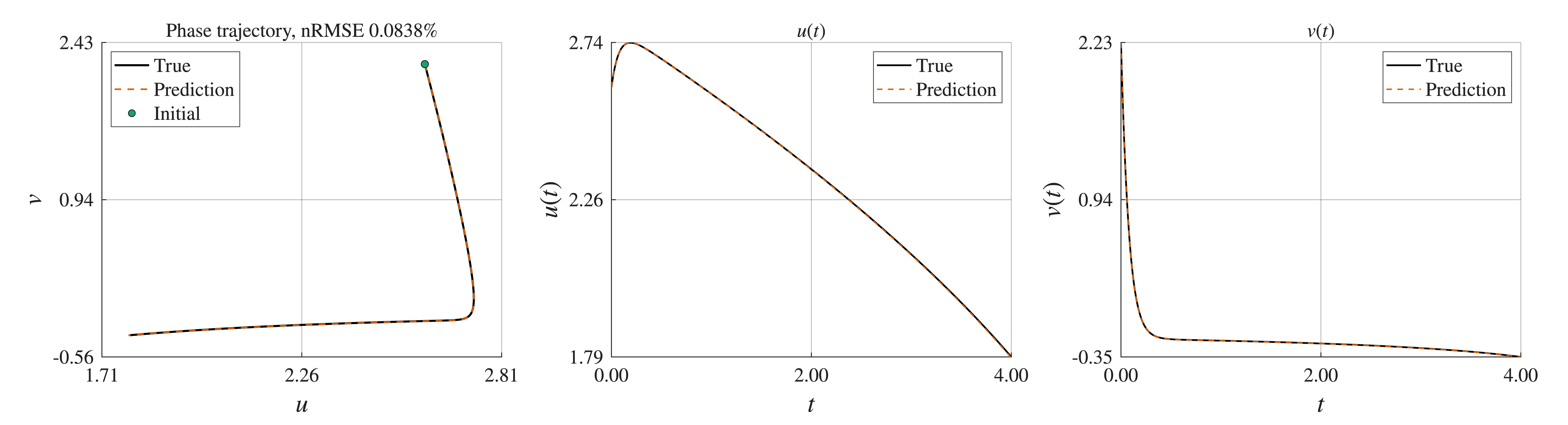}
		
		\includegraphics[width=0.98\linewidth]
		{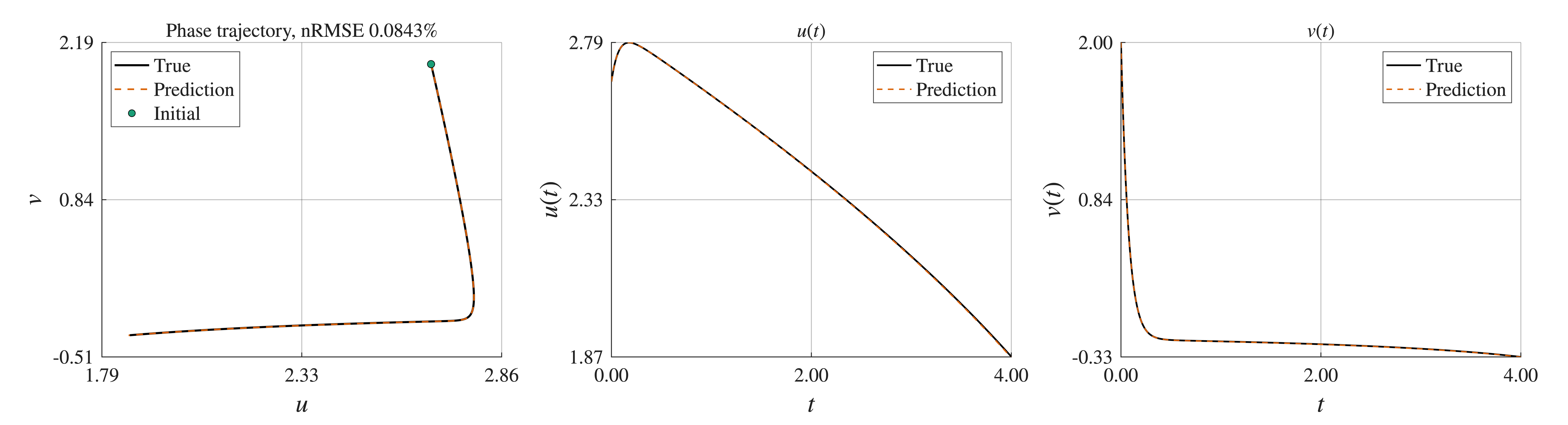}
		\caption{
			Van der Pol trajectory predictions from three illustrative initial
			states over $[0,4]$. Columns show the phase trajectory, $u(t)$,
			and $v(t)$. The phase panels report the nRMSE for each displayed
			trajectory. These initial states are separate from the independent
			test set.
		}
		\label{fig:vdp_new_initial_conditions}
		
		\vspace{6mm}
		
		\includegraphics[width=\linewidth,keepaspectratio]
		{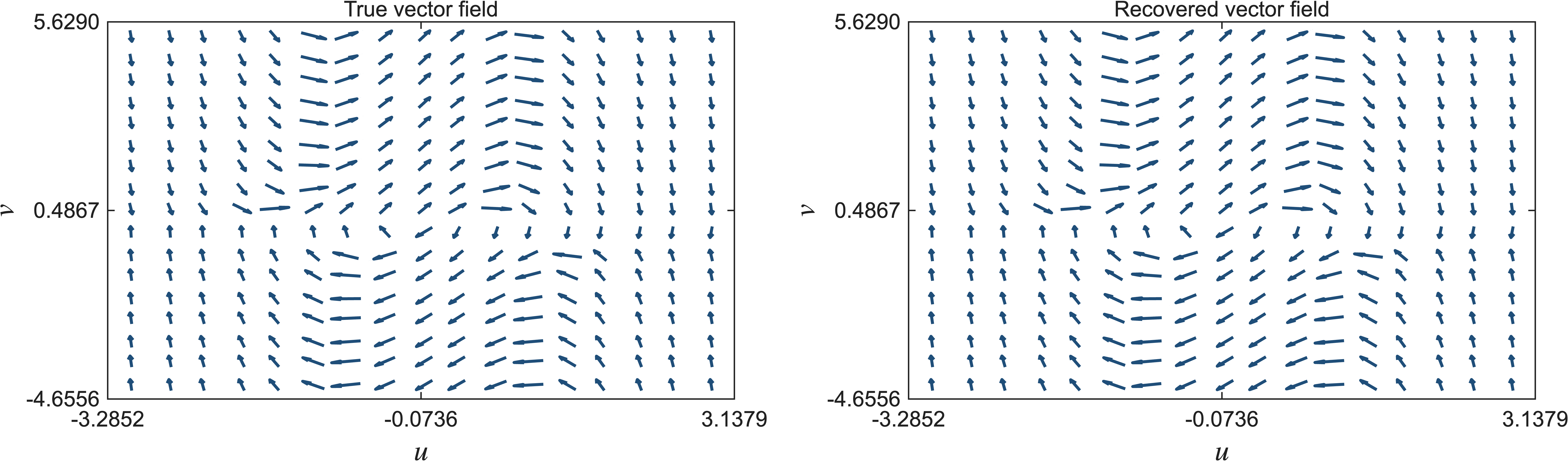}
		\caption{
			Van der Pol vector fields: ground truth (left)
			and reconstruction (right).
			Arrows indicate the local flow direction.
		}
		\label{fig:vdp_vector_field}
		
	\end{figure*}
	
	\begin{figure*}[t]
		\centering
		\hspace*{0.1cm}
		\includegraphics[width=0.99\linewidth,keepaspectratio]
		{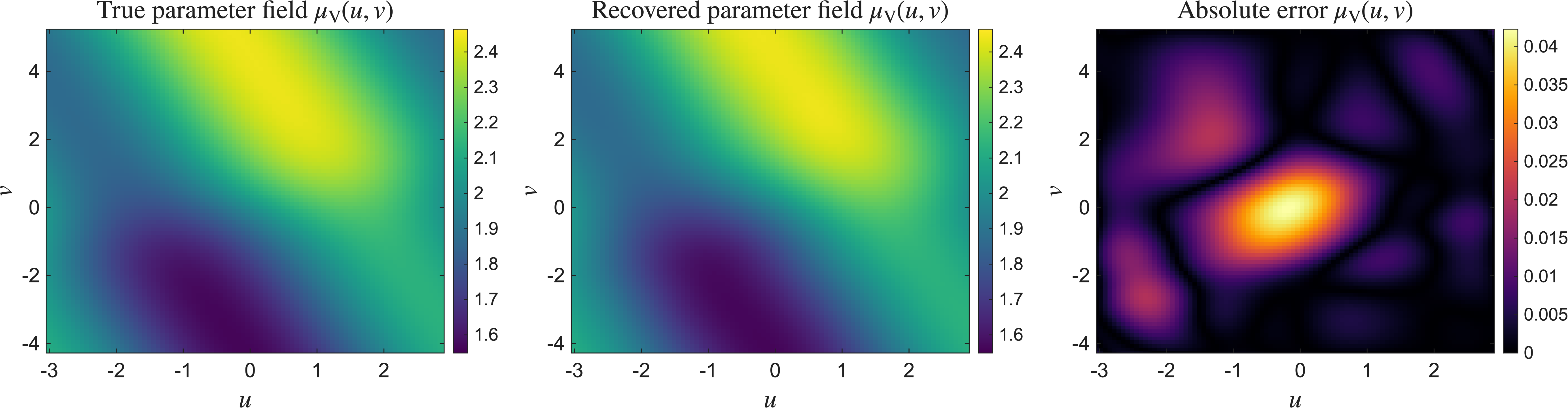}
		\caption{
			Van der Pol damping field $\mu_{\mathrm V}$: ground truth (left),
			reconstruction (middle), and absolute error
			$|\widehat{\mu}_{\mathrm V}-\mu_{\mathrm V}^{*}|$ (right).
			The first two panels share a color scale.
		}
		\label{fig:vdp_parameter_field}

		\vspace{4mm}

        \includegraphics[
		width=\linewidth,
		height=0.28\textheight,
		keepaspectratio
		]{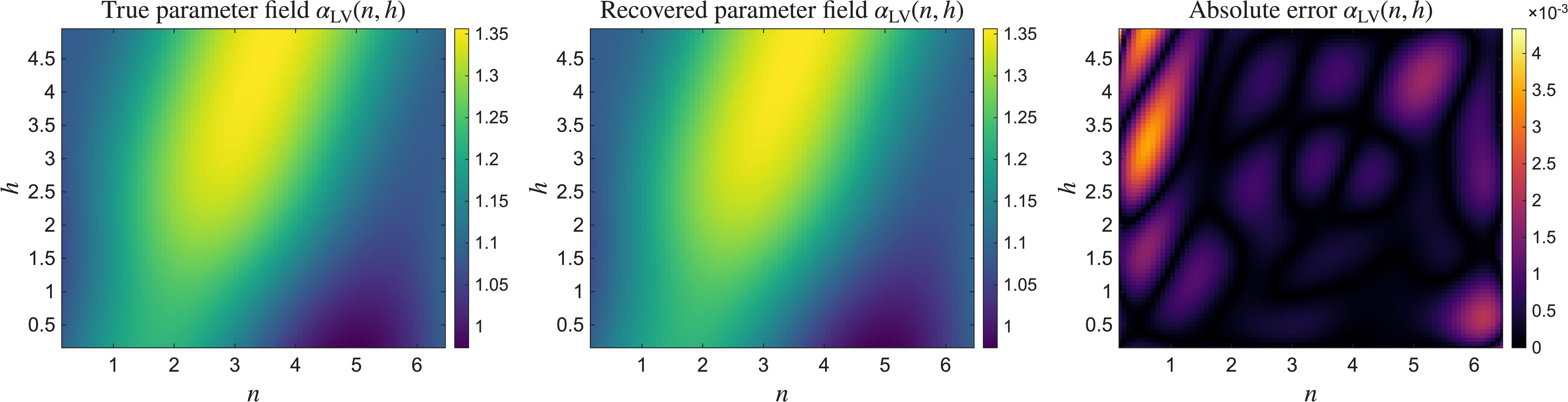}
		
		\vspace{2mm}
		\includegraphics[
		width=\linewidth,
		height=0.28\textheight,
		keepaspectratio
		]{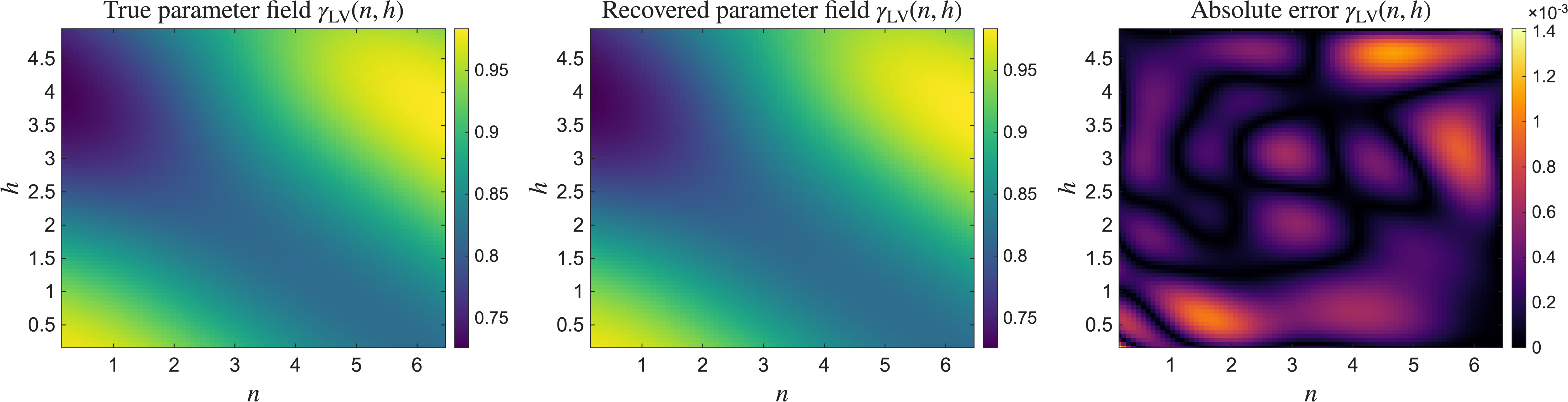}
		\caption{
			Lotka--Volterra parameter fields:
			$\alpha_{\mathrm{LV}}$ (top) and
			$\gamma_{\mathrm{LV}}$ (bottom).
			Columns show ground truth, reconstruction, and absolute error
			(left to right). The first two panels in each row share a
			color scale.
		}
		\label{fig:lv_parameter_fields}
	\end{figure*}
    
	\subsection{Van Der Pol Oscillator}
	\label{subsec:experiment_vdp}
	
	We consider the van der Pol oscillator with state-dependent damping
	\begin{equation}
		\left\{
		\begin{aligned}
			\frac{\mathrm d u}{\mathrm d t}
			&=v,\\[4pt]
			\frac{\mathrm d v}{\mathrm d t}
			&=\mu_{\mathrm V}(u,v)(1-u^2)v-u.
		\end{aligned}
		\right.
		\label{eq:experiment_vdp}
	\end{equation}
	Here, $u$ and $v$ denote displacement and velocity, respectively,
	and $\mu_{\mathrm V}$ is the unknown damping field. The true field is
	\begin{equation}
		\begin{aligned}
			\mu_{\mathrm V}^{*}(u,v)
			&=2\bigl[1+0.22f_{\mathrm V}(u,v)\bigr],\\[6pt]
			f_{\mathrm V}(u,v)
			&=0.65\sin(0.95u+0.35v)
			+0.35\tanh(0.75v-0.25u).
		\end{aligned}
		\label{eq:vdp_true_field}
	\end{equation}
	Since $|f_{\mathrm V}(u,v)|\le 1$, the true damping field
	$\mu_{\mathrm V}^{*}(u,v)$ lies in $[1.56,2.44]$.
	
	We use $10$ training trajectories and $2$ validation trajectories,
	each sampled at $520$ uniformly spaced times over $[0,18]$.
	The rectangular reconstruction domain $K$ has coordinate ranges
	$u\in[-3.047,2.900]$ and $v\in[-4.275,5.248]$. The boundary data
	comprise $820$ training samples and $204$ validation samples.
	
	We evaluate the damping field and the vector field on the same fixed
	$90\times90$ uniform Cartesian grid over $K$, including its boundary.
	The relative $L_2$ errors in the damping field and vector field are
	$0.637\%$ and $0.364\%$, respectively, averaged over three training
	runs. In \eqref{eq:experiment_vdp}, damping-field errors affect only
	the second component through the factor $(1-u^2)v$.
	Figures~\ref{fig:vdp_vector_field}
	and~\ref{fig:vdp_parameter_field} show the field reconstructions
	from one run.
	
	We test prediction from three initial states excluded from
	training and validation, using $500$ evaluation times over
	$[0,4]$. The mean pooled nRMSE across the three training runs is
	$0.0977\%$. Figure~\ref{fig:vdp_new_initial_conditions} shows
	predictions from one run for a separate set of illustrative
	initial states.
	
	\begin{figure*}[p]
		\centering
		
		\includegraphics[width=0.98\linewidth]
		{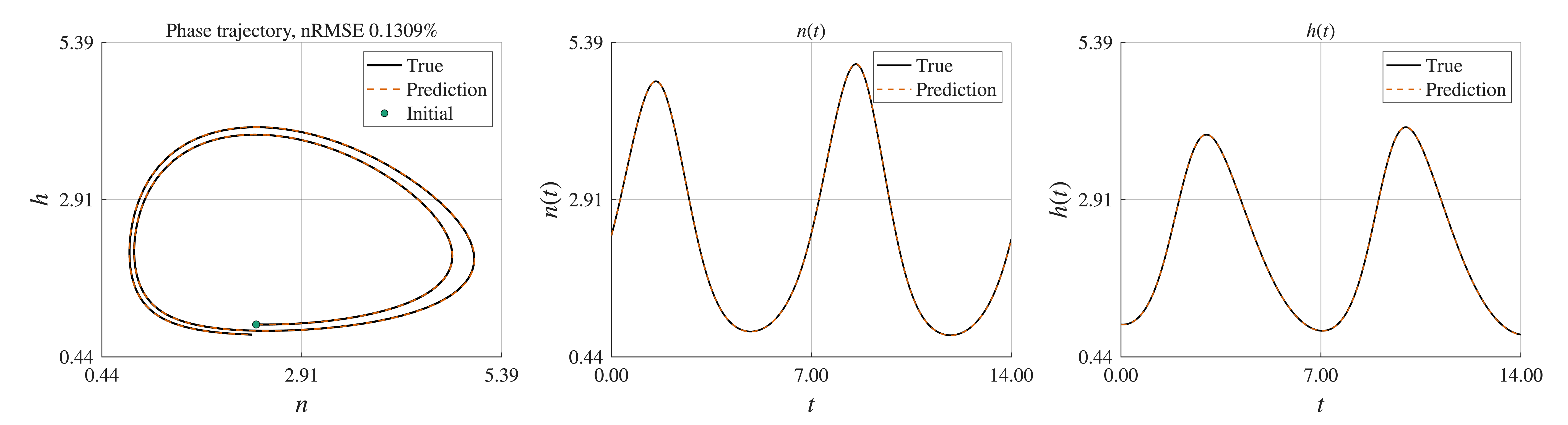}
		
		\includegraphics[width=0.98\linewidth]
		{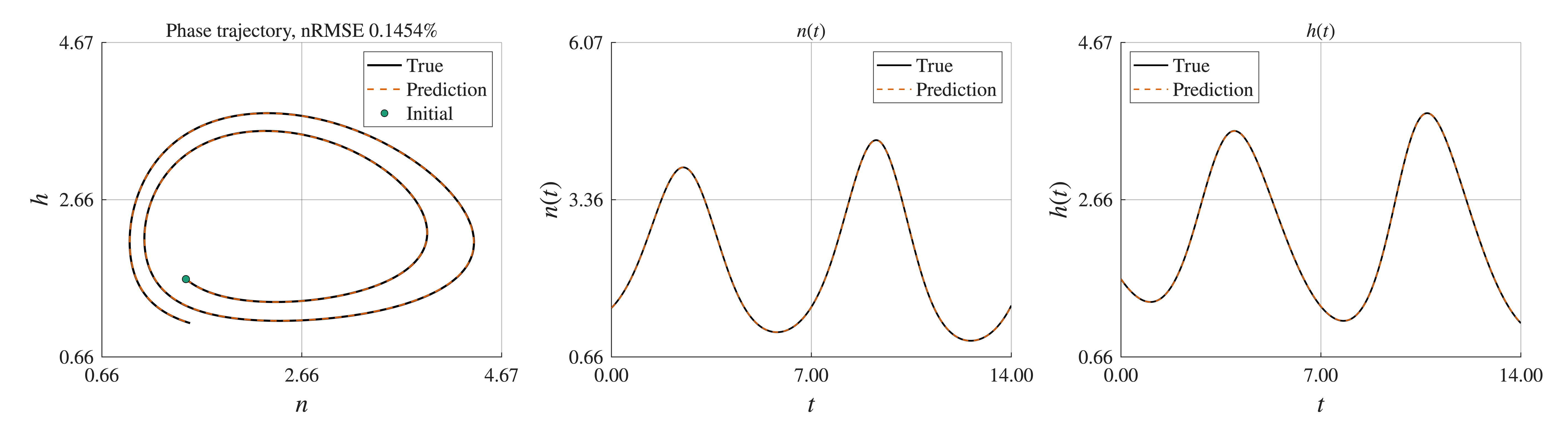}
		
		\includegraphics[width=0.98\linewidth]
		{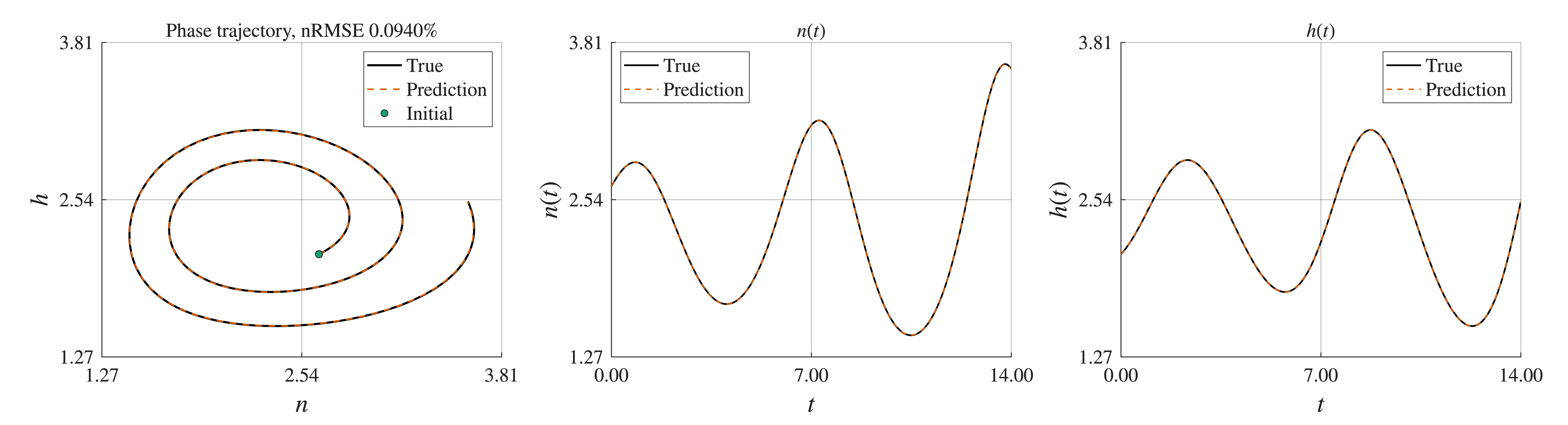}
		\caption{
			Lotka--Volterra trajectory predictions from
			$(2.35,0.95)$, $(1.50,1.65)$, and $(2.65,2.10)$
			(top to bottom) over $[0,14]$.
			Columns show the phase trajectory, $n(t)$, and $h(t)$.
			These initial states are separate from the
			independent test set.
		}
		\label{fig:lv_rollouts}
		
		\vspace{6mm}
		
		\includegraphics[
		width=\linewidth,
		height=0.32\textheight,
		keepaspectratio
		]{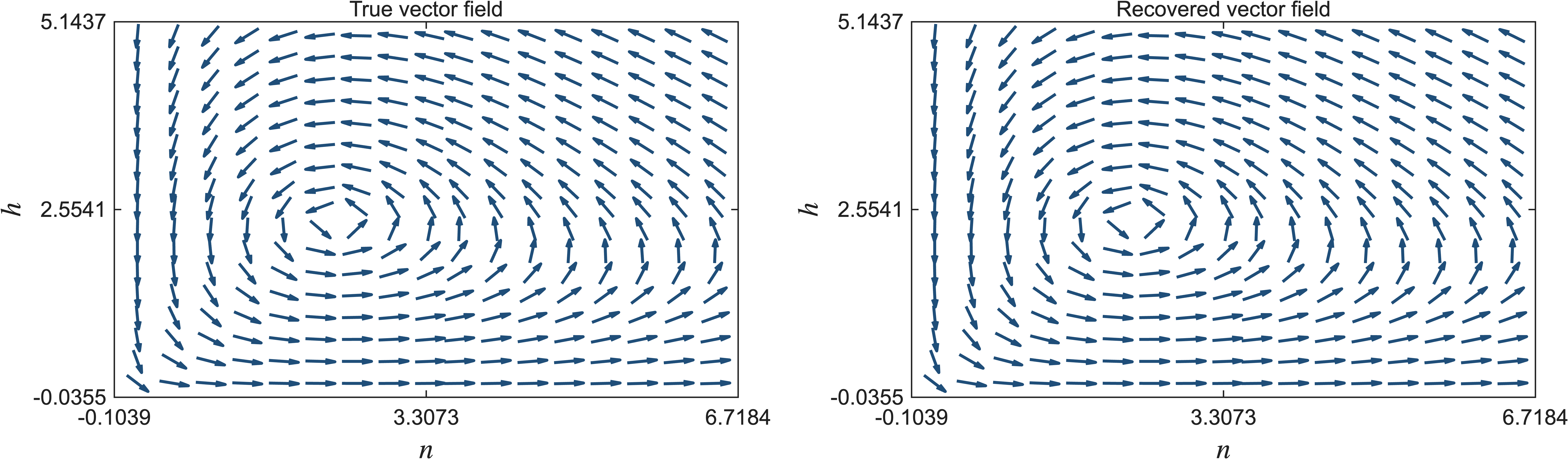}
		\caption{
			Lotka--Volterra vector fields: ground truth (left)
			and reconstruction (right).
			Arrows indicate the local flow direction.
		}
		\label{fig:lv_vector_field}
		
	\end{figure*}
	
	\subsection{Lotka--Volterra System}
	\label{subsec:experiment_lv}
	
	We consider predator--prey dynamics with state-dependent growth
	and mortality
	\begin{equation}
		\left\{
		\begin{aligned}
			\frac{\mathrm d n}{\mathrm d t}
			&=\alpha_{\mathrm{LV}}(n,h)n-\beta_{\mathrm{LV}}nh,\\
			\frac{\mathrm d h}{\mathrm d t}
			&=\delta_{\mathrm{LV}}nh-\gamma_{\mathrm{LV}}(n,h)h.
		\end{aligned}
		\right.
		\label{eq:experiment_lv}
	\end{equation}
	Here, $n,h>0$ denote prey and predator population densities,
	respectively. The interaction coefficients
	$\beta_{\mathrm{LV}}=0.55$ and $\delta_{\mathrm{LV}}=0.35$
	are known. The true growth and mortality fields are
	\begin{equation}
		\begin{aligned}
			\alpha_{\mathrm{LV}}^{*}(n,h)
			&=1.15\bigl[1+0.18f_\alpha(n,h)\bigr],\\[3pt]
			\gamma_{\mathrm{LV}}^{*}(n,h)
			&=0.85\bigl[1+0.16f_\gamma(n,h)\bigr],\\[6pt]
			f_\alpha(n,h)
			&=0.65\sin(0.95n-0.38h)
			+0.35\tanh\bigl(0.75(h-2.2)+0.18n\bigr),\\[3pt]
			f_\gamma(n,h)
			&=0.62\cos(0.50n+0.82h)
			+0.38\tanh\bigl(0.44n-0.62(h-2.1)\bigr).
		\end{aligned}
		\label{eq:lv_true_fields}
	\end{equation}
	Since $|f_\alpha(n,h)|\le 1$ and $|f_\gamma(n,h)|\le 1$, the true
	fields satisfy $\alpha_{\mathrm{LV}}^{*}(n,h)\in[0.943,1.357]$
	and $\gamma_{\mathrm{LV}}^{*}(n,h)\in[0.714,0.986]$.
	
	We use $10$ training trajectories and $2$ validation trajectories,
	each sampled at $360$ uniformly spaced times over $[0,14]$.
	The rectangular reconstruction domain $K$ has coordinate ranges
	$n\in[0.149,6.466]$ and $h\in[0.156,4.952]$.
	The boundary data provide values of both parameter fields at
	$818$ training locations and $202$ validation locations.
	
	On a fixed $80\times80$ uniform Cartesian grid over $K$,
	including its boundary, the relative $L_2$ errors in the
	growth, mortality, and vector fields are $0.0590\%$, $0.0414\%$,
	and $0.0761\%$, respectively, averaged over three training runs.
	Figures~\ref{fig:lv_parameter_fields} and~\ref{fig:lv_vector_field}
	display the reconstructed fields; all figures in this subsection
	report results from the same prespecified training run.
	
	We test prediction from three fixed initial states excluded from
	training and validation, using $500$ evaluation times over
	$[0,4]$. Across the three training runs, the mean pooled nRMSE over
	the full interval is $13.00\%$, with a sample standard
	deviation of $1.22$ percentage points. All three reference
	trajectories start inside $K$ and subsequently leave it.
	Approximately $98.5\%$ of the total standardized squared
	prediction error across the three runs occurs at times when
	the reference state lies outside $K$.
	Figure~\ref{fig:lv_rollouts} illustrates predictions over
	$[0,14]$ from a separate set of initial states.

	\subsection{Lorenz System}
	\label{subsec:experiment_lorenz}
	
	We consider the Lorenz system with three unknown state-dependent
	parameter fields,
	\begin{equation}
		\left\{
		\begin{aligned}
			\frac{\mathrm d\xi}{\mathrm dt}
			&=\sigma_{\mathrm L}(\mathbf x)(\eta-\xi),\\
			\frac{\mathrm d\eta}{\mathrm dt}
			&=\xi\bigl(\rho_{\mathrm L}(\mathbf x)-\zeta\bigr)-\eta,\\
			\frac{\mathrm d\zeta}{\mathrm dt}
			&=\xi\eta-\kappa_{\mathrm L}(\mathbf x)\zeta,
		\end{aligned}
		\right.
		\label{eq:experiment_lorenz}
	\end{equation}
	where $\mathbf x=(\xi,\eta,\zeta)^{\mathsf T}$, and
	$\sigma_{\mathrm L}$, $\rho_{\mathrm L}$, and $\kappa_{\mathrm L}$
	replace the constant parameters $\sigma$, $\rho$, and $\beta$ of
	the classical Lorenz system, respectively. The true parameter
	fields are smooth modulations of $3\%$--$5\%$ around the classical
	values $(10,28,8/3)$, given by
	\begin{equation}
		\begin{aligned}
			\sigma_{\mathrm L}^{*}(\mathbf x)
			&=10\bigl[1+0.05\sin(0.15\xi+0.08\eta)\bigr],\\
			\rho_{\mathrm L}^{*}(\mathbf x)
			&=28\bigl[1+0.03\tanh(0.10\eta-0.06\zeta)\bigr],\\
			\kappa_{\mathrm L}^{*}(\mathbf x)
			&=\frac{8}{3}
			\bigl[1+0.04\cos(0.08\xi+0.12\zeta)\bigr].
		\end{aligned}
		\label{eq:lorenz_smooth_truth}
	\end{equation}

	\begin{figure}[t]
		\centering
		\includegraphics[
		width=0.96\linewidth,
		height=0.20\textheight,
		keepaspectratio
		]{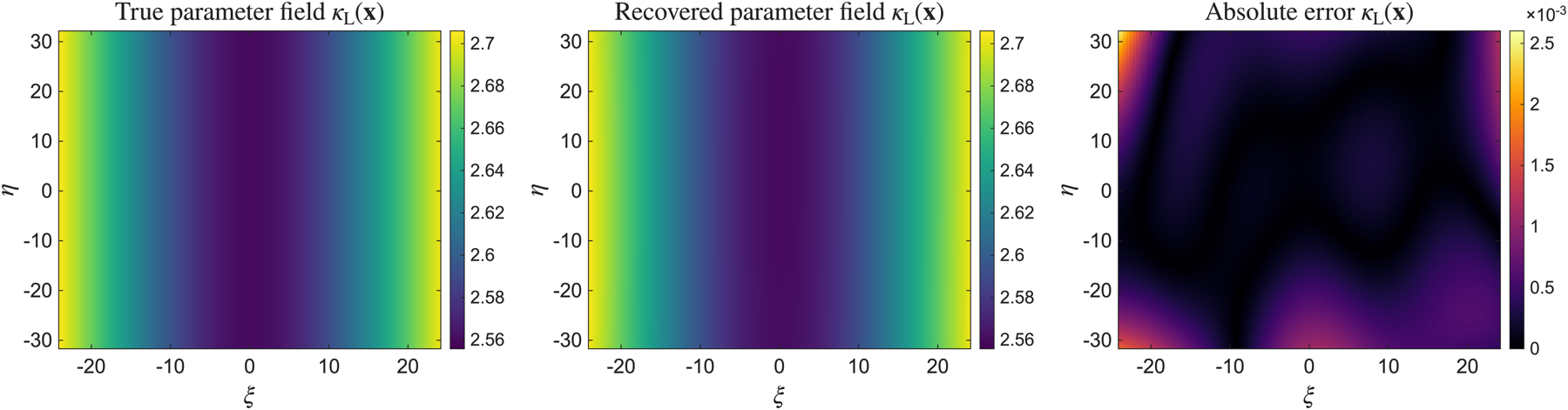}
		
		\par\vspace{1mm}
		\includegraphics[
		width=0.96\linewidth,
		height=0.20\textheight,
		keepaspectratio
		]{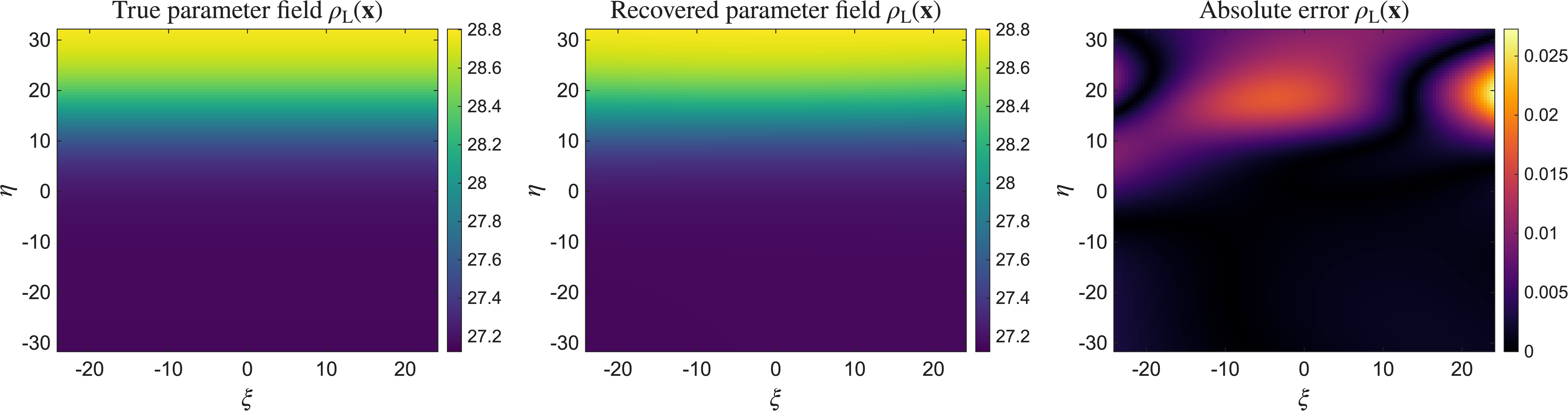}
		
		\par\vspace{1mm}
		\includegraphics[
		width=0.96\linewidth,
		height=0.20\textheight,
		keepaspectratio
		]{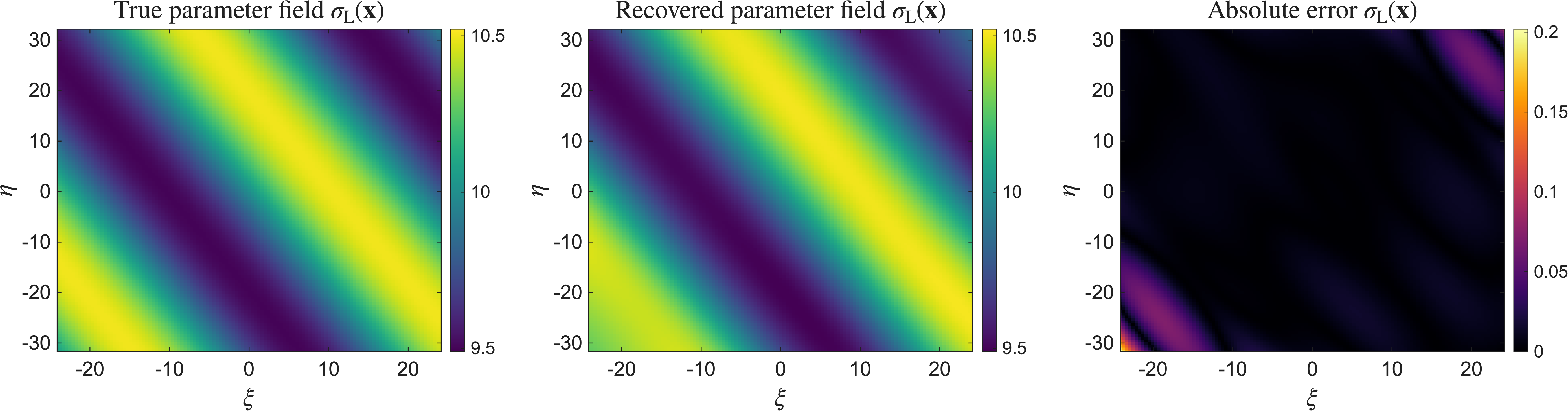}
		\caption{Lorenz parameter-field reconstruction on the slice
			$\zeta\approx26.022$. Rows show $\kappa_{\mathrm L}$,
			$\rho_{\mathrm L}$, and $\sigma_{\mathrm L}$ from top to
			bottom. Columns show ground truth, reconstruction, and absolute
			error. The first two panels in each row share a color scale.}
		\label{fig:lorenz_parameter}
	\end{figure}
	
	\begin{figure}[p]
		\centering
		\includegraphics[
		width=\linewidth,
		height=0.18\textheight,
		keepaspectratio
		]{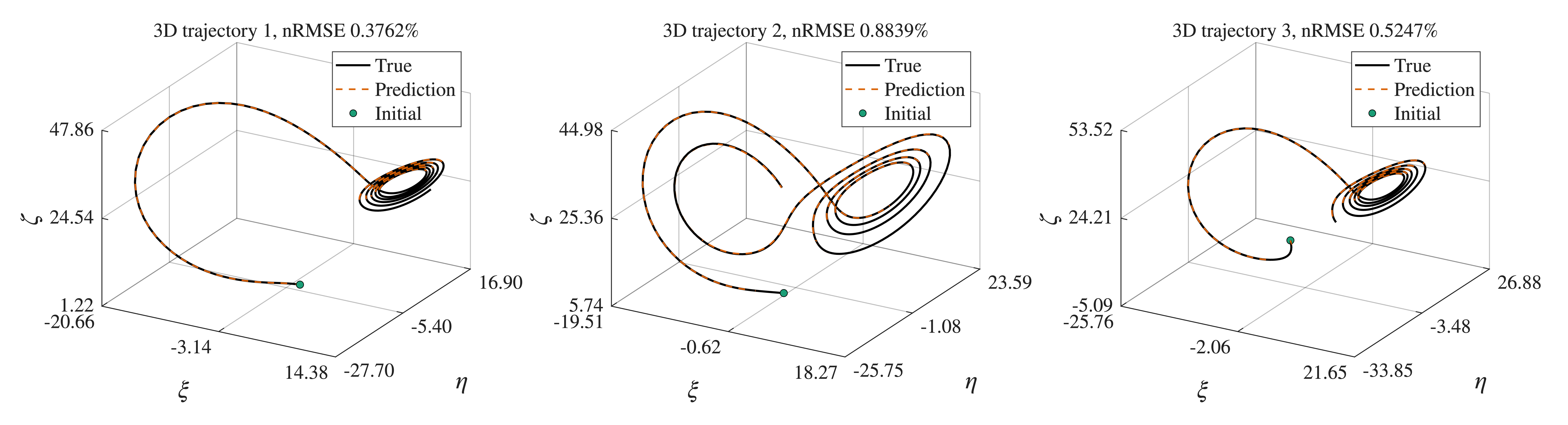}
		
		\includegraphics[
		width=\linewidth,
		height=0.18\textheight,
		keepaspectratio
		]{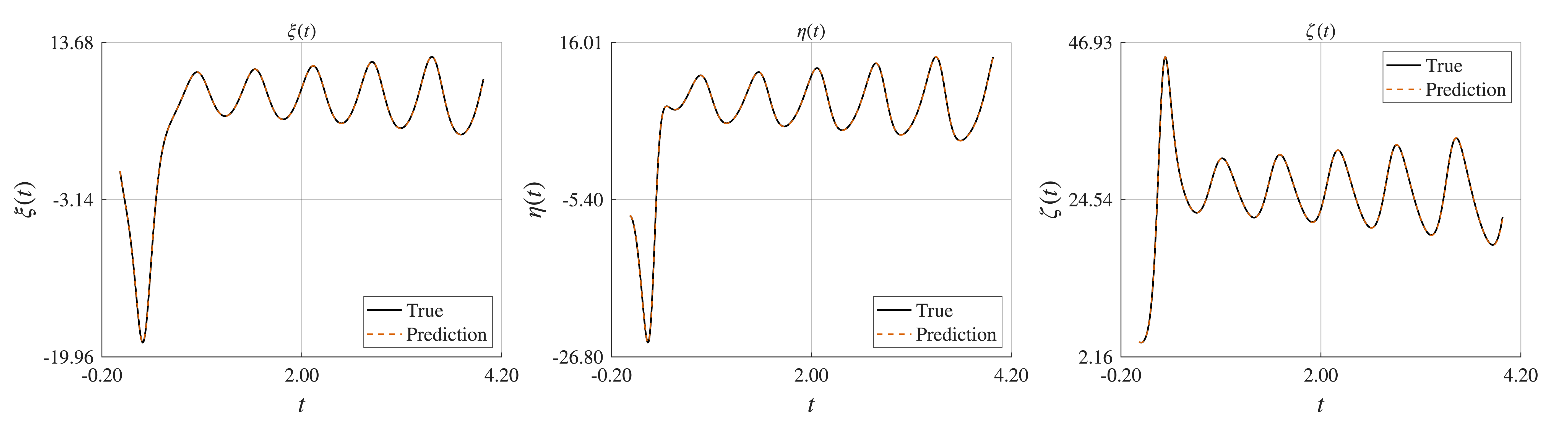}
		
		\includegraphics[
		width=\linewidth,
		height=0.18\textheight,
		keepaspectratio
		]{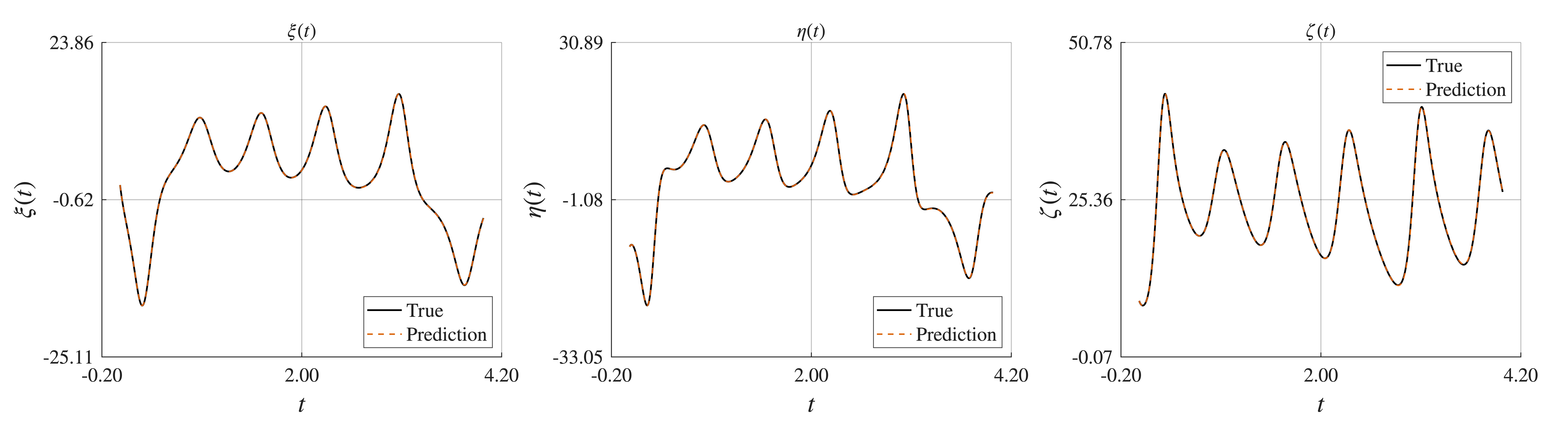}
		
		\includegraphics[
		width=\linewidth,
		height=0.18\textheight,
		keepaspectratio
		]{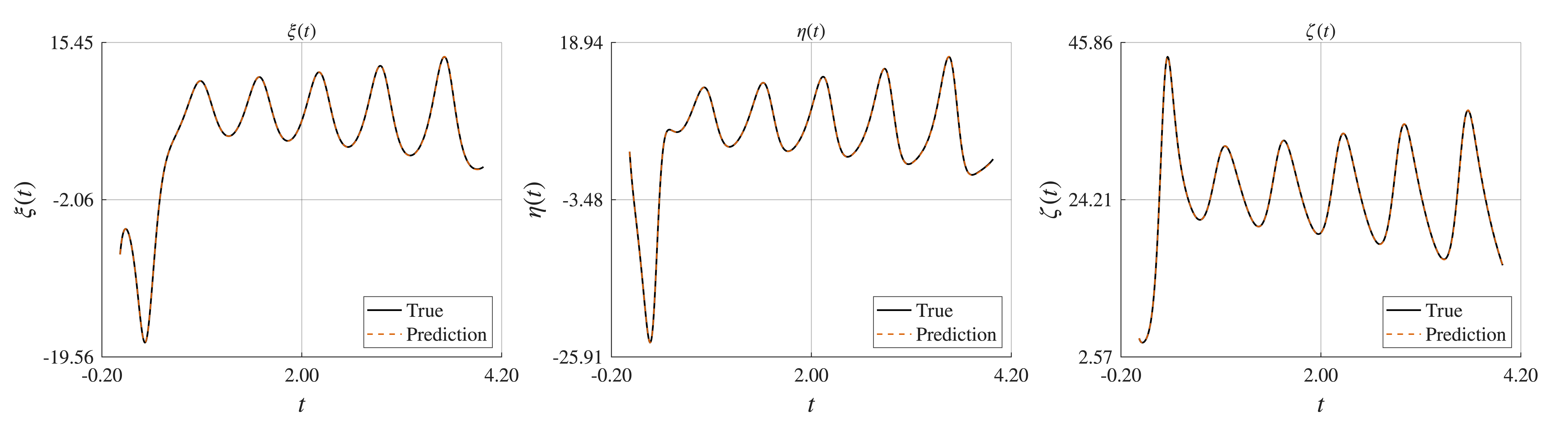}
		\caption{Reference and predicted Lorenz trajectories from
			three illustrative initial conditions over $[0,4]$.
			The top row shows the three-dimensional trajectories.
			The remaining rows show the corresponding time series in order
			from left to right, with columns corresponding to $\xi(t)$,
			$\eta(t)$, and $\zeta(t)$.
			The top-row titles report the nRMSE for each displayed trajectory.
			These initial conditions are separate from the $30$-case test set.}
		\label{fig:lorenz_trajectory}
	\end{figure}

	\begin{figure}[t]
		\centering
		\includegraphics[
		width=\linewidth,
		height=0.205\textheight,
		keepaspectratio
		]{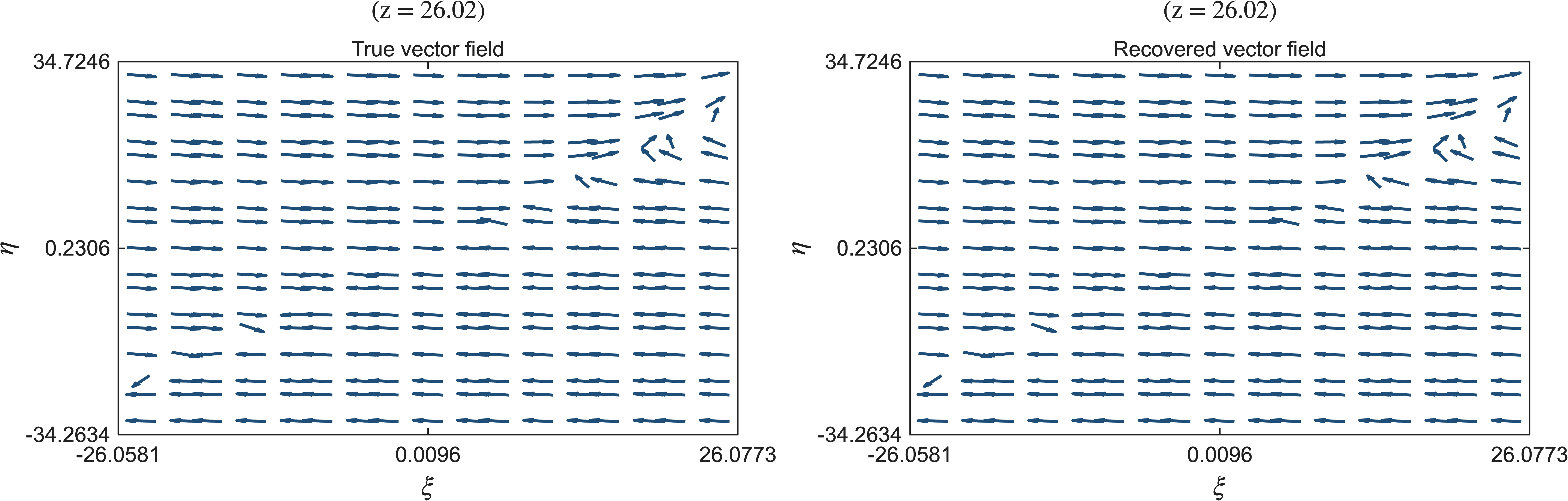}
		
		\par\vspace{1mm}
		\includegraphics[
		width=\linewidth,
		height=0.205\textheight,
		keepaspectratio
		]{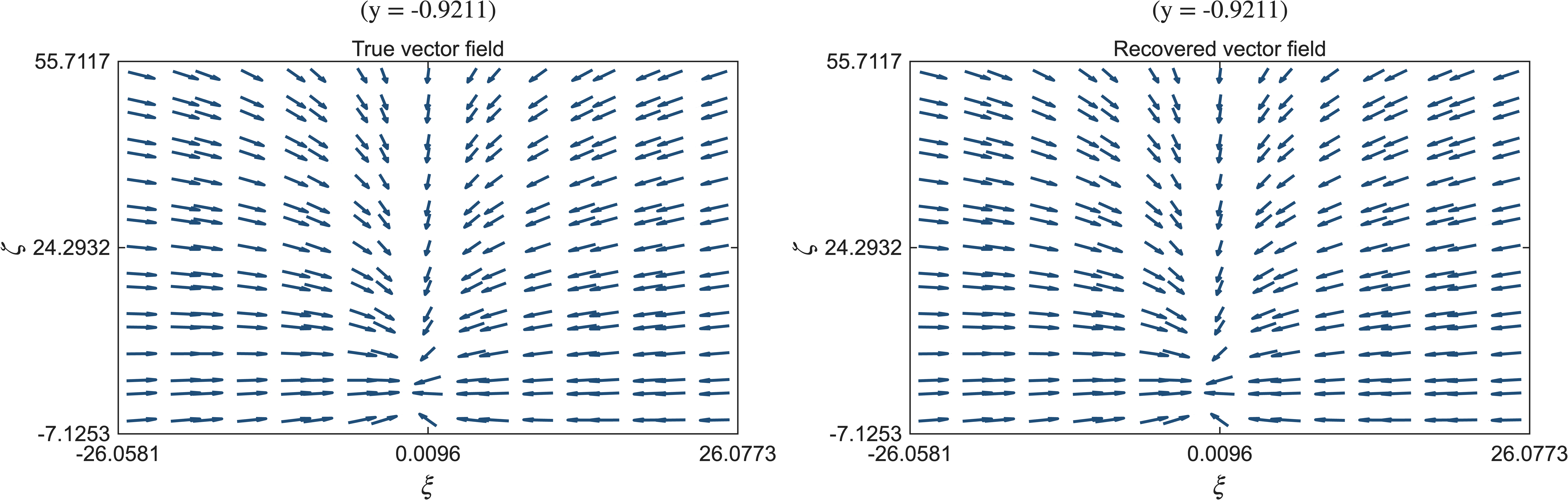}
		
		\par\vspace{1mm}
		\includegraphics[
		width=\linewidth,
		height=0.205\textheight,
		keepaspectratio
		]{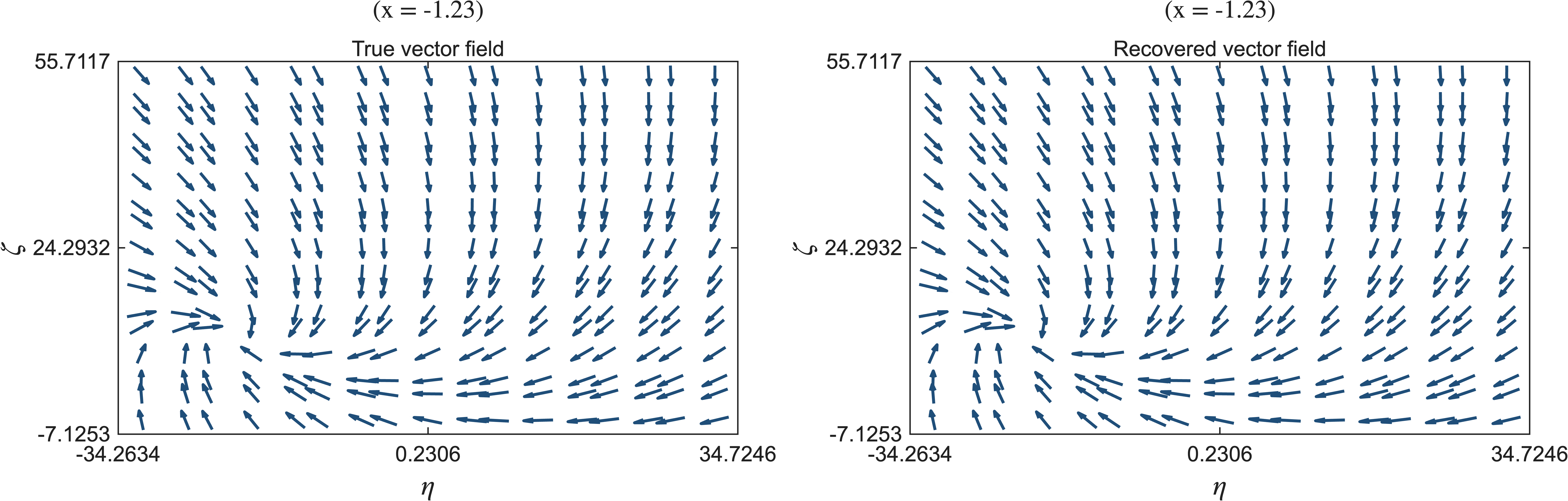}
		\caption{Lorenz vector-field slices in the
			$(\xi,\eta)$, $(\xi,\zeta)$, and $(\eta,\zeta)$ planes
			from top to bottom, with the remaining coordinate fixed at
			$\zeta\approx26.022$, $\eta\approx-0.921$, and
			$\xi\approx-1.230$, respectively. The left column shows
			ground truth, and the right column shows the reconstruction.
			Arrows show normalized directions of the in-plane vector
			components.}
		\label{fig:lorenz_vector}
	\end{figure}

	We use $221$ training trajectories and $39$ validation trajectories,
	each sampled at $440$ uniformly spaced times over $[0,12]$.
	The reconstruction domain is
	\begin{equation}
		K\approx[-22.973,\,24.146]\times[-31.708,\,32.169]
		\times[-4.798,\,53.384].
	\end{equation}
	The disjoint boundary sets contain $3072$ training locations
	and $1536$ validation locations, with values for all three
	parameter fields at each location.
	
	For reference calibration~\eqref{eq:reference_calibration}, we first retain samples with
	$|q_{\ell k}|>0.8$ and then keep ratios $r_{\ell k}/q_{\ell k}$
	between the empirical 2nd and 98th percentiles of those samples.
	Each parameter subnetwork and the auxiliary path network has
	two hidden layers of width $64$. The parameter-field
	representation~\eqref{eq:meth_input_coordinates} and \eqref{eq:meth_centered_log_field}
	uses $u_{\max}=1.5$ and $\gamma=0.15$.
	We use $400$ Adam updates for boundary initialization at a
	learning rate of $2\times10^{-3}$, followed by $6000$ joint
	Adam updates to minimize $0.5\mathcal L_{\mathrm{dyn}}+3\mathcal L_\partial$.
	The joint learning rate decays from $7\times10^{-4}$ to
	$2\times10^{-5}$ on a cosine schedule.
	
	We evaluate the parameter fields and vector field on the same
	fixed $28\times28\times28$ uniform Cartesian grid over $K$,
	including its boundary. The mean relative $L_2$ errors are
	$0.0774\%$ for the parameter fields and $0.0685\%$ for the vector
	field. For the parameter-field error, we first average the three
	componentwise errors for each model and then average over the five
	runs. Figures~\ref{fig:lorenz_parameter} and~\ref{fig:lorenz_vector}
	show the reconstructed fields on selected slices. All figures
	in this subsection show results from the same prespecified run.
	
	To assess recovery away from the training observations, let
	$\mathcal Y_{\mathrm{tr}}$ be the set of sampled training states
	and write $K=\prod_{k=1}^{3}[a_k,b_k]$. The normalized distance
	to the nearest training state is
	\begin{equation}
		d_{\mathrm{obs}}(\mathbf x)
		=
		\min_{\mathbf y\in\mathcal Y_{\mathrm{tr}}}
		\left[
		\sum_{k=1}^{3}
		\left(
		\frac{x_k-y_k}{b_k-a_k}
		\right)^2
		\right]^{1/2}.
		\label{eq:lorenz_observation_distance}
	\end{equation}
	Of the $17{,}576$ interior grid points, $12{,}567$ ($71.5\%$) satisfy
	$d_{\mathrm{obs}}(\mathbf x)>0.05$. The mean parameter-field
	error on this subset is $0.0698\%$, using the same averaging
	procedure.
	
	We evaluate prediction from $30$ initial conditions held out
	from training and model selection, and shared across all five
	runs. The mean pooled nRMSE is $5.40\%$ over $[0,4]$ at $201$
	evaluation times and $15.9\%$ over $[0,6]$ at $301$ evaluation
	times. Both scores cover the full prediction interval,
	including any excursions outside $K$. Figure~\ref{fig:lorenz_trajectory}
	shows predictions over $[0,4]$ from three additional initial
	conditions.
	
	\subsection{R\"ossler System}
	\label{subsec:experiment_rossler}
	
	We consider the R\"ossler system with state-dependent feedback,
	\begin{equation}
		\left\{
		\begin{aligned}
			\frac{\mathrm d r}{\mathrm d t}
			&=-s-z,\\
			\frac{\mathrm d s}{\mathrm d t}
			&=r+a_{\mathrm R}s,\\
			\frac{\mathrm d z}{\mathrm d t}
			&=b_{\mathrm R}
			+z\bigl(r-c_{\mathrm R}(\mathbf x)\bigr),
		\end{aligned}
		\right.
		\label{eq:experiment_rossler}
	\end{equation}
	where $\mathbf x=(r,s,z)^{\mathsf T}$,
	$a_{\mathrm R}=b_{\mathrm R}=0.2$ are known constants, and
	$c_{\mathrm R}$ is the only unknown parameter field.
	The true field is a smooth modulation of up to $12\%$ around
	the classical value $5.7$, given by
	\begin{equation}
		\begin{aligned}
			c_{\mathrm R}^{*}(\mathbf x)
			&=5.7\bigl[1+0.15\psi(\mathbf x)\bigr],\\[6pt]
			\psi(\mathbf x)
			&=0.5\sin(0.4r+0.7s-0.2z)
			+0.3\cos(0.2r-0.5z).
		\end{aligned}
		\label{eq:experiment_rossler_truth}
	\end{equation}
	
	\begin{figure*}[t]
		\centering
		\includegraphics[
		width=0.98\linewidth,
		height=0.20\textheight,
		keepaspectratio
		]{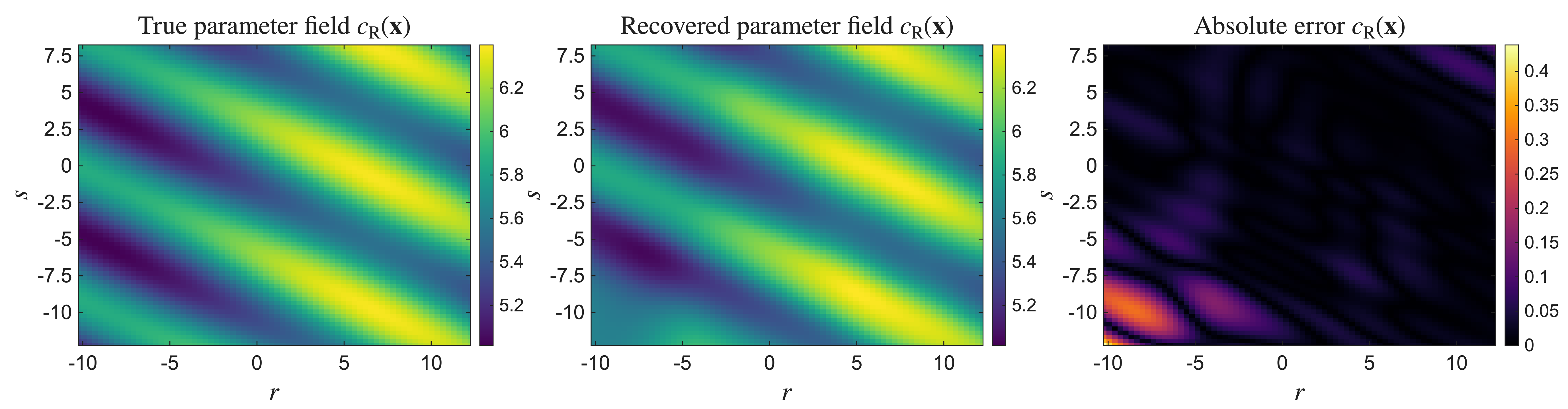}
		
		\par\vspace{1mm}
		\includegraphics[
		width=0.98\linewidth,
		height=0.20\textheight,
		keepaspectratio
		]{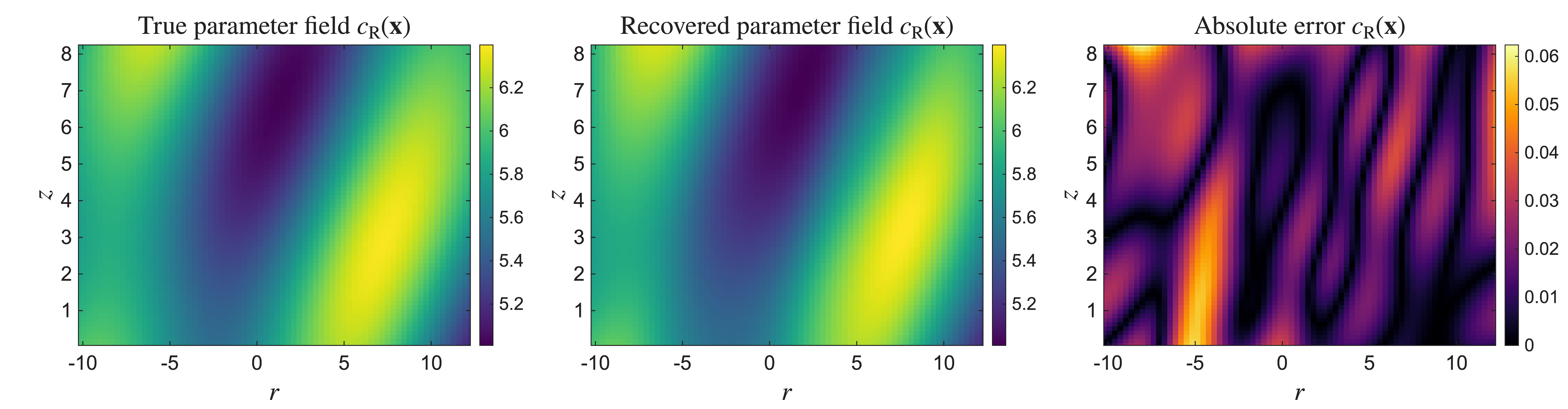}
		
		\par\vspace{1mm}
		\includegraphics[
		width=0.98\linewidth,
		height=0.20\textheight,
		keepaspectratio
		]{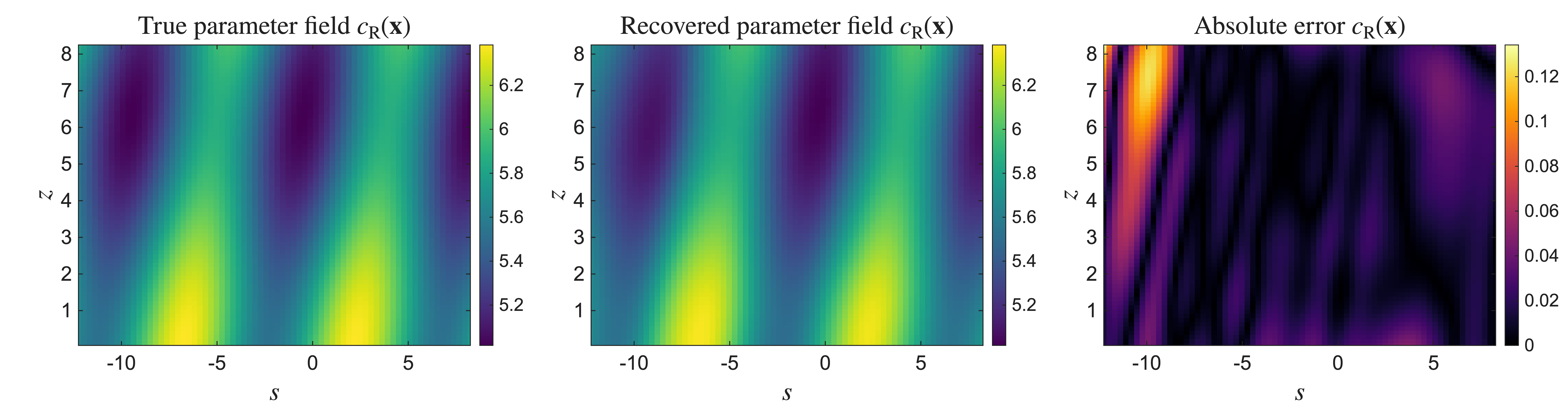}
		\caption{R\"ossler feedback field $c_{\mathrm R}$ on the
			$(r,s)$, $(r,z)$, and $(s,z)$ slices (top to bottom),
			with $z\approx2.676$, $s\approx-1.106$, and $r\approx0.0872$,
			respectively. Columns show ground truth, reconstruction,
			and absolute error. Ground truth and reconstruction share
			a color scale within each row.}
		\label{fig:rossler_parameter}
	\end{figure*}
	
	\begin{figure*}[p]
		\centering
        \hspace*{0.2cm}
		\includegraphics[
		width=0.98\linewidth,
		height=0.17\textheight,
		keepaspectratio
		]{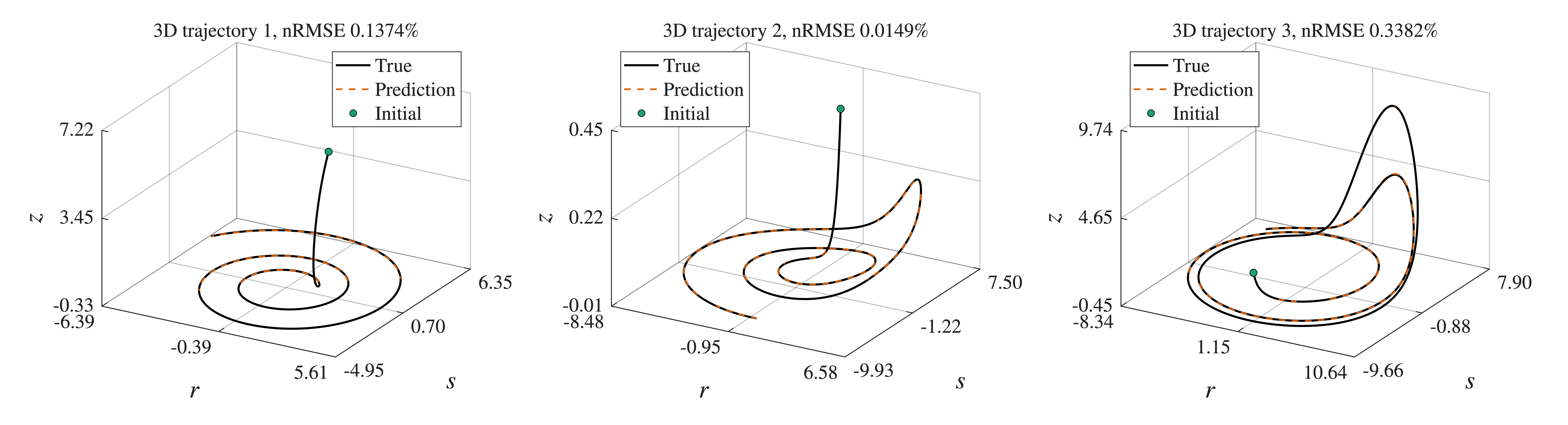}
		
		\par\vspace{1mm}
		\includegraphics[
		width=0.98\linewidth,
		height=0.17\textheight,
		keepaspectratio
		]{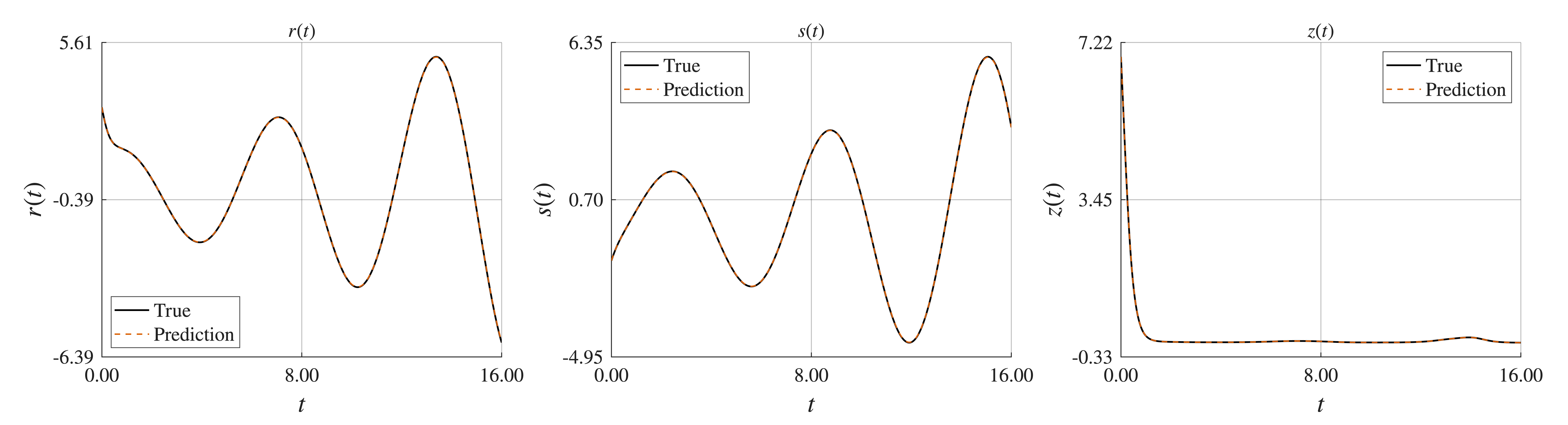}
		
		\par\vspace{1mm}
		\includegraphics[
		width=0.98\linewidth,
		height=0.17\textheight,
		keepaspectratio
		]{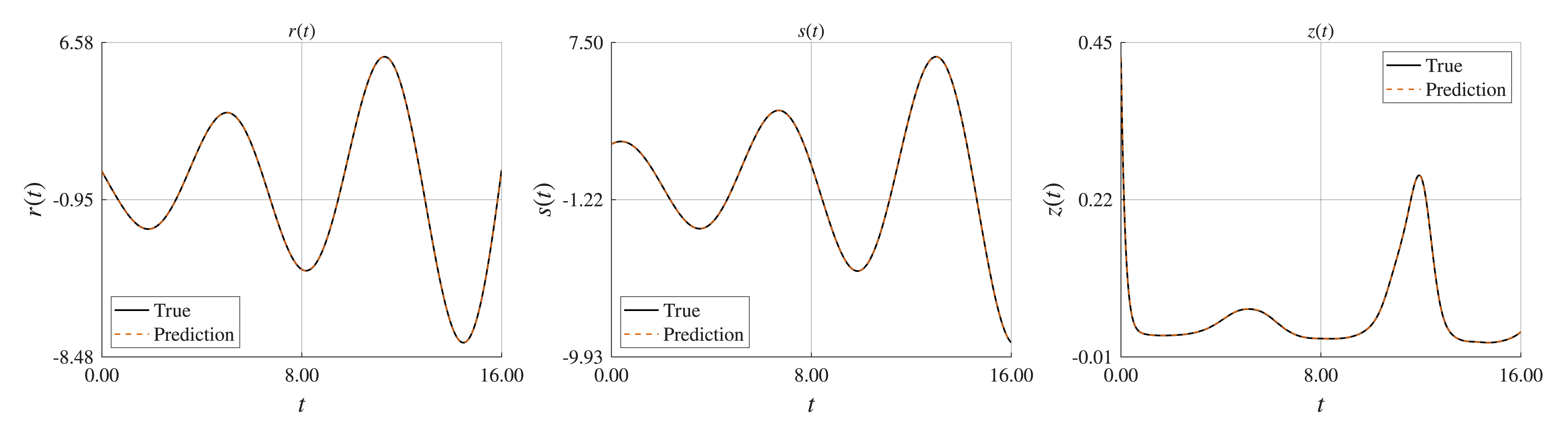}
		
		\par\vspace{1mm}
		\includegraphics[
		width=0.98\linewidth,
		height=0.17\textheight,
		keepaspectratio
		]{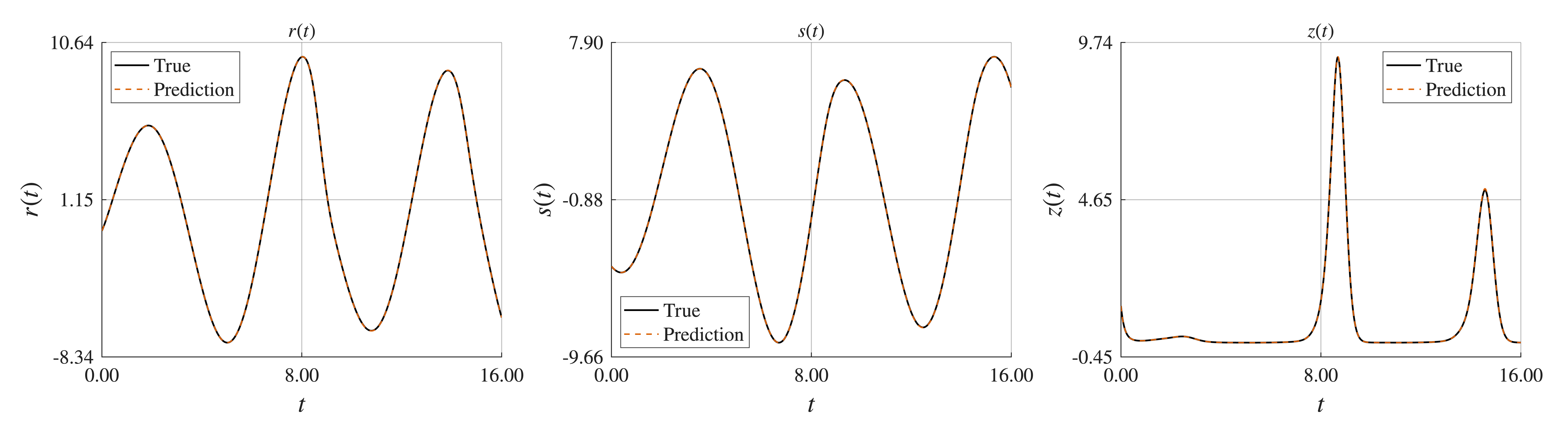}
		
		\caption{R\"ossler predictions over $[0,16]$ for three
			illustrative initial states chosen after evaluation.
			The first and third trajectories start from the
			$30$-case test set, while the second comes from a separate
			pool of $12$ held-out candidates. The top
			row compares the reference and predicted trajectories
			in three dimensions. The lower rows show $r(t)$, $s(t)$,
			and $z(t)$ for the corresponding cases, in the order shown
			from left to right in the top row. From left to right, the single-trajectory nRMSEs are
			$0.1374\%$, $0.0149\%$, and $0.3382\%$, computed over
			all $1997$ output times and all three state components.}
		\label{fig:rossler_prediction}
	\end{figure*}
	
	\begin{figure*}[t]
		\centering
		\includegraphics[
		width=\linewidth,
		height=0.205\textheight,
		keepaspectratio
		]{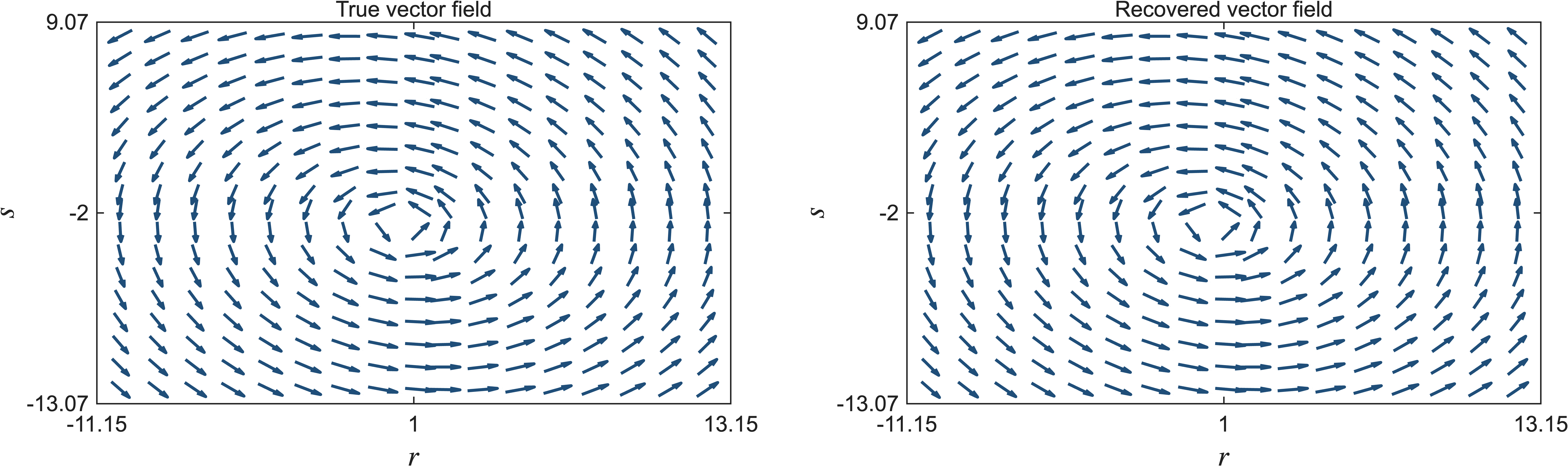}
		
		\par\vspace{1mm}
		\includegraphics[
		width=\linewidth,
		height=0.205\textheight,
		keepaspectratio
		]{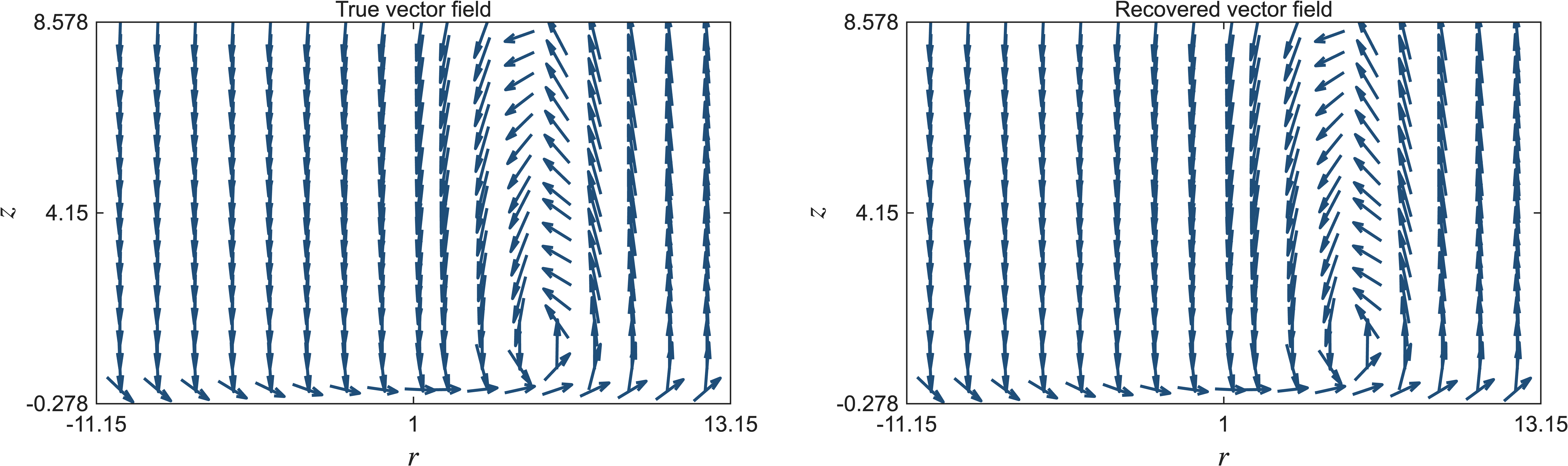}
		
		\par\vspace{1mm}
		\includegraphics[
		width=\linewidth,
		height=0.205\textheight,
		keepaspectratio
		]{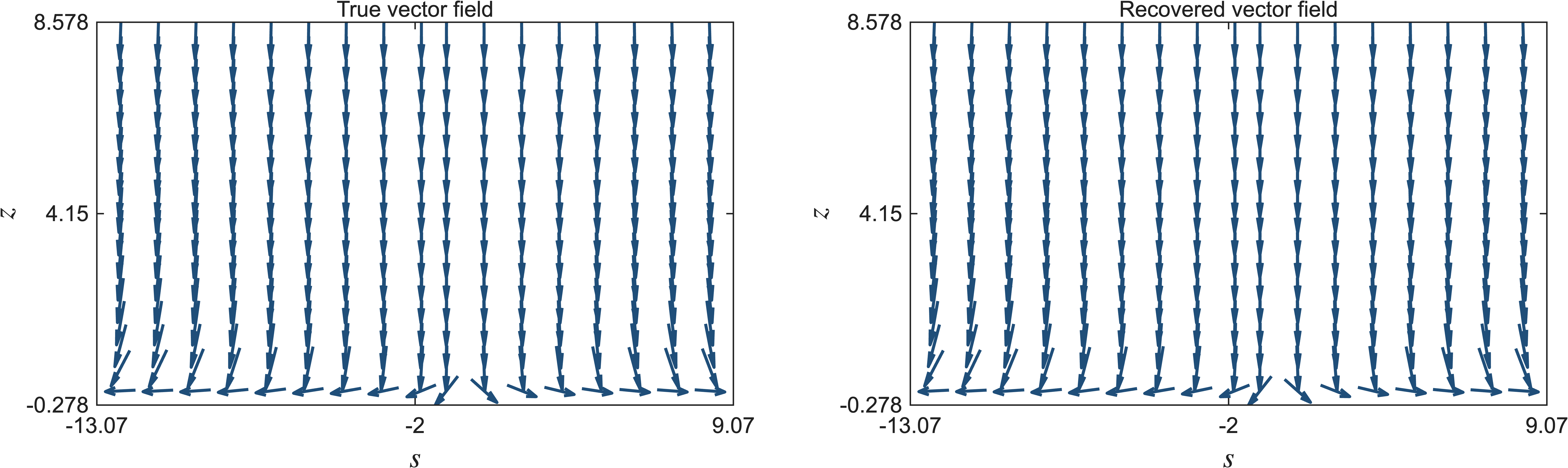}
		\caption{Ground truth (left) and reconstruction (right) of the
			R\"ossler vector fields on the slices in
			Figure~\ref{fig:rossler_parameter}. Arrows show normalized
			in-plane directions.}
		\label{fig:rossler_vector}
	\end{figure*}
	
	The $510$ training and $90$ validation trajectories are each
	sampled at $640$ uniformly spaced times over $[0,16]$.
	The reconstruction domain is
	$K=[-10.25,\,12.25]\times[-12.25,\,8.25]\times[0.05,\,8.25]$.
	Retaining only observations in $K$ leaves $58{,}944$ training
	states and $10{,}332$ validation states. Observation intervals
	are formed only between consecutive samples within each
	retained segment. The disjoint boundary sets contain $4096$
	training locations and $3072$ validation locations, each
	providing a value of $c_{\mathrm R}$.
	
	On a fixed set of $50{,}000$ points sampled independently and
	uniformly in $K$, the mean relative $L_2$ errors over three
	independent training runs are $0.786\%$ for $c_{\mathrm R}$ and
	$0.597\%$ for the vector field. The vector-field norm includes
	all three components. Figures~\ref{fig:rossler_parameter}
	and~\ref{fig:rossler_vector} show field slices from the same
	prespecified run, which is also used in
	Figure~\ref{fig:rossler_prediction}.
	
	We evaluate all three trained models from the same $30$ initial
	states held out from training and model selection. From each
	initial state, we integrate the reference and reconstructed
	systems forward with the eighth-order Dormand--Prince solver
	(DOP853), using relative and absolute tolerances of $10^{-9}$
	and $10^{-11}$, respectively, and a maximum step size of
	$0.05$. We compare trajectories at $500$ uniformly spaced
	output times over $[0,4]$ and $1997$ over $[0,16]$, with the
	same output spacing. The mean pooled nRMSE across the three
	runs is $12.84\%$ over $[0,4]$ and $19.44\%$ over $[0,16]$.
	Both scores cover the full evaluation interval across all $30$
	test initial states, including any trajectory portions outside
	$K$. Figure~\ref{fig:rossler_prediction} illustrates
	predictions over $[0,16]$ from three held-out initial states.

    Across the four nonlinear systems, the reconstructed parameter fields
    closely match the true fields, while finite-time prediction accuracy
    varies across systems and prediction horizons. To evaluate the
    generality of the framework beyond these smooth variations, we first
    test it on Lorenz systems with localized perturbations, piecewise
    fields, and constant parameters in Section~\ref{sec5}. We then
    examine in Section~\ref{sec:dynamical_properties} whether the
    reconstructed systems preserve key long-term dynamical properties
    throughout the evolution.
    
	\section{Reconstruction across Parameter Structures}
	\label{sec5}

	We test the Lorenz reconstruction on localized perturbations (L1 and L2),
	piecewise fields, and constant parameters. To capture finer spatial
	variations in the localized cases, the parameter subnetworks use four
	hidden layers of width 160 for L1 and L2, and two hidden layers of
	width 64 for the piecewise and constant cases.

	\begin{figure}[p]
		\centering
		\includegraphics[
		width=0.95\linewidth,
		height=0.90\textheight,
		keepaspectratio
		]{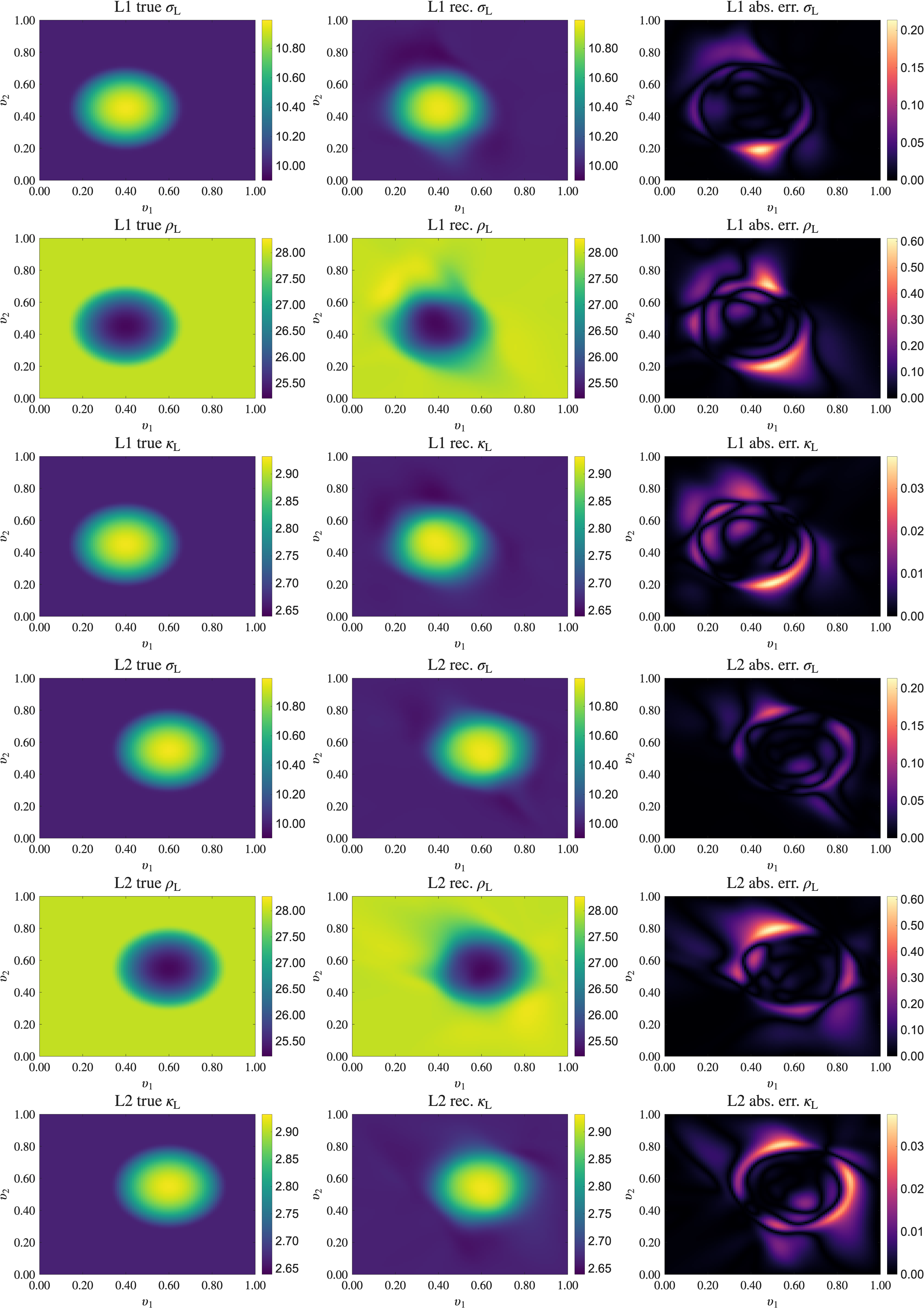}
		\caption{Localized Lorenz parameter fields on the normalized
			slice $\upsilon_3=0.5$. The top three rows show L1 and the bottom
			three show L2. Within each case, the rows correspond to
			$\sigma_{\mathrm L}$, $\rho_{\mathrm L}$, and $\kappa_{\mathrm L}$,
			and the columns show ground truth, reconstruction, and pointwise
			absolute error. For each parameter, the true and reconstructed
			fields share one color scale across both cases, while the
			absolute errors use a separate color scale.}
		\label{fig:lorenz_local_slices}
	\end{figure}
    
	\subsection{Localized Perturbations with Identical Boundary Data}
	\label{sec:local_perturbations}
	
	To test whether trajectory observations help distinguish interior
	perturbations under identical boundary data, we place the same
	compactly supported perturbation at two locations in the domain $K$
	of Section~\ref{subsec:experiment_lorenz}.
	Let $\boldsymbol\Theta=(\sigma_{\mathrm L},\rho_{\mathrm L},
	\kappa_{\mathrm L})^{\mathsf T}$ and
	$\boldsymbol\Theta_0=(10,28,8/3)^{\mathsf T}$.
	In normalized coordinates
	$\upsilon_j=(x_j-K_j^-)/(K_j^+-K_j^-)$,
	where $K_j^-$ and $K_j^+$ are the lower and upper coordinate bounds
	of $K$, cases L1 and L2 correspond to $k=1,2$, with support radius
	$0.30$ and centers
	$\mathbf{c}_1=(0.40,0.45,0.45)^{\mathsf T}$ and
	$\mathbf{c}_2=(0.60,0.55,0.55)^{\mathsf T}$, respectively.
	With $\chi_k(\mathbf{x})
	=\sum_{j=1}^{3}[(\upsilon_j-c_{k,j})/0.30]^2$, the parameter field
	and its bump function are given by
	\begin{equation}
			\boldsymbol\Theta^{*,(k)}(\mathbf{x}) =
			\boldsymbol\Theta_0 + M_k(\mathbf{x})
			\left(1,-2.8,\frac{4}{15}\right)^{\mathsf T},
    \end{equation}
    and
    \begin{equation}
			M_k(\mathbf{x}) =
			\begin{cases}
				\displaystyle
				\exp\!\left(
				1-\frac{1}{1-\chi_k(\mathbf{x})}
				\right),
				& \chi_k(\mathbf{x})<1,\\[4pt]
				0,
				& \chi_k(\mathbf{x})\geq 1.
			\end{cases}
		\label{eq:lorenz_local_fields}
	\end{equation}
	Since $M_k(\mathbf{x})=1$ at the center of each perturbation, the peak perturbations are $+10\%$,
	$-10\%$, and $+10\%$ of the baseline values in $\sigma_{\mathrm L}$,
	$\rho_{\mathrm L}$, and $\kappa_{\mathrm L}$, respectively.
	Both perturbations are supported strictly inside $K$, so both
	fields equal $\boldsymbol\Theta_0$ on $\partial K$. Both the centers
	and the supports are withheld from training.
	
	Each case uses 221 training trajectories, 39 validation trajectories,
	and 30 independent test trajectories. Each training and validation
	trajectory is sampled at 440 uniformly spaced times over $[0,12]$.
	The two cases share the initial-condition split, observation times,
	and boundary sampling locations. All three parameter values are
	given at each of the 3072 training and 1536 validation boundary
	locations. The slice plots are evaluated on grids separate from the
	volume evaluation set, while the final volume evaluation and the
	volume diagnostics performed during model development share the same
	50,000 points. We select a common network width for L1 and L2 and a
	checkpoint for each case using the composite validation score in
	Equation~\eqref{eq:meth_validation_score}, and we report one run per
	case.
	
	Both cases are evaluated on the same fixed set $\mathcal Q$
	of 50,000 points sampled uniformly in $K$. For vector-valued fields
	$\mathbf{f}$ and $\mathbf{g}$ on an evaluation set $\mathcal A$,
	define the relative $L_2$ error
	\begin{equation}
		\mathcal E_{\mathcal A}(\mathbf{f},\mathbf{g})
		=
		\left[
		\frac{
			\sum_{\mathbf{x}\in\mathcal A}
			\|\mathbf{f}(\mathbf{x})-\mathbf{g}(\mathbf{x})\|_2^2
		}{
			\sum_{\mathbf{x}\in\mathcal A}
			\|\mathbf{g}(\mathbf{x})\|_2^2
		}
		\right]^{1/2}.
		\label{eq:lorenz_relative_error}
	\end{equation}
	With $\widehat{\boldsymbol\Theta}^{(k)}$ denoting the reconstructed
	field, the joint full-field errors
	$\mathcal E_{\mathcal Q}
	(\widehat{\boldsymbol\Theta}^{(k)},\boldsymbol\Theta^{*,(k)})$
	are 0.247\% for L1 and 0.322\% for L2. On the sampled
	support $\mathcal S_k=\{\mathbf{x}\in\mathcal Q:\chi_k(\mathbf{x})<1\}$,
	we subtract the common background to measure the error relative
	to the perturbation,
	\begin{equation}
		E_{\mathrm{pert}}^{(k)} = \mathcal E_{\mathcal S_k} \left(
		\widehat{\boldsymbol\Theta}^{(k)}-\boldsymbol\Theta_0,\,
		\boldsymbol\Theta^{*,(k)}-\boldsymbol\Theta_0 \right),
		\label{eq:lorenz_local_perturbation_error}
	\end{equation}
	which gives 12.8\% for L1 and 17.1\% for L2.
	Figure~\ref{fig:lorenz_local_slices} shows that, under identical
	boundary data, the L1 and L2 reconstructions capture the
	perturbations at their respective interior locations on the slice
	$\upsilon_3=0.5$. For the same checkpoints,
	Table~\ref{tab:extended_results_cn} reports componentwise
	parameter-field errors and joint vector-field errors on $\mathcal Q$.

	\begin{figure}[t]
		\centering
		
		\includegraphics[
		width=\linewidth,
		height=\textheight,
		keepaspectratio
		]{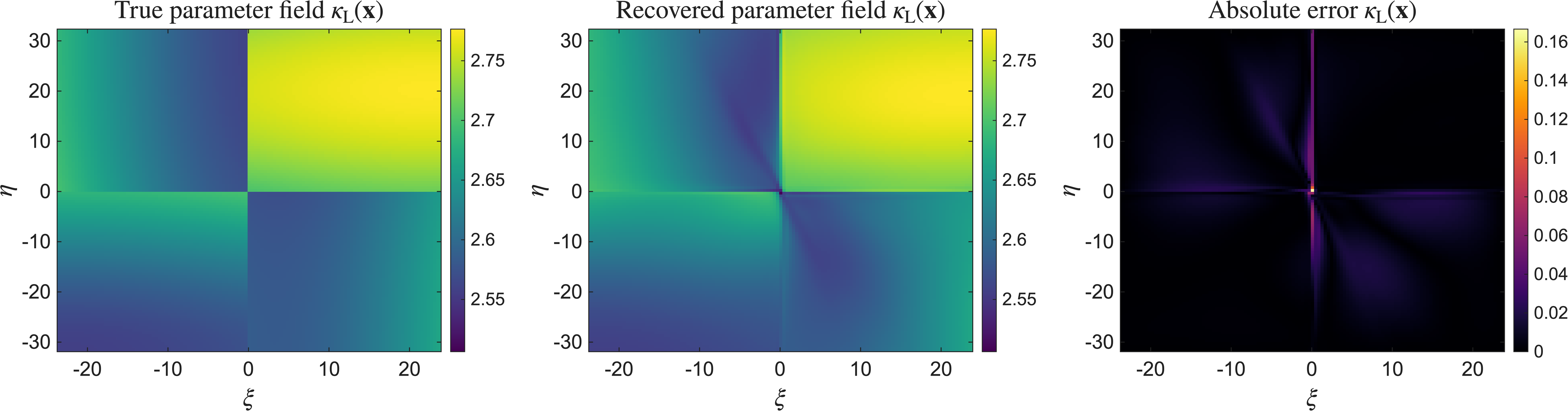}
		
		\par\vspace{1mm}
		\includegraphics[
		width=\linewidth,
		height=\textheight,
		keepaspectratio
		]{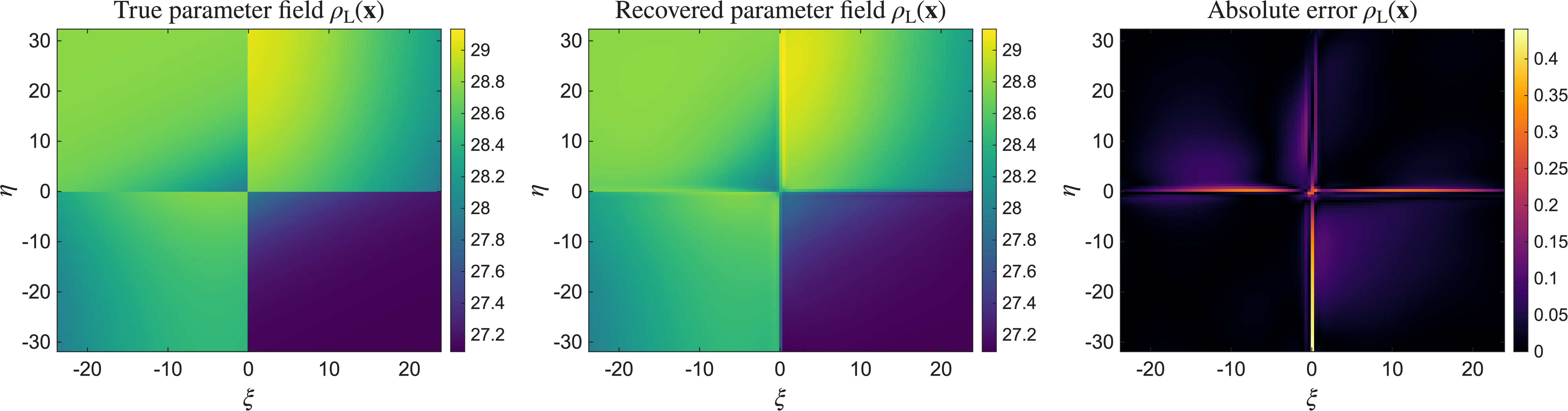}
		
		\par\vspace{1mm}
		\includegraphics[
		width=\linewidth,
		height=\textheight,
		keepaspectratio
		]{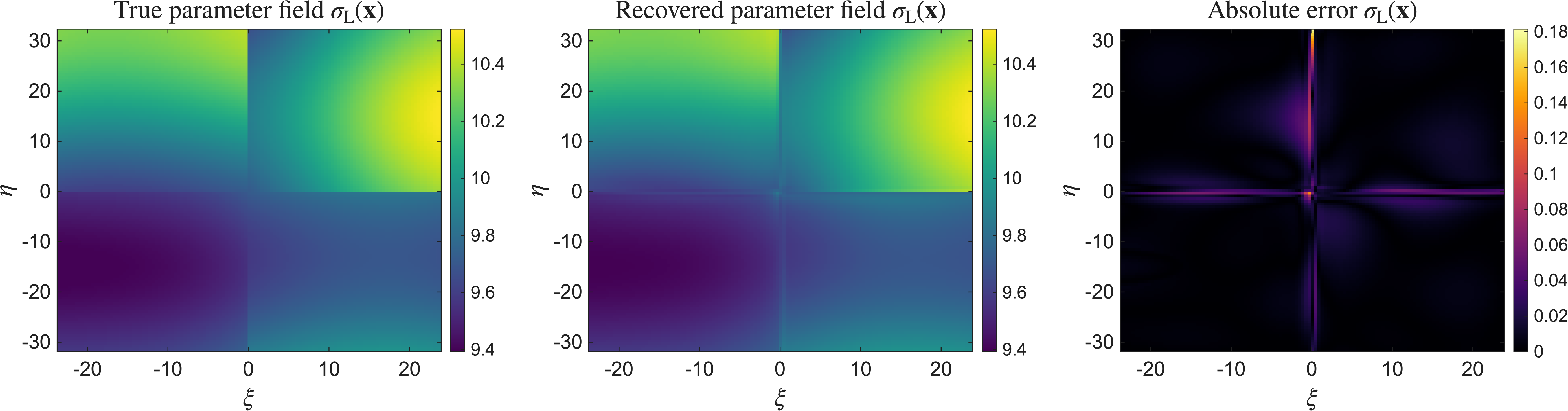}
		\caption{Piecewise Lorenz parameter fields on the slice $\zeta\approx24.274$. Rows show $\kappa_{\mathrm L}$, $\rho_{\mathrm L}$, and $\sigma_{\mathrm L}$, and columns show ground truth, reconstruction, and pointwise absolute error. Within each row, the ground truth and reconstruction share a color scale, while the absolute error uses a separate scale.}
		\label{fig:pw_parameter_fields}
	\end{figure}
	
	\begin{figure}[t]
		\centering
		\includegraphics[
		width=\linewidth,
		height=0.205\textheight,
		keepaspectratio
		]{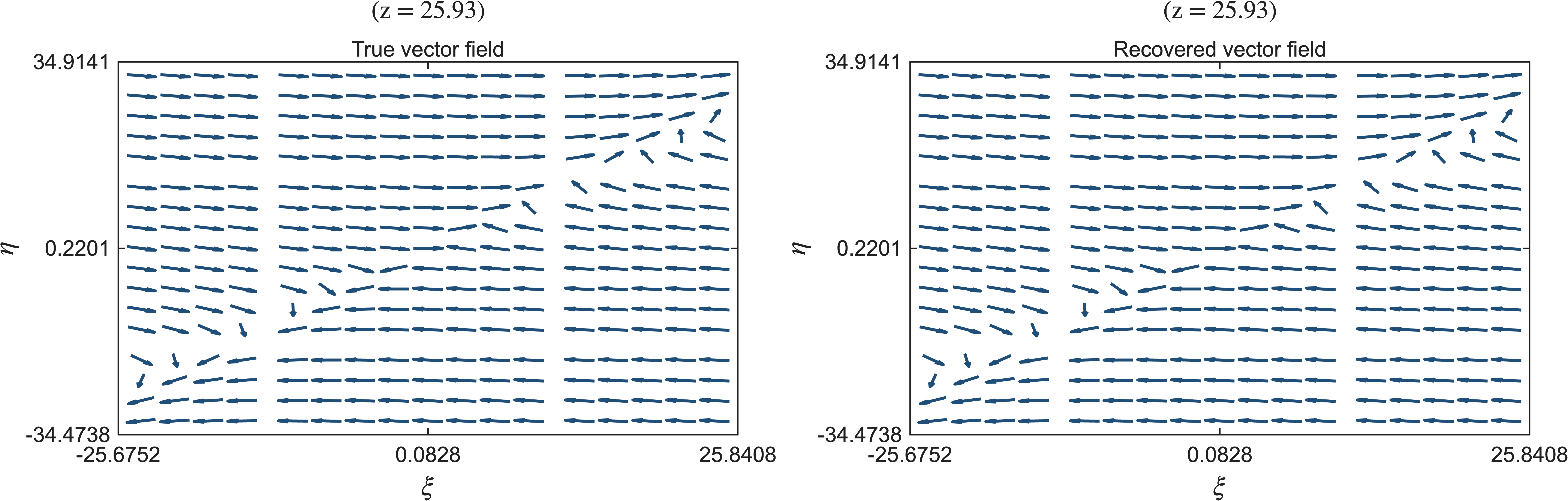}
		
		\par\vspace{1mm}
		\includegraphics[
		width=\linewidth,
		height=0.205\textheight,
		keepaspectratio
		]{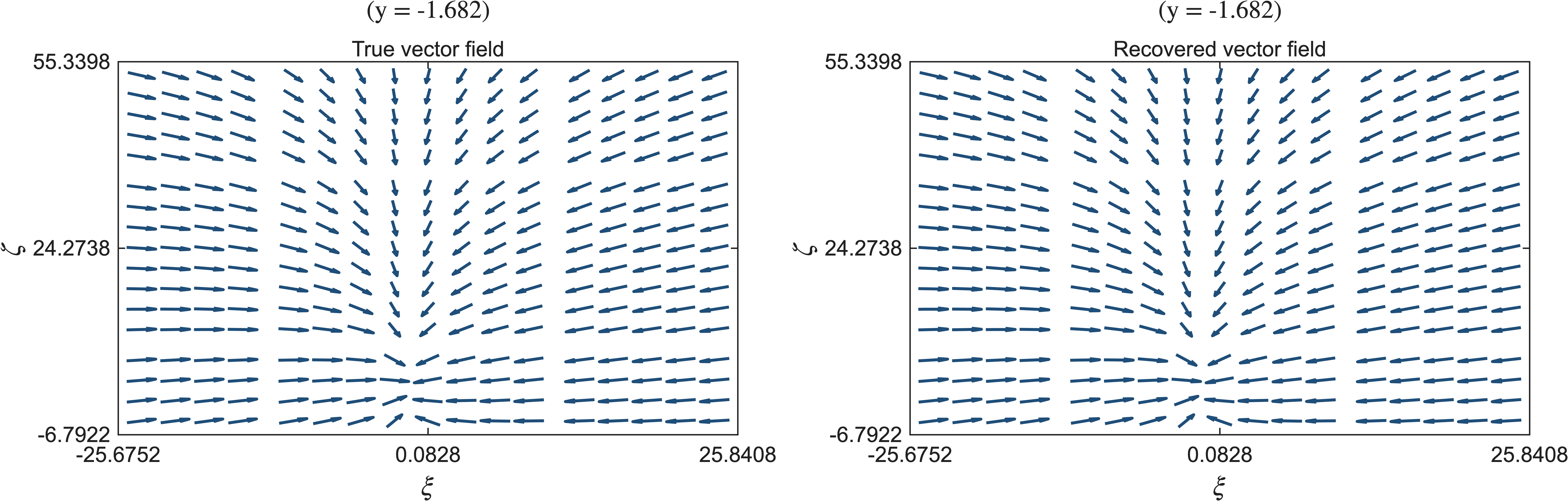}
		
		\par\vspace{1mm}
		\includegraphics[
		width=\linewidth,
		height=0.205\textheight,
		keepaspectratio
		]{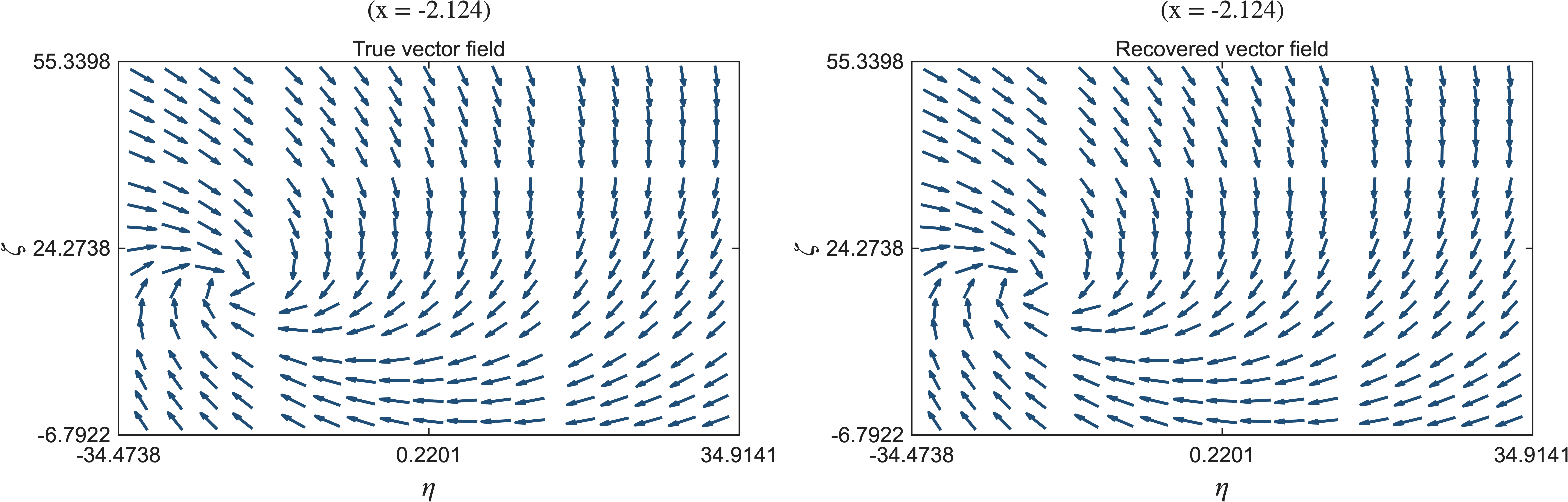}
		\caption{True and reconstructed vector-field sections in the $(\xi,\eta)$, $(\xi,\zeta)$, and $(\eta,\zeta)$ planes (top to bottom), with the remaining coordinate fixed at $\zeta\approx25.933$, $\eta\approx-1.682$, and $\xi\approx-2.124$, respectively. A common arrow scale is used within each true/reconstructed pair, preserving relative projected magnitudes.}
		\label{fig:pw_vector_fields}
	\end{figure}

	\begin{figure}[t]
		\centering
        \hspace*{0.3cm}
		\includegraphics[
		width=0.98\linewidth,
		height=0.20\textheight,
		keepaspectratio
		]{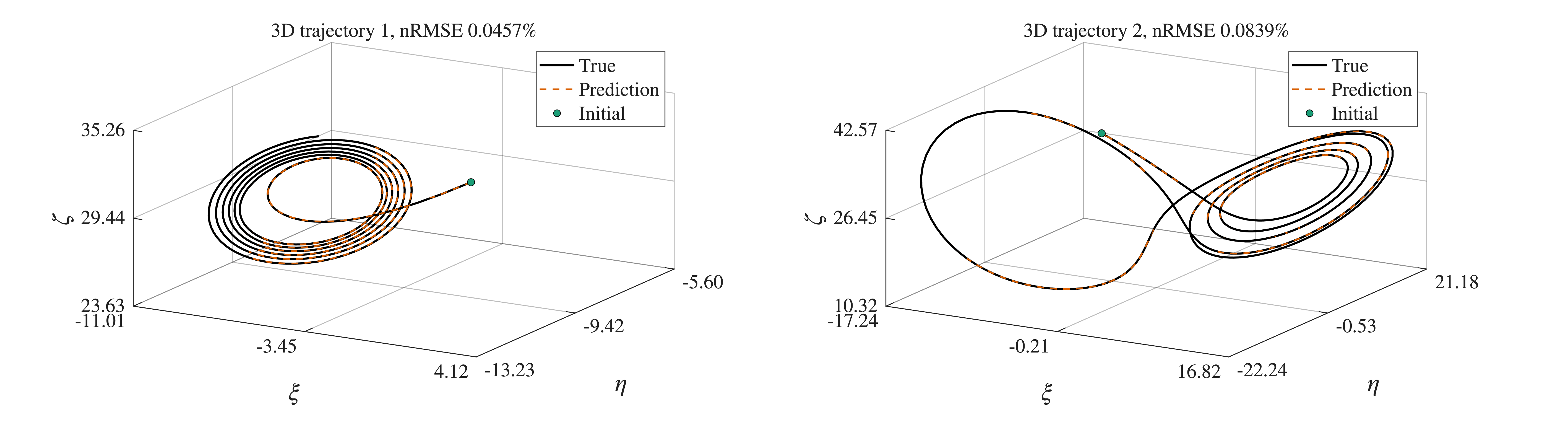}
		
		\par\vspace{3mm}
		\includegraphics[
		width=0.98\linewidth,
		height=0.20\textheight,
		keepaspectratio
		]{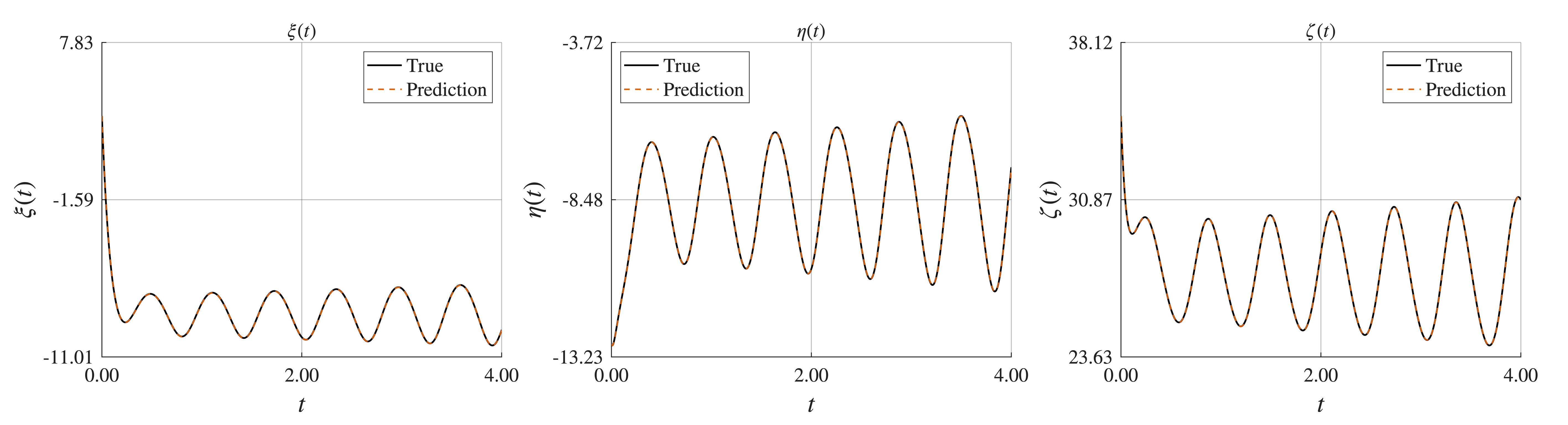}
		
		\par\vspace{3mm}
		\includegraphics[
		width=0.98\linewidth,
		height=0.20\textheight,
		keepaspectratio
		]{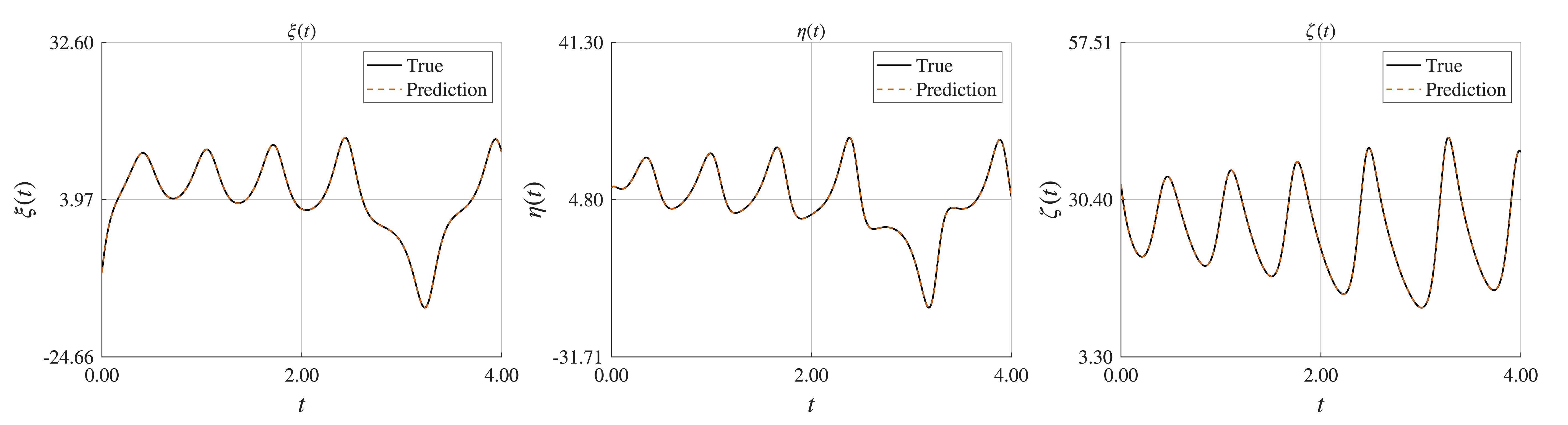}
		\caption{Selected prediction examples for the piecewise Lorenz system over $[0,4]$. The top row shows the three-dimensional trajectories, and the remaining rows show the corresponding state histories. From 128 candidates, we retain trajectories whose $\xi$- and $\zeta$-spans are both at least 10. Within each group defined by the sign of time-averaged $\xi$, the eligible trajectory with the lowest relative $L_2$ error is shown.}
		\label{fig:pw_trajectories}
	\end{figure}
    
	\subsection{Piecewise Fields with Unknown Partitions}
	\label{sec:piecewise_fields}
	
	We reconstruct piecewise Lorenz fields whose partition labels
	and interface locations are withheld during training. For
	$\mathbf{x}=(\xi,\eta,\zeta)^{\mathsf T}$, let
	$\mathcal C_c(u)=\min\{c,\max\{-c,u\}\}$ ($c>0$) be the
	clipping operator. The dimensionless modulations are
	\begin{equation}
		g_\sigma(\mathbf{x})=
		\begin{cases}
			0.046\tanh(0.075\xi-0.030\zeta)+0.016\sin(0.105\eta),
			& \xi\eta\geq 0,\\[4pt]
			-0.042\cos(0.065\eta+0.035\zeta)+0.012\sin(0.090\xi),
			& \xi\eta<0,
		\end{cases}
		\label{eq:pw_gsigma}
	\end{equation}
	\begin{equation}
		g_\rho(\mathbf{x})=
		\begin{cases}
			0.027\sin(0.060\xi+0.075\zeta)+0.012\tanh(0.055\eta),
			& \xi\eta\geq 0,\\[4pt]
			0.030\tanh(-0.055\xi+0.070\eta)-0.009\cos(0.055\zeta),
			& \xi\eta<0,
		\end{cases}
		\label{eq:pw_grho}
	\end{equation}
	\begin{equation}
		g_\kappa(\mathbf{x})=
		\begin{cases}
			0.035\cos(0.060\eta-0.050\zeta)+0.006\sin(0.070\xi),
			& \xi\eta\geq 0,\\[4pt]
			-0.036\sin(0.070\xi+0.055\zeta)-0.005\tanh(0.060\eta),
			& \xi\eta<0.
		\end{cases}
		\label{eq:pw_gkappa}
	\end{equation}
	The true parameter fields are
	\begin{equation}
		\begin{aligned}
			\sigma_{\mathrm L}^{*}(\mathbf{x})
			&=10\bigl[1+\mathcal C_{0.060}
			(g_\sigma(\mathbf{x}))\bigr],\\
			\rho_{\mathrm L}^{*}(\mathbf{x})
			&=28\bigl[1+\mathcal C_{0.040}
			(g_\rho(\mathbf{x}))\bigr],\\
			\kappa_{\mathrm L}^{*}(\mathbf{x})
			&=\frac{8}{3}\bigl[1+\mathcal C_{0.045}
			(g_\kappa(\mathbf{x}))\bigr],
		\end{aligned}
		\label{eq:pw_true_fields}
	\end{equation}
	which bound the relative perturbations within $\pm 6.0\%$,
	$\pm 4.0\%$, and $\pm 4.5\%$ of the baseline values for
	$\sigma_{\mathrm L}^{*}$, $\rho_{\mathrm L}^{*}$, and
	$\kappa_{\mathrm L}^{*}$, respectively. The reference solver
	selects the branch by the sign of $\xi\eta$ at each
	right-hand-side evaluation, including internal Runge--Kutta
	stages. It uses the $\xi\eta\geq 0$ branch at $\xi\eta=0$
	and crosses interfaces without event location or restarts.
	
	The domain is $K\approx[-23.767,\,23.933]\times[-31.904,\,32.344]
	\times[-4.491,\,53.039]$. We generate 135 training and 24
	validation trajectories using adaptive RK45 at relative and
	absolute tolerances of $10^{-9}$ and $10^{-11}$, without a
	step-size cap. Each trajectory is sampled at 320 uniformly
	spaced times over $[0,10]$. We use 27,648 boundary locations
	for training and 1536 for validation. Interior parameter values
	are withheld during training. Results are reported for one
	trained model.

	Table~\ref{tab:extended_results_cn} reports parameter-field
	and vector-field errors on 50,000 fixed evaluation points
	in $K$. On the slice $\zeta\approx24.274$, the errors are
	concentrated near the switching interfaces, with a maximum
	absolute error of 0.167 for $\kappa_{\mathrm L}$
	(Figure~\ref{fig:pw_parameter_fields}).
	Figure~\ref{fig:pw_vector_fields} compares the in-plane
	vector components on three orthogonal slices.
	
	For 30 independent test initial states, we integrate the
	reference and reconstructed systems over $[0,4]$ using DOP853
	with relative and absolute tolerances of $10^{-10}$ and
	$10^{-12}$ and a maximum step size of 0.025. Over 500
	uniformly spaced output times, the pooled normalized
	root-mean-square error (nRMSE) is 17.7478\%.
	The median single-trajectory nRMSE is 1.4997\%, with first
	and third quartiles of 0.2962\% and 8.7666\%, respectively.

	Figure~\ref{fig:pw_trajectories} shows two of the 98 additional
	trajectories in the pool of 128 visualization candidates,
	which also includes the 30 test trajectories. The
	single-trajectory nRMSEs are 0.0457\% for the left panel and
	0.0839\% for the right panel. For these two trajectories, tightening
	the relative and absolute tolerances to $2\times10^{-12}$ and
	$2\times10^{-14}$ at the same step-size cap changed each state
	component by less than $10^{-7}$ at every output time in both
	systems.

	\begin{table*}[t]
		\centering
		\caption{Parameter-field and vector-field relative $L_2$ errors (\%)
			for the localized, piecewise, and constant Lorenz cases.
			L1, L2, and Piecewise report one trained model per case,
			evaluated on their respective fixed sets of 50,000
			three-dimensional points.
			C1--C3 report arithmetic means over five training runs
			per case, evaluated on a shared fixed set of 512
			three-dimensional points.
			Parameter errors are normalized componentwise by the
			corresponding true-field norms; vector-field errors
			use a joint norm over all three dynamical components.
			Errors are computed separately for each model before
			averaging across runs.}
		\label{tab:extended_results_cn}
		\vspace{3pt}
		\begingroup
		\small
		\linespread{1}\selectfont
		\setlength{\tabcolsep}{3pt}
		\renewcommand{\arraystretch}{1.25}
		\begin{tabular*}{\textwidth}
			{@{\extracolsep{\fill}}ccccc@{}}
			\toprule[1pt]
			Case
			& $\sigma_{\mathrm L}$ error (\%)
			& $\rho_{\mathrm L}$ error (\%)
			& $\kappa_{\mathrm L}$ error (\%)
			& Vector error (\%) \\
			\midrule[0.4pt]
			L1
			& 0.178 & 0.254 & 0.280 & 0.168 \\
			L2
			& 0.222 & 0.333 & 0.291 & 0.203 \\
			Piecewise
			& 0.143 & 0.165 & 0.313 & 0.124 \\
			C1
			& 0.000684 & 0.000591 & 0.00117 & 0.00120 \\
			C2
			& 0.000621 & 0.000927 & 0.00103 & 0.00138 \\
			C3
			& 0.000564 & 0.000443 & 0.00102 & 0.000839 \\
			\bottomrule[1pt]
		\end{tabular*}
		\endgroup
	\end{table*}

	\begin{figure}[t]
		\centering
		\includegraphics[width=0.95\linewidth]
		{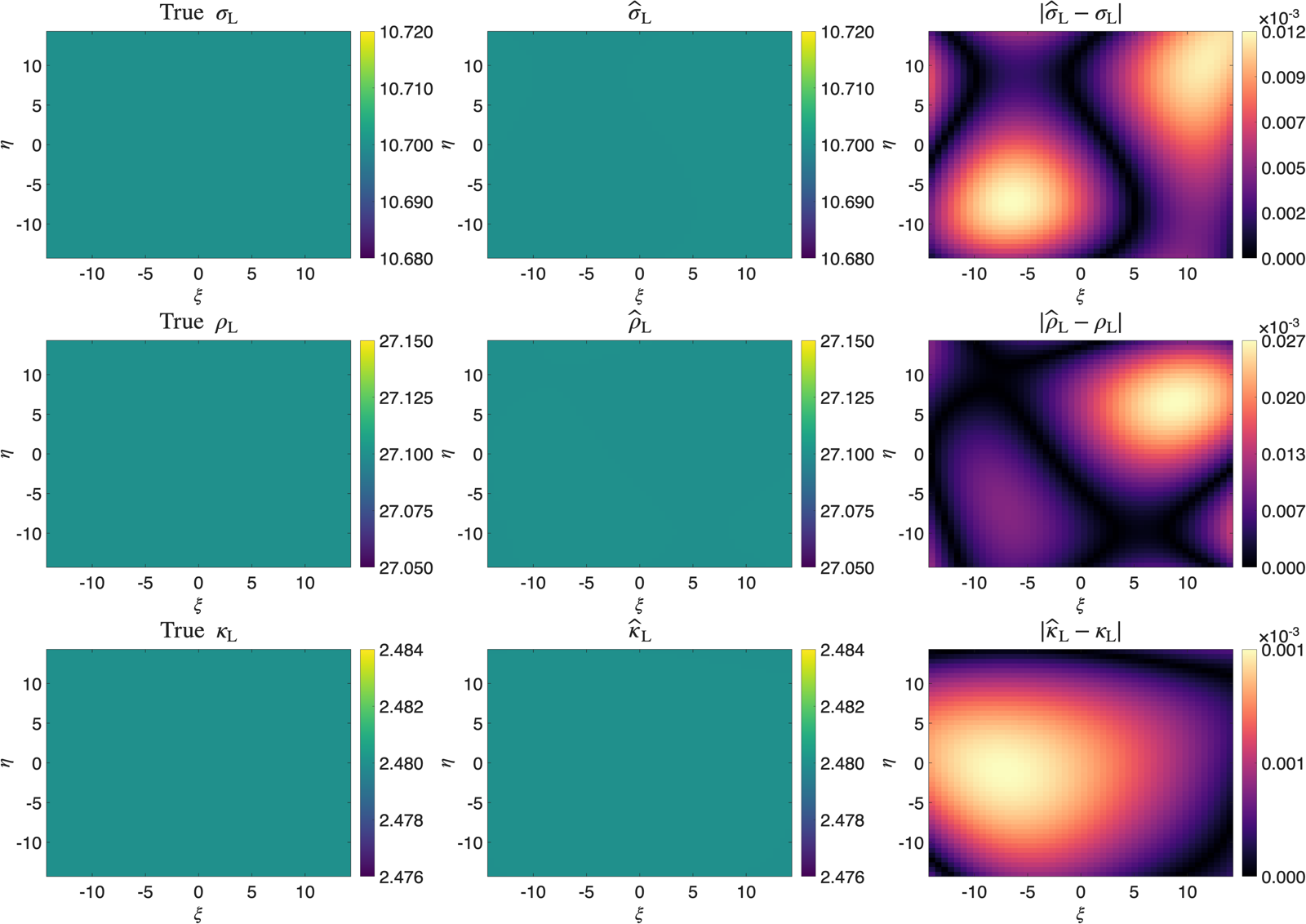}
		\caption{
			Constant-field reconstruction for case C2, with
			$(\sigma_0,\rho_0,\kappa_0)=(10.7,27.1,2.48)$,
			on the slice $\zeta=16$. Columns show ground truth,
			reconstruction, and pointwise absolute error.
			Each run's checkpoint is selected using the validation score.
			For visualization, we select the run with the lowest mean
			componentwise relative $L_2$ error on the $48\times48$ slice
			grid among all 15 runs across C1--C3.
			The tabulated errors for each case are averages over all five
			runs, evaluated on a common set of 512 points in $K$.}
		\label{fig:ablation_combined}
	\end{figure}
    
	\subsection{Compatibility with Constant Parameters}
	\label{sec:constant_parameter_recovery}
	
	We test reconstruction of constant fields from constant boundary
	data without imposing constant outputs. In cases C1--C3,
	$\boldsymbol\Theta^{*,(k)}(\mathbf{x})
	\equiv\boldsymbol\Theta_0^{(k)}$, where
	\begin{equation}
		\begin{aligned}
			\boldsymbol\Theta_0^{(1)}
			&=(9.4,29.2,2.88)^{\mathsf T},\\
			\boldsymbol\Theta_0^{(2)}
			&=(10.7,27.1,2.48)^{\mathsf T},\\
			\boldsymbol\Theta_0^{(3)}
			&=(9.8,28.7,2.78)^{\mathsf T}.
		\end{aligned}
		\label{eq:constant_parameter_cases}
	\end{equation}

	All cases use $K=[-14,14]\times[-14,14]\times[0,34]$.
	Each case has 15 training and 6 validation trajectories
	sampled at 440 uniformly spaced times over $[0,12]$. The cases
	share 3072 training and 1536 validation boundary locations,
	with all three parameter values given at each location.

	We evaluate field errors for all cases and runs on the same
	512 points sampled independently and uniformly in $K$.
	Table~\ref{tab:extended_results_cn} gives arithmetic means
	of per-run errors over five independent runs per case. On these
	points, the reconstructed fields remain close to the constant
	targets. Validation selects the boundary-initialized field in
	12 of the 15 runs. Figure~\ref{fig:ablation_combined} shows
	the C2 reconstruction on the slice $\zeta=16$.
	
	These results show that trajectory observations help distinguish
	interior parameter structures under identical boundary conditions.
	The proposed framework also reconstructs constant parameter fields
	with high accuracy. For piecewise parameter fields, reconstruction
	errors are largely confined to the vicinity of the switching
	interfaces. Overall, these extension cases illustrate the
	flexibility of the method across different spatial structures.

    \begin{figure}[p]
        \centering
        \hspace*{0.2cm}
        \includegraphics[width=\linewidth]{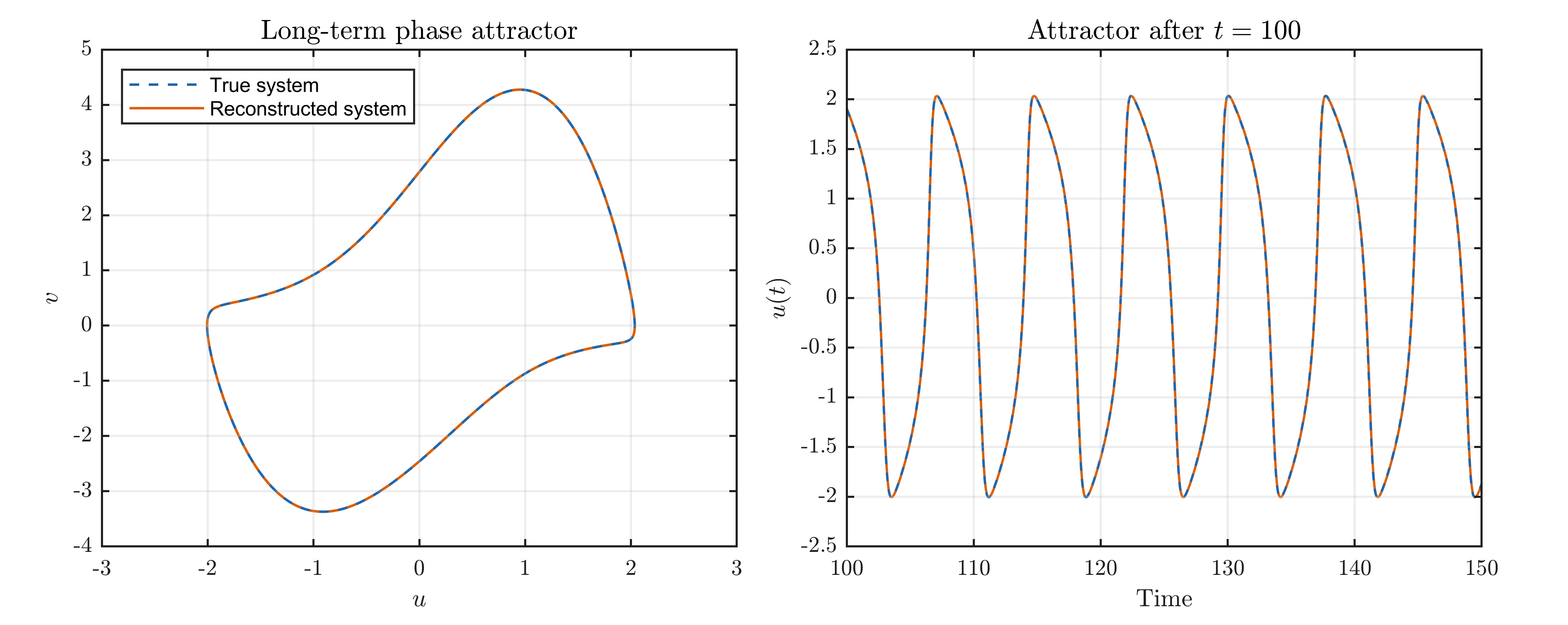}
        \caption{van der Pol limit cycle (left) and displacement $u(t)$ (right) at $5001$ uniformly spaced times over $[100,150]$. Both the
            reference and reconstructed systems start from
            $(u,v)=(2,0)$ at $t=0$.}
        \label{fig:long_term_attractor}
        
        \vspace{0.5cm}
        
        \includegraphics[width=0.92\linewidth]{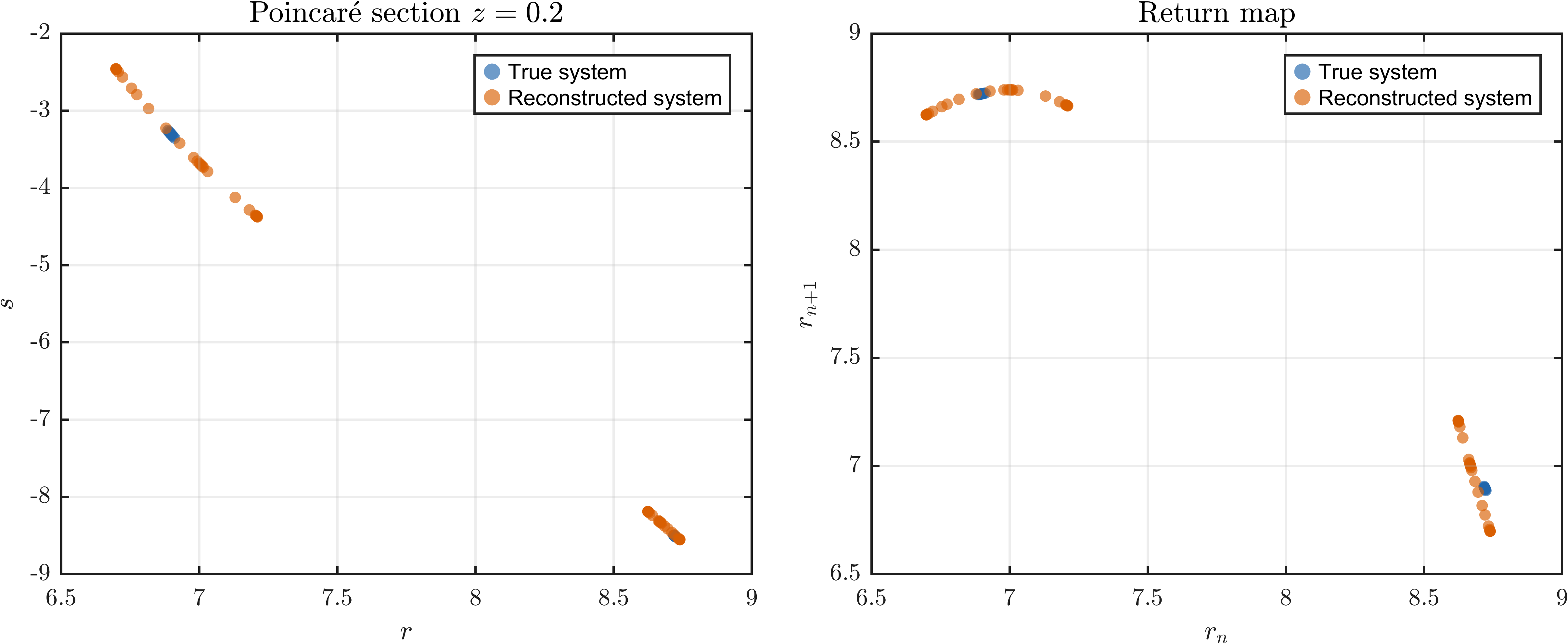}
        \caption{R\"ossler Poincar\'e section points $(r_n,s_n)$ at all upward crossings ($\dot z>0$) of $z=0.2$ over $[100,600]$ (left)
            and the return map $(r_n,r_{n+1})$ (right). Both the
            reference and reconstructed systems start from
            $(r,s,z)=(1,1,0.5)$ at $t=0$.}
        \label{fig:rossler_poincare}

        \vspace{0.5cm}

        \includegraphics[width=0.94\linewidth]{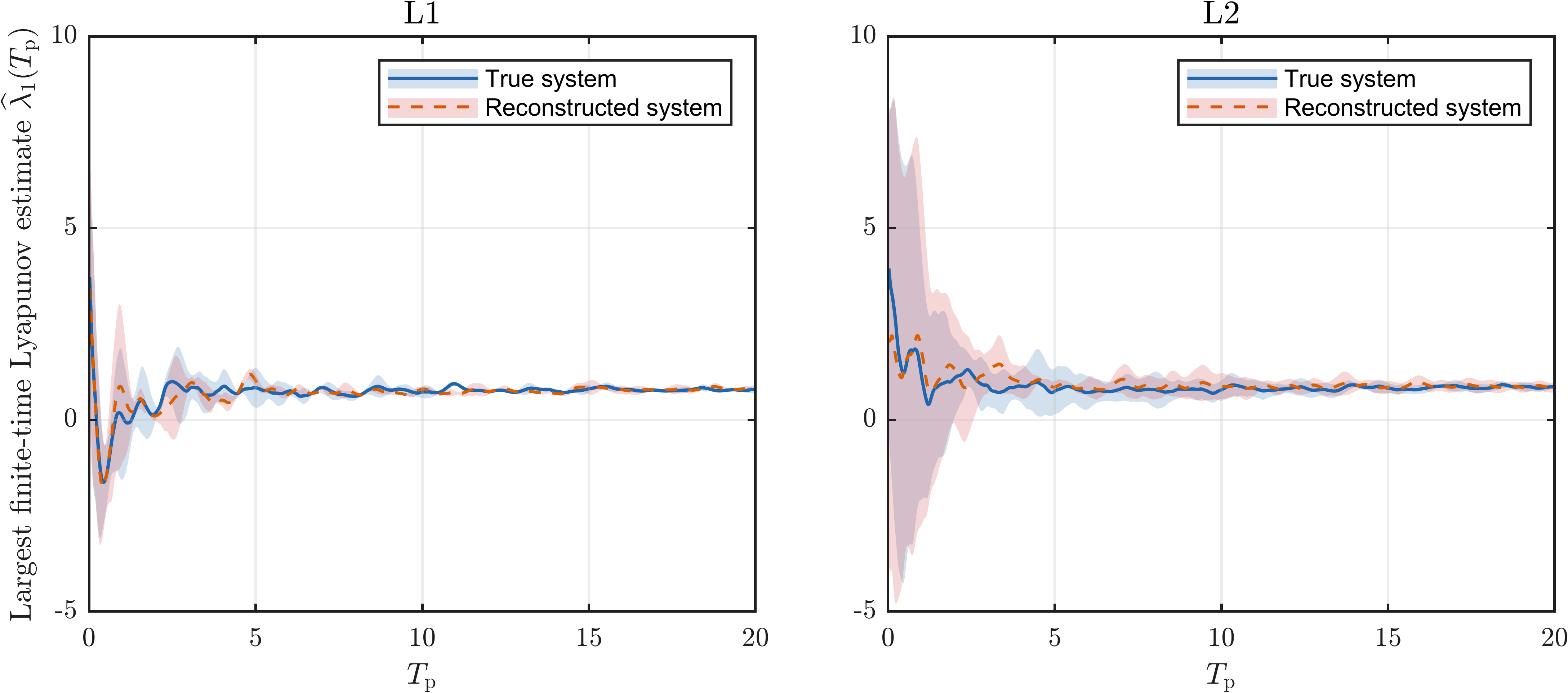}
        \caption{Running estimates of the finite-time largest Lyapunov exponent for Lorenz cases L1 (left) and L2 (right). Curves show the
            mean $\widehat{\lambda}_1(T_{\mathrm p})$ over three test
            initial conditions. Shading spans one sample standard
            deviation on either side of the mean.}
        \label{fig:long_term_lyapunov}
    \end{figure}
    
    \section{Preservation of Long-Term Dynamical Properties}
    \label{sec:dynamical_properties}
    
    The preceding numerical experiments establish the accuracy of the
    reconstructed parameter fields and assess their predictive performance
    over finite time intervals. We now examine how this accuracy carries
    over to the long-term dynamics. In the reconstructed systems, the
    trained subnetworks replace the unknown coefficients directly in the
    governing equations throughout the long-time integration.
    
    For the van der Pol oscillator, the state-dependent damping regulates
    the energy gained and dissipated during each oscillation. With the
    reconstructed damping field, the oscillator settles onto a limit cycle
    that closely follows the reference cycle
    (Figure~\ref{fig:long_term_attractor}). Over $[100,150]$, the mean
    oscillation periods are $7.6569$ and $7.6576$ for the reference and
    reconstructed systems, respectively. The range-normalized symmetric mean nearest-neighbor distance between the sampled cycles is $2.30\times10^{-4}$, indicating close agreement in the geometry of the attractor.
    
    For the R\"ossler system, the Poincar\'e section provides a geometric
    description of the recurrent motion on the chaotic attractor.
    Over $[100,600]$, the reference and reconstructed trajectories record
    $58$ and $57$ upward crossings ($\dot z>0$) of the section $z=0.2$,
    respectively. As shown in Figure~\ref{fig:rossler_poincare}, the two
    sets of crossings occupy similar regions of the section, with a range-normalized symmetric mean nearest-neighbor distance of $0.0458$. The reconstructed return map also reproduces the two-branch structure of the reference map.
    
    For both systems, we integrate the governing equations from identical
    initial states using DOP853 with relative and absolute tolerances of
    $10^{-10}$ and $10^{-12}$ and a maximum step size of $0.05$.
    We quantify the discrepancy between two point sets using the
    range-normalized symmetric mean nearest-neighbor distance, computed
    by scaling each coordinate by its range over the pooled samples and
    averaging the two directional mean nearest-neighbor distances.
    
    The localized Lorenz systems in
    Section~\ref{sec:local_perturbations} further illustrate how the
    reconstructed parameter fields influence dynamical instability.
    Since the state derivatives of the parameter fields enter the
    Jacobian of the vector field, the growth of small perturbations
    depends on how accurately the neural networks capture the local
    gradients of the parameter fields along a trajectory.
    
    We estimate the finite-time largest Lyapunov exponent using the
    first three test initial conditions for each case. The state and
    variational equations are integrated by fourth-order Runge--Kutta
    with step size $0.02$, using the full state-dependent Jacobian and
    QR orthogonalization at each step. After a transient of $5$ time
    units, we accumulate the logarithmic growth rates from the QR
    factors and average them over an interval of length $T_{\mathrm p}$.
    
    Figure~\ref{fig:long_term_lyapunov} shows that the reference and
    reconstructed systems exhibit similar convergence behavior as the
    averaging interval increases. At $T_{\mathrm p}=20$, the mean
    estimates for the reference and reconstructed systems are $0.793$
    and $0.808$ for L1, and $0.857$ and $0.839$ for L2. In both cases,
    the reconstructed systems retain positive finite-time growth rates
    close to those of the reference systems.
    
    The reconstructed systems reproduce the reference limit cycle and the two-branch return map and yield similar finite-time Lyapunov exponent estimates. These results demonstrate that, when embedded in the governing equations, the parameter fields learned from sparse trajectory observations preserve key long-term dynamical features across periodic and chaotic regimes.
    
	\section{Ablation Experiments}
	\label{sec6}
	
	Using the Lorenz system, we examine how the calibrated reference
	configuration and the dynamical residual affect field reconstruction
	and prediction from unseen initial states. We also compare
	continued training with and without boundary data at matched update
	counts.
	
	\subsection{Dynamical Residual Constraints}
	\label{sec:main_ablation}
	
	We compare the full method with two variants. The
	unit-reference configuration replaces the calibrated
	reference vector with $(1,1,1)^{\mathsf T}$ while retaining the
	trainable logarithmic level offsets. Because this replacement alters
	the field initialization, the normalization of the boundary loss,
	and the fixed reference errors used in checkpoint selection, the
	comparison evaluates the combined effect of the calibrated reference
	across those three components. The second variant omits the
	dynamical residual but keeps calibration and boundary optimization,
	isolating its role in parameter-field reconstruction and trajectory
	prediction. Within each training cohort, the configurations share
	the observations, architecture, boundary data, and update schedules.
	They use the same validation-score formula, with reference errors
	computed from the reference vector of each configuration.
	
	The nested training cohorts contain $15$, $60$, and $260$
	trajectories. The largest combines the original $221$ training
	trajectories with $39$ additional ones, leaving the validation
	set separate. The full method and the variant without the
	dynamical residual are calibrated using only the training
	trajectories in the corresponding cohort. Input normalization
	and state-standardization scales retain their original
	training-data values.
	
	\begin{table*}[t]
		\centering
		\caption{
			Parameter-field and vector-field relative $L_2$ errors
	(\%) in the Lorenz ablation experiments.
	All field errors use the same $50,000$ volume test points.
	Panel (a) reports one run per configuration with $260$
	training trajectories. Panel (b) reports means over five runs
	per configuration.
	Within each pair, the continued training runs start from the
	same selected checkpoint and use the same numbers of field-only
	and joint field-and-path updates.
		}
		\label{tab:lorenz_ablation}
		\vspace{3pt}
		\begingroup
		\small
		\linespread{1}\selectfont
		\setlength{\tabcolsep}{3pt}
		\renewcommand{\arraystretch}{1.25}
		
		\begin{tabular*}{\textwidth}
			{@{\extracolsep{\fill}}ccccc@{}}
			\toprule[1pt]
			Configuration
			& $\sigma_{\mathrm L}$ error (\%)
			& $\rho_{\mathrm L}$ error (\%)
			& $\kappa_{\mathrm L}$ error (\%)
			& Vector error (\%) \\
			\midrule[0.4pt]
			\multicolumn{5}{@{}l}{\textbf{(a) Calibrated configuration and dynamical residual}} \\
			Full method
			& 0.158 & 0.0266 & 0.0359 & 0.0642 \\
			Unit-reference configuration
			& 7.42 & 8.71 & 1.63 & 3.29 \\
			Without dynamical residual
			& 2.36 & 0.0112 & 0.0203 & 0.601 \\
			\midrule[0.4pt]
			\multicolumn{5}{@{}l}{\textbf{(b) Boundary-assisted continuation}} \\
			Original boundary-free model
			& 0.8536
			& 0.2487
			& 1.5678
			& 0.5092 \\
			Boundary-free continuation
			& 0.7462
			& 0.0962
			& 1.3617
			& 0.4112 \\
			Boundary-assisted continuation
			& 0.0387
			& 0.0336
			& 0.0359
			& 0.0400 \\
			\bottomrule[1pt]
		\end{tabular*}
		\endgroup
	\end{table*}
	
	We evaluate field reconstruction on the common set of 50,000
	points sampled uniformly throughout the reconstruction domain
	defined in Section~\ref{subsec:experiment_lorenz}. For each
	configuration in each cohort, we report one training run and
	select its checkpoint using the validation score. With $260$
	training trajectories, the vector-field error is $0.0642$\%
	for the full method, $3.29$\% for the unit-reference configuration,
	and $0.601$\% for the variant without the dynamical residual
	(Table~\ref{tab:lorenz_ablation}(a)). Removing the dynamical
	residual increases the $\sigma_{\mathrm L}$ and vector-field
	errors but reduces the $\rho_{\mathrm L}$ and $\kappa_{\mathrm L}$
	errors.

\begin{figure}[t]
		\centering
		\includegraphics[
		width=0.98\linewidth,
		height=0.28\textheight,
		keepaspectratio
		]{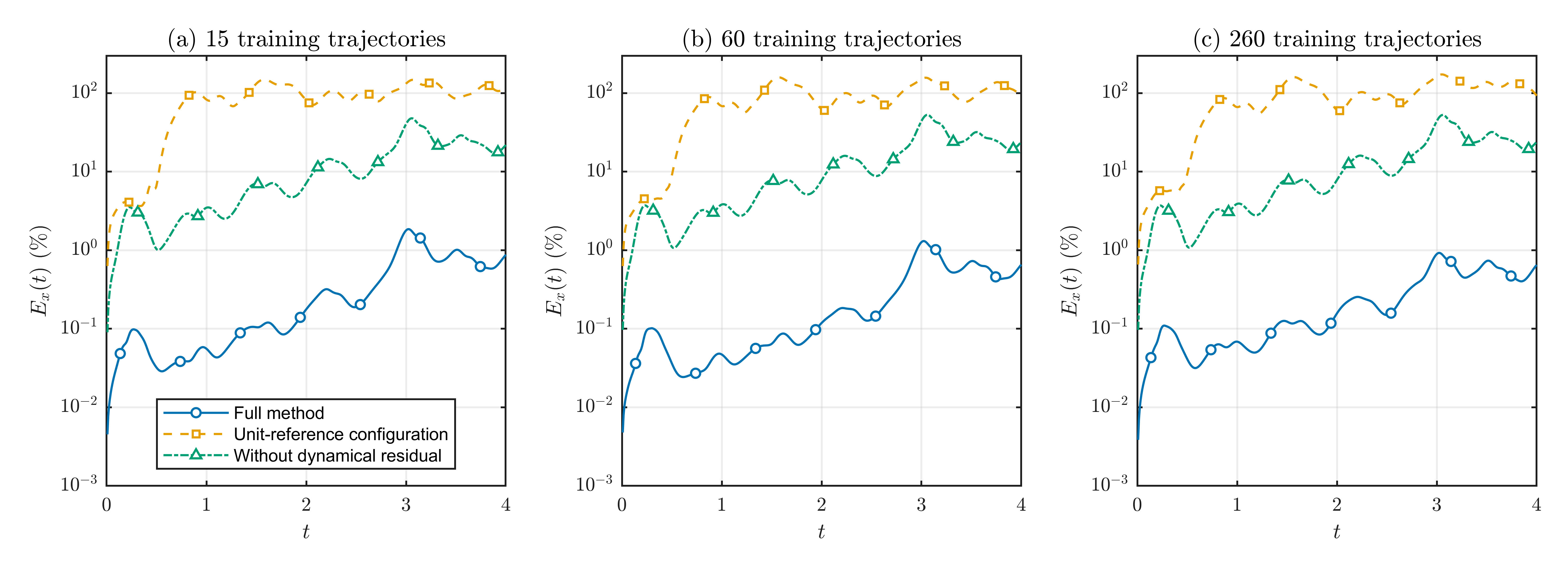}
		\caption{Prediction errors in the Lorenz ablations.
            Panels correspond to $15$, $60$, and $260$ training
            trajectories. Blue, orange, and green denote the full
            method, the unit-reference configuration, and the variant
            without the dynamical residual, respectively. The vertical
            axis shows the instantaneous nRMSE $E_x(t_i)$ from
            Equation~\eqref{eq:main_ablation_prediction_error}, expressed
            as a percentage. Each curve is computed using the same six
            test initial conditions for one selected model per configuration.}
		\label{fig:lorenz_xiaorong}
	\end{figure}

	Prediction uses six fixed unseen initial states over $[0,4]$,
	with $500$ uniformly spaced evaluation times including both
	endpoints. Let $\mathbf{x}^{(m)}(t_i)$ and
	$\widehat{\mathbf{x}}^{(m)}(t_i)$ denote the reference and
	predicted states from the same initial condition. Using the
	fixed training-state scales $s_k$ from the original
	$221$-trajectory training set, we compute the instantaneous and
	pooled nRMSE as
	\begin{equation}
			\operatorname{nRMSE}_{\mathrm{pool}} =
			\left[
			\frac{1}{500}\sum_{i=1}^{500} E_x(t_i)^2
			\right]^{1/2},
		\label{eq:main_ablation_prediction_error}
	\end{equation}
    where
    \begin{equation}
			E_x(t_i) =
			\left[
			\frac{1}{6\cdot 3}
			\sum_{m=1}^{6}\sum_{k=1}^{3}
			\left(
			\frac{\widehat{x}^{(m)}_k(t_i)-x^{(m)}_k(t_i)}{s_k}
			\right)^2
			\right]^{1/2}.
	\end{equation}
	For the full method, the pooled nRMSE decreases from
	$0.5727$\% with $15$ training trajectories to $0.4109$\%
	with $60$ and $0.3498$\% with $260$. Across the three
	training-set sizes, the pooled nRMSE ranges from
	$94.2428$\% to $101.1413$\% for the unit-reference
	configuration and from $16.3948$\% to $18.1102$\%
	for the configuration without the dynamical residual.
	The full method has the lowest pooled nRMSE at each
	training-set size. Figure~\ref{fig:lorenz_xiaorong}
	illustrates the temporal evolution of prediction errors for
	the three configurations across the three training cohorts.
	
	\begin{figure*}[p]
		\centering
		\includegraphics[width=\linewidth]
		{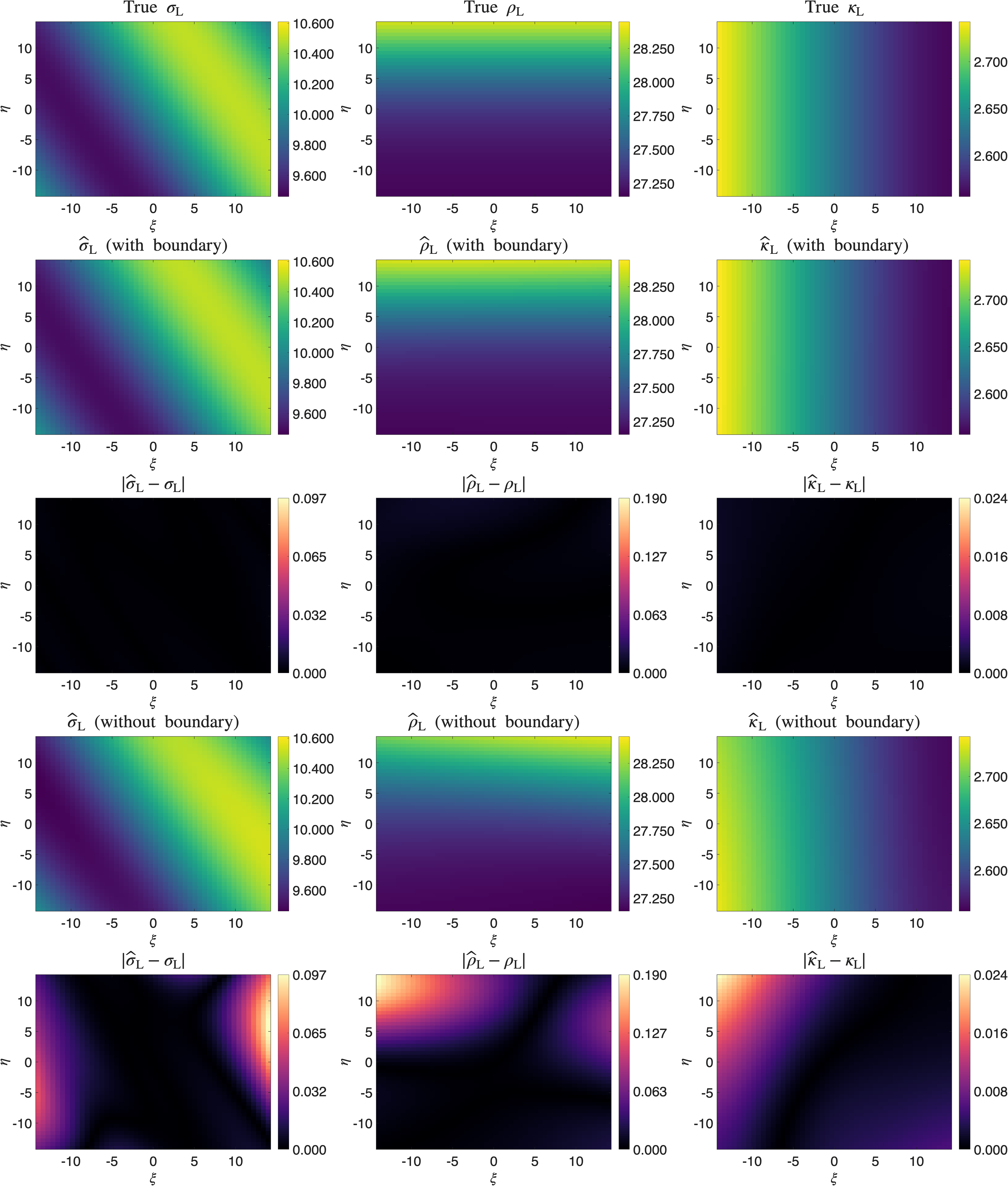}
		\caption{Lorenz parameter fields on the slice $\zeta=16$,
            with $(\xi,\eta)\in[-14,14]^2$. The columns correspond to
            $\sigma_{\mathrm L}$, $\rho_{\mathrm L}$, and
            $\kappa_{\mathrm L}$. From top to bottom, the rows show the
            true fields, the mean fields after boundary-assisted
            continued training, their pointwise absolute errors, the
            mean fields of the original boundary-free models, and their
            pointwise absolute errors. Field estimates are averaged over
            five runs before computing the absolute errors. Within each
            column, rows $1$, $2$, and $4$ share a color scale, and rows $3$
            and $5$ share a separate color scale for the absolute errors.
            Table~\ref{tab:lorenz_ablation}(b) reports the domain-wide
            field errors for all three configurations.}
		\label{fig:boundary_ablation}
	\end{figure*}
        
	\subsection{Boundary-Assisted Continuation}
	\label{subsec:boundary_continuation}
	
	For each of five random seeds, we calibrate the reference parameters
	on the same 15 training trajectories and train a boundary-free
	model for 6000 updates using only the dynamical loss. Both
	continued training runs start from the parameter-field and
	auxiliary-path weights of the selected checkpoint. They first
	update only the parameter field for $400$ updates with the
	auxiliary-path weights fixed, then update both networks jointly
	for $6000$ updates. The boundary-free run minimizes
	$\tfrac{1}{2}\mathcal L_{\mathrm{dyn}}$ in both stages.
	The boundary-assisted run uses the boundary loss alone
	in the first stage and combines the dynamical and boundary losses
	in the joint stage. We also evaluate the original boundary-free
	models to measure the gains from additional training without
	boundary data.

	All three configurations use the trajectory-only validation
	score in Equation~\eqref{eq:trajectory_only_selection}, evaluated
	on the same $39$ held-out trajectories at horizons of $1$,
	$4$, and $16$ observation intervals. The reference errors are
	computed on the 15 calibration trajectories and held fixed
	across configurations.
	
	We evaluate the componentwise parameter-field and joint
	vector-field relative $L_2$ errors on the same $50,000$
	fixed points sampled uniformly in the Lorenz reconstruction
	domain (Section~\ref{subsec:experiment_lorenz}). Prediction
	tests use four unseen initial states and $500$ evaluation times
	over $[0,4]$. For each run, we standardize the prediction
	errors using the fixed training-state scales $s_k$ and compute
	the pooled nRMSE over all test initial states, evaluation times,
	and state components.

	Boundary-free continued training reduces the mean errors of all
	three parameter fields and the vector field relative to the
	original models (Table~\ref{tab:lorenz_ablation}(b)).
	With the same number of additional updates, boundary-assisted
	continued training yields lower errors for all four fields in
	every pair. Its mean vector-field error is $90.3$\% lower than
	that of boundary-free continued training.
	Figure~\ref{fig:boundary_ablation} shows the original and
	boundary-assisted reconstructions on a fixed slice.

	Across five runs, the mean pooled nRMSE is $2.1620$\% for the
	original boundary-free models, $1.3257$\% after boundary-free
	continued training, and $0.5825$\% after boundary-assisted
	continued training. The corresponding sample standard deviations
	are $1.2058$, $0.3497$, and $0.3269$ percentage points, respectively.
	At matched update counts, boundary-assisted continued training
	reduces the mean pooled nRMSE by $56.1$\% relative to
	boundary-free continued training and yields lower errors in all
	five paired runs.
	
	\section{Comparative Experiments}
	\label{sec:comparative_experiments}
	
	We compare the proposed method with Shared-PINN \cite{raissi2018physics},
	Parameter-field UDE \cite{buckner2026recovering},
	Physics-guided SINDy \cite{brunton2016discovering}, and
	Black-box Neural ODE \cite{chen2018neural}, using the trajectory
	partitions in Section~\ref{subsec:experiment_lorenz}.
	The four structured methods use the known Lorenz equations
	and the same $3072$ boundary training locations and $1536$
	boundary validation locations. Black-box Neural ODE learns
	the vector field from state observations alone.

	Shared-PINN uses shared hidden layers across the three parameter
	components. Its parameter-field and total capacities match
	those of the proposed method at $13,443$ and $18,118$
	trainable parameters, respectively. Parameter-field UDE uses
	the same field representation and fits the observations by
	direct forward integration of the governing equations.
	Physics-guided SINDy performs weighted sparse regression with
	spline-derived state derivatives and boundary labels. Its
	library uses polynomials up to degree three and coordinatewise
	trigonometric terms to approximate the mixed-coordinate
	trigonometric and hyperbolic tangent dependence of the
	true fields.

	\begin{table*}[t]
		\centering
		\caption{
			Parameter-field and vector-field relative $L_2$ errors
        	and pooled nRMSE (\%) for the heterogeneous Lorenz system.
        	Field errors use the same $21,952$ grid points. Prediction
        	errors use 30 independent initial states over $[0,4]$.
        	Neural-model entries are means of per-run errors over five
        	training runs. Physics-guided SINDy reports one deterministic
        	model. Dashes indicate that the model does not output
        	parameter fields.
		}
		\label{tab:lorenz_method_comparison}
		\vspace{3pt}
		\begingroup
		\small
		\linespread{1}\selectfont
		\setlength{\tabcolsep}{3pt}
		\renewcommand{\arraystretch}{1.25}
		
		\begin{tabular*}{\textwidth}
			{@{\extracolsep{\fill}}cccccc@{}}
			\toprule[1pt]
			Method
			& $\sigma_{\mathrm L}$ error (\%)
			& $\rho_{\mathrm L}$ error (\%)
			& $\kappa_{\mathrm L}$ error (\%)
			& Vector error (\%)
			& Pooled nRMSE (\%) \\
			\midrule[0.4pt]
			Proposed
			& 0.1623 & 0.0339 & 0.0360 & 0.0685 & 5.3953 \\
			Shared-PINN
			& 0.1319 & 0.0434 & 0.0786 & 0.0718 & 16.0139 \\
			Parameter-field UDE
			& 0.2699 & 0.0261 & 0.0291 & 0.0941 & 5.1086 \\
			Physics-guided SINDy
			& 3.2698 & 0.9314 & 3.5765 & 2.2165 & 52.8018 \\
			Black-box Neural ODE
			& --- & --- & --- & 47.9318 & 59.9148 \\
			\bottomrule[1pt]
		\end{tabular*}
		\endgroup
	\end{table*}
	
	The structured neural methods use the composite score in
	Equation~\eqref{eq:meth_validation_score} for hyperparameter and
	checkpoint selection. Physics-guided SINDy uses the same score
	to select a degree-three library with a sequential thresholded
	least-squares (STLSQ) threshold of $10^{-3}$ from six candidate
	fits. Black-box Neural ODE uses trajectory validation alone.
	
	Global field errors are evaluated on the same
	$28\times28\times28$ grid over $K$, including its boundary.
	Distance-binned errors use the $17,576$ interior points,
	with $d_{\mathrm{obs}}$ defined in
	Equation~\eqref{eq:lorenz_observation_distance}.
	For the prediction comparison in
	Table~\ref{tab:lorenz_method_comparison}, pooled nRMSE
	combines errors across 30 independent test initial states,
	$201$ evaluation times over $[0,4]$, and all three state
	components. Neural-model errors are computed separately for
	each run and then averaged over five runs. Physics-guided
	SINDy is evaluated once.

	The proposed method achieves the lowest mean vector-field
	error ($0.0685$\%), followed by Shared-PINN ($0.0718$\%)
	(Table~\ref{tab:lorenz_method_comparison}), and outperforms
	it in three of the five paired runs. Shared-PINN attains a
	lower mean $\sigma_{\mathrm L}$ error than our method, while
	Parameter-field UDE achieves lower mean $\rho_{\mathrm L}$ and
	$\kappa_{\mathrm L}$ errors. These component errors enter the
	vector field through the factors $\eta-\xi$, $\xi$, and
	$-\zeta$, respectively. Parameter-field UDE yields the lowest
	mean pooled nRMSE over $[0,4]$ ($5.1086$\%), followed by the
	proposed method ($5.3953$\%). The vector-field metric measures
	error throughout $K$, whereas prediction depends on
	vector-field errors along the test trajectories and how those
	errors propagate over time.
	
	\begin{figure}[t]
		\centering
		\includegraphics[width=\linewidth]
		{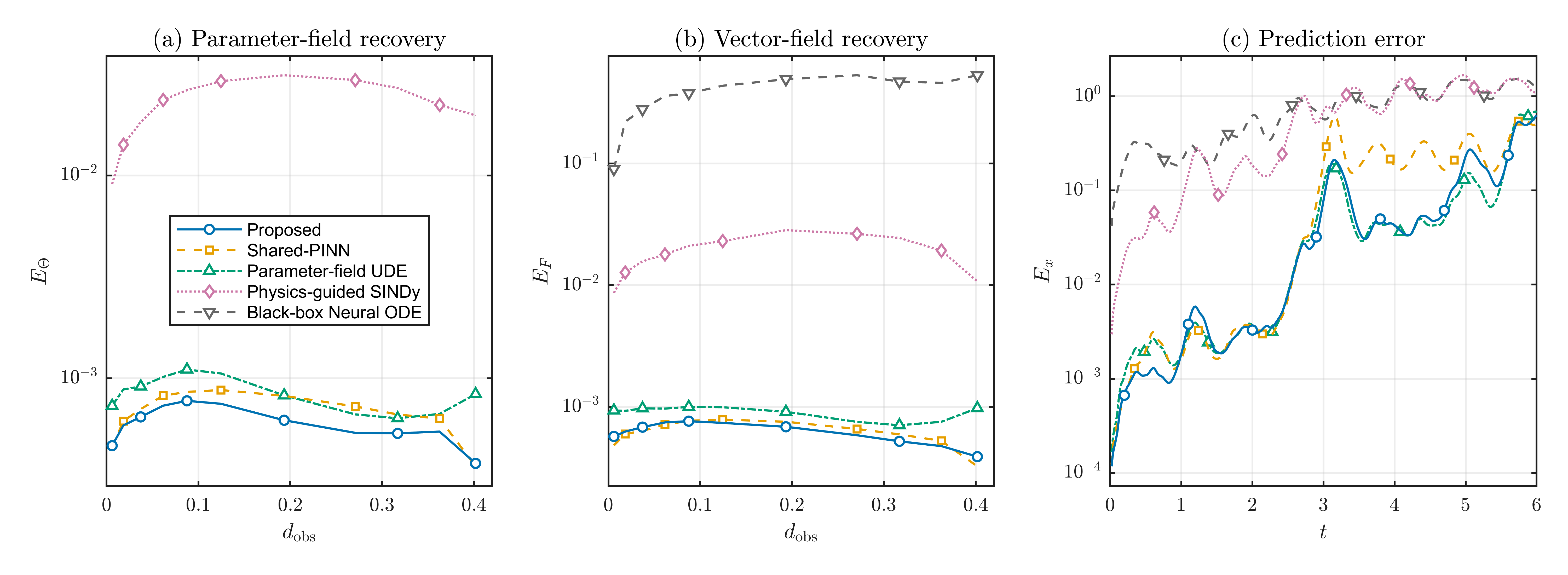}
		\caption{
			Reconstruction and prediction for the heterogeneous Lorenz system.
            (a) Mean componentwise relative $L_2$ error of the parameter fields,
            $E_\Theta$.
            (b) Joint relative $L_2$ error of the vector field, $E_F$.
            In (a) and (b), errors are computed in distance bins from the
            $17,576$ interior grid points, and each bin is plotted at the mean
            $d_{\mathrm{obs}}$ of its points; the final bin contains one grid point.
            (c) Instantaneous nRMSE $E_x$ at $301$ evaluation times over
            $[0,6]$, as defined in Equation~\eqref{eq:comparison_instantaneous_error}.
            Neural-model curves show means of per-run errors over five runs,
            and the Physics-guided SINDy curves show errors for the selected fit.
            All vertical axes are logarithmic; the zero prediction error at
            $t=0$ is omitted from (c).
		}
		\label{fig:combined_comparison}
	\end{figure}
	
	Figure~\ref{fig:combined_comparison} shows field errors binned
	by distance from the sampled training states and instantaneous
	nRMSE over the longer interval $[0,6]$. Let $\mathcal{A}$ denote
	the set of grid points in a given distance bin. Using the
	functional $\mathcal{E}_{\mathcal{A}}$ defined in
	Section~\ref{sec:local_perturbations}, we compute
	\begin{equation}
			E_\Theta(\mathcal{A}) =
			\frac{1}{3}\sum_{j=1}^{3}
			\mathcal{E}_{\mathcal{A}}(\widehat{\Theta}_j,\Theta_j^*), \quad
			E_F(\mathcal{A}) =
			\mathcal{E}_{\mathcal{A}}(\widehat{\mathbf{G}},\mathbf{G}_{\boldsymbol{\Theta}^*}).
	\end{equation}
	Here, $\widehat{\Theta}_j$ and $\Theta_j^*$ are the estimated and
	true parameter fields for component $j$, and $\widehat{\mathbf{G}}$
	and $\mathbf{G}_{\boldsymbol{\Theta}^*}$ are the estimated and true
	vector fields. For scalar fields, the Euclidean norm in
	$\mathcal{E}_{\mathcal{A}}$ reduces to the absolute value.
	We report $E_\Theta$ only for methods that estimate parameter fields.
	
	For training run $r$, the instantaneous nRMSE is
	\begin{equation}
		E_x^{(r)}(t)
		=
		\left[
		\frac{1}{30\cdot3}
		\sum_{m=1}^{30}\sum_{k=1}^{3}
		\left(
		\frac{
			\widehat{x}_k^{(r,m)}(t)
			-x_k^{*,(m)}(t)
		}{s_k}
		\right)^2
		\right]^{1/2},
		\label{eq:comparison_instantaneous_error}
	\end{equation}
	where $s_k$ is the fixed training-state scale (standard
	deviation) for component $k$. Neural-model curves average
	$E_x^{(r)}(t)$ over five runs. Among the methods tested, the
	proposed method achieves the lowest mean vector-field error
	($0.0685$\%), while its finite-time prediction error is close
	to that of Parameter-field UDE.
	
	\section{Conclusion and Discussion}
	\label{sec7}
	
	This work presents a physics-informed framework for reconstructing
    state-dependent parameter fields from discrete trajectory observations
    with sparse and uneven state-space coverage. The framework jointly
    estimates continuous paths between successive observations and
    parameter fields shared across trajectories. Because the observed
    endpoints are enforced exactly, each trajectory segment contributes
    information about the underlying coefficients through the governing
    equations. Known boundary values provide complementary constraints
    on the reconstruction domain. The local response error bound further
    quantifies how the dynamical residual along each segment controls
    the discrepancy between the predicted and observed terminal states.

    Numerical experiments on four nonlinear systems demonstrate the
    ability of the framework to reconstruct diverse parameter structures,
    including smooth variations, localized perturbations, piecewise
    fields, and constant parameters. The Lorenz experiments provide
    particular insight into the information contained in sparse
    trajectory observations. The reconstructed fields capture parameter
    variations in interior regions away from the sampled training
    states and distinguish localized perturbations at different
    locations under identical boundary conditions. The resulting
    surrogate models also preserve characteristic long-term dynamical
    properties, including the van der Pol limit cycle, the two-branch
    structure of the R\"ossler return map, and positive finite-time
    Lyapunov exponents in the Lorenz cases. The ablation studies
    confirm the contributions of reference parameter calibration,
    local dynamical constraints, and boundary information to
    reconstruction accuracy.

    Future research will focus on improving trajectory sampling through
    sensitivity-guided experimental design and adaptive exploration of
    state space. For parameter fields with abrupt transitions, learning
    the interface locations jointly with the coefficient functions may
    improve reconstruction near discontinuities. Another direction
    is to investigate how the magnitude and spatial distribution of
    parameter-field errors influence invariant measures and asymptotic
    Lyapunov exponents. Understanding this relationship would help
    identify which regions of state space require greater reconstruction
    accuracy to preserve long-term dynamics.
	
	\section*{Acknowledgements}
	The work is supported by the Foundation of MOE Key Laboratory for Complexity Science in Aerospace, Northwestern Polytechnical University (Grant No. CSA-TS202502) and the Fundamental Research Funds for the Central Universities.
	This work is also supported by the National Natural Science Foundation of China (Grant No. 12602055) and the Postdoctoral Fellowship Program of China Postdoctoral Science Foundation (Grant No. GZC20261675).
	
	\bibliography{reference1}
	
\end{document}